\documentclass[pdflatex,sn-mathphys-num]{sn-jnl}

\pdfoutput=1
\usepackage{graphicx}%
\usepackage{multirow}%
\usepackage{amsmath,amssymb,amsfonts}%
\usepackage{amsthm}%
\usepackage{mathrsfs}%
\usepackage[title]{appendix}%
\usepackage{xcolor}%
\usepackage{textcomp}%
\usepackage{manyfoot}%
\usepackage{booktabs}%
\usepackage{algorithm}%
\usepackage{algorithmicx}%
\usepackage{algpseudocode}%
\usepackage{listings}%
\usepackage{placeins}
\usepackage{tcolorbox}

\usepackage{xr}
\usepackage{xcite}
\externalcitedocument{app}

\theoremstyle{thmstyleone}%
\newtheorem{theorem}{Theorem}
\theoremstyle{thmstyletwo}%
\usepackage{array} 
\theoremstyle{thmstylethree}%
\newtheorem{definition}{Definition}%
\usepackage{titlesec}

\titleformat{\paragraph}[block]
  {\normalfont\normalsize\bfseries}
  {\theparagraph}{1em}{}

\titlespacing*{\paragraph}
  {0pt}{3.25ex plus 1ex minus .2ex}{1.5ex plus .2ex}
\begin{document}

\title[Article Title]{Collaborative AI agents uncover compact symbolic patterns in human behaviour}


\author[1,2]{\sur{Qifei}
\fnm{Li} }\email{liqf25@mails.jlu.edu.cn}

\author*[1,2]{\sur{Jiaxu}
\fnm{Cui} }\email{cjx@jlu.edu.cn}

\author[1,2]{\sur{Nachuan}
\fnm{Xing} }\email{xingnc25@mails.jlu.edu.cn}

\author[1,2]{\sur{Yang}
\fnm{Yu} }\email{yyu25@mails.jlu.edu.cn}

\author[1,2]{\sur{Qipeng}
\fnm{Wang} }\email{wangqp24@mails.jlu.edu.cn}
\author[1,2]{\sur{Weiting}
\fnm{Liu} }\email{liuwt23@mails.jlu.edu.cn}

\author[3]{\sur{Qiuyang}
\fnm{Huang} }\email{huangqy@jlu.edu.cn}

\author[4,5]{\sur{Xuemin}
\fnm{Zhang}}\email{xmzhang@bnu.edu.cn}

\author*[1,2]{\sur{Bo}
\fnm{Yang}}\email{ybo@jlu.edu.cn}

\affil[1]{\orgdiv{Key Laboratory of Symbol Computation and Knowledge Engineering of Ministry of Education}, \orgname{Jilin University}, \orgaddress{\street{Qianjin Street}, \city{Changchun}, \postcode{130012}, \state{Jilin}, \country{China}}}

\affil[2]{\orgdiv{College of Computer Science and Technology}, \orgname{Jilin University}, \orgaddress{\street{Qianjin Street}, \city{Changchun}, \postcode{130012}, \state{Jilin}, \country{China}}}

\affil[3]{\orgdiv{Transportation College of Jilin University}, \orgname{Jilin University}, \orgaddress{\street{Qianjin Street}, \city{Changchun}, \postcode{130012}, \state{Jilin}, \country{China}}}


\affil[4]{\orgdiv{Department of Psychology},
\orgname{Beijing Normal University},
\orgaddress{\street{No. 19, Xinjiekouwai Street},
\postcode{100875},
\state{Beijing},
\country{China}}}

\affil[5]{\orgdiv{State Key Lab of Cognitive Neuroscience and Learning},
\orgname{Beijing Normal University},
\orgaddress{\street{No. 19, Xinjiekouwai Street},
\postcode{100875},
\state{Beijing},
\country{China}}}


\abstract{
Discovering concise and generalizable mathematical laws governing human behaviour remains a fundamental challenge due to its inherent complexity, stochasticity, and contextual dependence. Although growing observational data offer unprecedented opportunities for equation discovery, identifying meaningful mathematical structures and validating their scientific significance remain difficult, particularly when ground-truth equations are unknown. Here we present HUME (Human Understanding through Multi-agent Exploration), a collaborative framework that integrates dynamic multi-agent equation discovery with human-machine scientific validation. HUME coordinates specialized agents through adaptive strategies and asynchronous collaboration, enabling diverse exploration guided by physical priors and hierarchical equation structures. A configurable scientific validation protocol further combines numerical accuracy, reconstruction of emergent phenomena, symbolic interpretation, and cross-domain generalization to assess candidate equations beyond predictive fitting. Across six equation discovery benchmarks, HUME outperforms thirteen competing methods while maintaining compact equations and robustness to noise. Applied to real-world behaviour, HUME discovers an interpretable car-following equation that reproduces collective traffic waves and transfers to pedestrian dynamics. It further identifies a mathematical structure underlying bursty chess decision-making that generalizes to human communication and autonomous AI agent activity, revealing distinctive temporal patterns in machine-generated behaviour. These findings establish HUME as a promising framework for discovering and evaluating transferable mathematical regularities across complex behavioural systems.
}

\keywords{Human behaviour, Equation discovery, Agent collaboration, AI agents, Scientific verification}



\maketitle

\section{Introduction}\label{sec1}

Drivers adjust their speeds in response to surrounding vehicles 
\cite{treiber2000congested,gazis1961nonlinear}, and chess players manage 
their thinking time according to the demands of different
game situations \cite{sigman2010response}.
These human behaviours emerge from the interplay of individual decisions,
environmental constraints, social interactions and adaptive
feedback, unfolding across time and space
\cite{gonzalez2008understanding,zha2016unfolding}, and are intrinsically nonlinear and multiscale
\cite{helbing2001traffic,castellano2009statistical,moussaid2011simple}.
Yet recurring patterns in human mobility, communication and
decision-making times have been observed across different
populations, settings and scales
\cite{gonzalez2008understanding,zha2016unfolding,
barabasi2005origin,karsai2012universal,schlapfer2021universal},
suggesting that generalizable regularities may underlie seemingly
heterogeneous behaviours.
Intuition alone cannot reliably distinguish competing explanations
for these regularities or provide precise quantitative predictions.
Doing so requires mathematical models that express behavioural
patterns in explicit, testable equations.

Throughout the history of science, mathematical equations have provided a powerful means of compressing complex observations into concise and generalizable descriptions. From Newton's mechanics \cite {newton1833philosophiae} to Maxwell's electromagnetism \cite {maxwell1865viii}, compact mathematical formulations have unified diverse phenomena through shared principles. Such descriptions can reveal invariances and scaling relations that persist despite variations in microscopic details \cite {stanley1999scaling}.
Human behaviour, however, presents a thornier  challenge: unlike planetary motion, it is context-dependent, adaptive and noisy, making concise mathematical descriptions difficult to identify.
Nevertheless, there is substantial evidence for underlying compact patterns \cite{barabasi2005origin,song2010limits,schlapfer2021universal}. For example, car-following equations effectively model individual driving decisions \cite{gazis1961nonlinear,treiber2000congested,zhang2024car}, and the timing of communication events, with its heavy-tailed intervals and bursts of activity, follows statistical regularities that hold across societies and scales \cite{barabasi2005origin,wu2010evidence,karsai2012universal,vazquez2006modeling}. 
Despite this evidence, a systematic route from complex data to scientific laws is still incomplete. Building this requires answering two entangled questions: \textit{how compact symbolic patterns can be discovered from complex human behaviour data, and how their scientific standing can be validated when no ground-truth pattern exists.}

As behavioural data outgrow derivation by expert intuition \cite{lazer2009computational,wang2023scientific}, equation discovery methods offer a route to 
automatically discover explicit equations from observational data \cite{dong2025recent,palakonda2026comprehensive}.
Genetic programming evolves expression trees through mutation,
crossover and selection, but may require substantial search
budgets to explore large hypothesis spaces \cite{Koza_Genetic_programming_1992,PySR,Operon}; sparse identification trades scope for efficiency, recasting the task as linear regression over a predefined library of functions and locking the search inside the library’s linear span \cite{SINDy}; reinforcement learning directs the search with learned policies, but demands costly training and inherits the biases of its reward design \cite{uDSR,mundhenk2021symbolic}; and methods driven by large language models (LLMs) now define the frontier \cite{LLM-SR,LASR,SymBol,guo2025sr}. An LLM carries a large stock of scientific laws from pretraining, generates, tests and revises candidate equations as executable code \cite{LLM-SR,wang2026llm}, receives priors through prompts and plans its own search through agentic workflows  \cite{guo2025sr,zhao2026sr,yu2026srharness}, a qualitative change over search by random variation or fixed bases. 
Nevertheless, maintaining effective exploration in complex search spaces of behavioural equations remains a substantial challenge.

The difficulty begins in the data and is compounded by the methods used. Physiological and psychological factors give human behaviour a state-dependent randomness \cite{duffy2025disentangling,saifuzzaman2014incorporating} that finite samples do not average away, leaving systematic spurious structure and a search landscape that is multimodal and deceptive. Against such landscapes the classical strategy is to maintain diversity, which is pursued through population management \cite{Operon,virgolin2021improving} and differentiated islands \cite{PySR,salhi1998parallel}. However, the defence is defeated from within LLM-driven methods, whose generative pipeline is usually a fixed division of static roles, drawing candidates from homogeneous prompts \cite{LLM-SR,ICSR} whose sampling distribution, conditioned on elite samples, narrows with each generation. Once the search settles on a misleading peak raised by spurious structure, it rarely escapes, making it even more difficult to find complex behavioural patterns, e.g., nested equations \cite{gipps1981behavioural,saifuzzaman2014incorporating,barabasi2005origin}.
The second question concerns validation. In real human behaviour, ground-truth equations are often unknown.
However, existing methods continue to be judged by benchmark recovery \cite{udrescu2020ai,shojaee2025llm,E2E,TPSR}. 
Once the truth is missing, this paradigm becomes ambiguous: fitting accuracy cannot discriminate a genuine behavioural law from an overfit to spurious structure, and the scientific value of any discovery is left without an operational criterion. 
Improvements in discovery, unless matched by a reconstruction of validation, will keep producing equations whose scientific significance is tough to judge however well they fit.

Here we present HUME (Human Understanding through Multi-agent Exploration), a collaborative framework that addresses both questions at once. On the side of equation search, HUME replaces a fixed pipeline of static roles with dynamic collaboration among agents working asynchronously and in parallel for the first time in discovering equation: agents with distinct roles and complementary strategies generate, test and discard candidate equations, cooperating across roles while their candidates compete for survival, and keep diversity alive from start to finish in a landscape that is multimodal and deceptive, an echo of the macroscopic order that emerges from interactions among many heterogeneous individuals. On the side of scientific validation, HUME applies a layered protocol for collaboration between experts and agents. Computable metrics lead the search and provide reproducible tests: prediction accuracy on held-out data, the trade-off between complexity and accuracy, transfer across domains and the reproduction of macroscopic phenomena. 
Human experts rule on the scientific meaning of the discoveries at checkpoints declared in advance and open to audit: they act on search boundaries, i.e., excluding candidate families, narrowing or redirecting the space of exploration, so that the agents remain autonomous while the science stays accountable.
HUME thus renews discovery and validation together, yielding symbolic patterns of human behaviour that are parsimonious, predictive and transferable.

Where ground truth exists, we compared HUME with thirteen equation discovery baselines across six equation discovery benchmarks spanning multiple domains to validate performance.
It attained the highest recovery accuracy while keeping its equations compact, improved on the strongest baseline of each method family by approximately 3\% to 31\%, and remained robust under injected noise. 
Using real behavioural data, where no ground truth is available, we identified a new car-following equation derived from driving trajectories. 
This equation maintains the kinematic framework of the Intelligent Driver Model (IDM) \cite{treiber2000congested} but introduces a simpler functional form and carries an explicit reaction time.
Integrated over long horizons it predicts more accurately than classic, manually designed car-following models; aggregated over platoons, it reproduces stop-and-go waves, a macroscopic emergent phenomenon of traffic. Transferred to pedestrian following, the equation retains its functional form and requires only parameter re-estimation: the kinematic parameters rescale with the physical substrate, whereas reaction time remains stable across domains. 
This invariance of form suggests that behavioural laws may be universal while substrate-specific in parameters.
In the analysis of human bursty behaviour, the pattern identified from the timing of chess moves surpassed the classical power-law and truncated power-law models and transferred equally to telephone communication.
Applied to the communication records of AI agents on a multi-agent social platform, the pattern revealed human-like behaviour without being the same: burstiness persists, 
but the interval suddenly increases at about 30 minutes, with inconsistent behaviour before and after truncation, providing a quantitative criterion at the equation level for separating the behavioural laws of humans from those of AI agents.
Overall, HUME operationalizes collaboration between humans and machines in the discovery of behavioural laws: agents cooperate across roles and compete between candidates under computable evaluation, while experts rule on scientific meaning at the boundaries of the search, giving the data-rich study of human behaviour a general tool for scientific discovery.

\begin{figure*}[h!]
    \centering
    \includegraphics[width=1\linewidth]{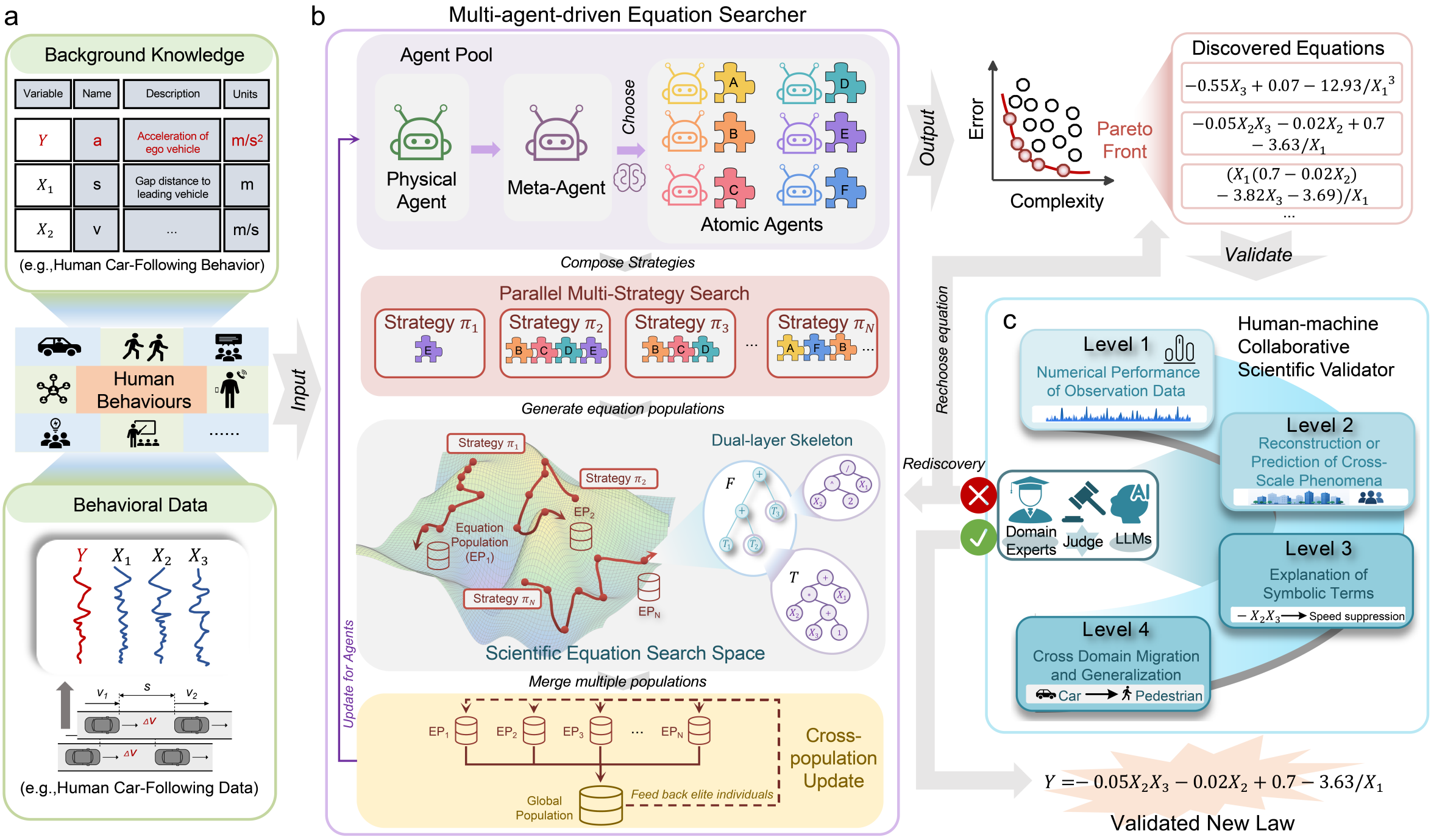}
\caption{\textbf{Overview of the Human Understanding through Multi-agent Exploration (HUME) framework for discovering and validating laws of human behaviour.}
Given observational data $\mathcal{D}$ and expert knowledge $\mathcal{K}$, HUME explores the hypothesis space $\mathcal{H}$ to generate Pareto-optimal candidate equations and selects the most satisfactory equation $f^*$ through a configurable scientific validation protocol $\mathcal{V}$.
\textbf{a, Data and Background Knowledge.}
HUME takes multidimensional behavioural time-series data $\mathcal{D}$ and optional expert knowledge $\mathcal{K}$, including variable names, descriptions and physical units, as input.
\textbf{b, Multi-agent-driven Equation Searcher.}
The Physical Agent infers variable units and applies dimensional analysis to construct physically consistent inner-skeleton priors. Guided by the global search state, the Meta-Agent dynamically assembles six specialized Atomic Agents into multiple search strategies: A summarizes historical experience; B decomposes equations into subterms; C assigns variables and operators; D generates outer-skeletons; E constructs inner-skeletons; and F explores alternative operator combinations. These strategies ($\pi_1,\dots,\pi_N$) evolve independent equation populations ($\mathrm{EP}_1,\dots,\mathrm{EP}_N$) in parallel within $\mathcal{H}$ through a dual-layer skeleton mechanism that combines macroscopic outer-skeletons (\(F\)) with microscopic inner-skeletons (\(T\)), while optimizing equation coefficients against \(\mathcal{D}\). Cross-population updates enable knowledge sharing through a global population and elite feedback, while the search state guides subsequent strategy adaptation. The searcher ultimately produces candidate equations along the complexity-error Pareto front.
\textbf{c, Human-machine Collaborative Scientific Validator.}
Pareto-optimal candidates are evaluated under a scientific validation protocol $\mathcal{V}$ comprising four levels: numerical performance on observational data $\mathcal{D}$ (Level 1), reconstruction or prediction of cross-scale phenomena (Level 2), explanation of symbolic terms (Level 3), and cross-domain generalization (Level 4). Domain experts and LLMs jointly assess the candidates against the validation requirements specified by $\mathcal{V}$. Candidates that fail to meet these requirements trigger alternative candidate selection or rediscovery, while the most satisfactory candidate satisfying the configured protocol is selected as the final equation $f^*$. Higher validation levels provide stronger scientific evidence supporting the validity and generalizability of $f^*$.
}
\label{fig:fig1}
\end{figure*}

\begin{figure*}[htbp]
    \centering
    \includegraphics[width=1\linewidth]{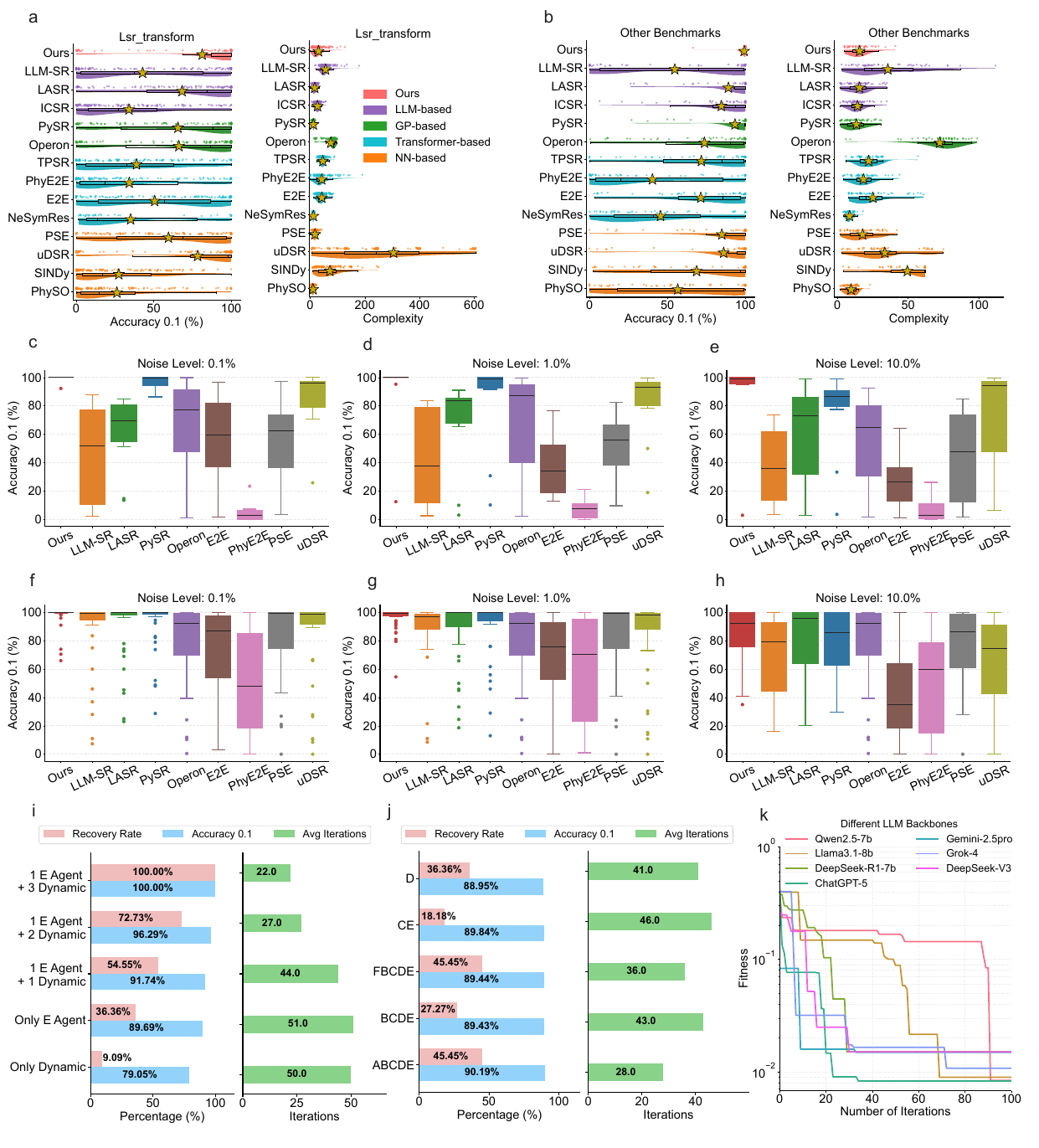}
    \caption{\textbf{Performance evaluation, noise robustness analysis, and ablation studies of the proposed HUME framework.} 
    \textbf{a, b}, Performance comparison between our method (Ours) and 13 baseline methods on (\textbf{a}) the Lsr-transform dataset and (\textbf{b}) five general benchmark datasets (Other Benchmarks, aggregating Nguyen, Nguyen-c, Constant, Keijzer, and R). In each subfigure, the left panel shows the fitting accuracy, Accuracy 0.1 (\%), and the right panel shows the formula complexity. Results are visualized using raincloud plots: the upper half-violin represents the probability density distribution, the embedded box plot indicates the interquartile range and median, the lower jittered points represent individual equation results, and the yellow pentagram indicates the mean. Methods are represented by different colors according to their categories. 
    \textbf{c-e}, Comparison of Accuracy 0.1 (\%) distributions under 0.1\%, 1.0\%, and 10.0\% noise levels on the subset of the Lsr-transform benchmark dataset with physical knowledge. 
    \textbf{f-h}, Comparison of Accuracy 0.1 (\%) distributions under 0.1\%, 1.0\%, and 10.0\% noise levels across the five general benchmark datasets. 
    \textbf{i}, Ablation study on strategy quantity and dynamic combination, showing the effect of combining the basic inner-skeleton generation strategy (E Agent) with varying numbers of dynamic agents on recovery rate, accuracy, and average iterations. 
    \textbf{j}, Ablation study on fixed search strategies, comparing the performance of fixed atomic agent combination strategies. 
    \textbf{k}, Fitness convergence trajectories over 100 iterations for open- and closed-source LLM backbones of varying scales on the I.29.16\_1\_0 scenario from the Lsr-transform dataset.}
    \label{fig:fig2}
\end{figure*}



\section{Results}\label{sec2}

We present HUME, a collaborative dynamic multi-agent method for discovering equations that govern human behaviour.
Given the observational data
($\mathcal{D}=\{(\mathbf{x}^i,y^i)\}_{i=1}^{N_{data}}$)
and expert knowledge ($\mathcal{K}$), where
$\mathbf{x}^i\in\mathbb{R}^{d}$ represents the input
variables and $y^i$ denotes the corresponding
behavioural observations with noise, HUME aims to discover the most satisfactory and scientifically meaningful mathematical equation ($f^*$) from a hypothesis space ($\mathcal{H}$).
This task is formulated as:
$
f^* = \arg\min_{f\in\mathcal{H}}
\mathcal{V}(f;\mathcal{D},\mathcal{K}),
$
where $\mathcal{V}$ represents a comprehensive
scientific validation protocol.
It consists of two main components: a multi-agent-driven equation searcher and a human-machine collaborative scientific validator.
The former is used to search for potential equations using data ($\mathcal{D}$) and knowledge ($\mathcal{K}$) in $\mathcal{H}$, while the latter verifies the scientificity of candidate equations based on the defined validation protocol ($\mathcal{V}$), in order to obtain the best one ($f^*$).

\textbf{Multi-agent-driven equation searcher}.
Given observational data $\mathcal{D}$ and expert knowledge $\mathcal{K}$ (see Fig. \ref{fig:fig1}a), the equation searcher explores the hypothesis space $\mathcal{H}$ to identify promising candidate equations.
As shown in Fig. \ref{fig:fig1}b, the search begins with a physical agent that infers physical units from variable names and descriptions, converts them into SI base units, and applies the Buckingham theorem to obtain a particular solution and a basis for the null space of the dimensional linear system. These solutions are used to construct dimensionally consistent inner-skeleton basis terms, providing physical priors for equation discovery (see Section \ref{section_method_1}).
Next, we introduce dynamic multi-agent strategy generation and a parallel search mechanism (see Section \ref{section_method_2}), in which a meta-agent monitors the global search state and dynamically selects and combines six specialized atomic agents. These agents respectively summarize historical experiences, decompose subterm sets, assign variables and operators, construct outer-skeletons, generate concrete inner-skeletons, and explore new operator combinations. Together, they formulate multiple search strategies ($\pi_1, \dots, \pi_N$) that evolve their corresponding equation populations in parallel within $\mathcal{H}$.
During this process, a dual-layer skeleton mechanism (see Section \ref{section_method_3}) decomposes candidate equations into an outer-skeleton $F$ and inner-skeletons $T$, while optimizing their parameters against observational data $\mathcal{D}$.
A cross-population update module (see Section \ref{section_method_4}) then integrates sub-populations into a global population, enabling knowledge sharing across strategies. Elite individuals and the updated search state are fed back to the agent pool to guide subsequent strategy adaptation. Through iterative exploration and refinement, the searcher produces a set of promising candidate equations ($f_1,f_2,...,f_k$) along the complexity-error Pareto front for subsequent scientific validation.

\textbf{Human-machine collaborative scientific validator}.
To assess whether candidate equations capture scientifically meaningful regularities beyond numerical fitting, Pareto-optimal candidates are evaluated under a scientific validation protocol $\mathcal{V}$ (see Fig. \ref{fig:fig1}c).
The protocol comprises four validation levels, denoted as $\mathcal{V}=\{\mathcal{V}_{\mathrm{num}},\mathcal{V}_{\mathrm{macro}},\mathcal{V}_{\mathrm{interp}},\mathcal{V}_{\mathrm{trans}}\}$.
These levels are defined as follows: Level 1 ($\mathcal{V}_{\mathrm{num}}$) focuses on verifying numerical performance using observational data $\mathcal{D}$; Level 2 ($\mathcal{V}_{\mathrm{macro}}$) involves the reconstruction and prediction of phenomena across different scales; Level 3 ($\mathcal{V}_{\mathrm{interp}}$) addresses the interpretation of symbolic terms and their physical meanings;
Level 4 ($\mathcal{V}_{\mathrm{trans}}$) evaluates the transferability and generalization of equations across various domains and heterogeneous entities.
Domain experts and LLMs jointly evaluate candidate equations against the validation requirements specified by $\mathcal{V}$. Candidates that fail to satisfy these requirements trigger a fallback mechanism, either selecting alternative candidates from the Pareto front or returning to the equation searcher for rediscovery.
Among the candidates satisfying the configured protocol, the most satisfactory equation is selected as $f^*$.
The validation level determines the strength of scientific evidence supporting $f^*$, with higher levels providing stronger evidence of its scientific validity and generalizability.
In the following, we comprehensively evaluate the proposed framework on standard equation discovery benchmarks and investigate interpretable mathematical regularities across multiple empirical human behavioural systems.

\subsection{Performance on Six Benchmarks in Various Fields}
To rigorously evaluate the efficacy of our proposed method in recovering specified mathematical formulas, we conducted comprehensive experiments across multiple widely used symbolic regression benchmark problem sets, including Lsr-transform\cite{shojaee2025llm}, Nguyen\cite{uy2011semantically}, Nguyen-c\cite{mcdermott2012genetic}, Constant\cite{li2022transformer}, Keijzer\cite{keijzer2003improving} and R\cite{10.1145/2463372.2463483}. 
The Lsr-transform dataset evaluates genuine data-driven equation discovery rather than memorization of common mathematical forms. Derived from the 100 equations in the Feynman benchmark \cite{udrescu2020ai} through systematic algebraic transformations and validity checks, it comprises 111 equations that preserve their physical meaning and variable complexity while adopting less familiar, non-canonical forms, thereby providing a challenging test of equation discovery capabilities.
Meanwhile, datasets such as Nguyen, Nguyen-c, R, Keijzer, and Constant represent classical benchmark datasets containing various mathematical expressions. A comprehensive list of detailed information for all benchmarks is provided in Appendix \ref{sectionB1} and \ref{sectionB2}. We compared our approach with 13 state-of-the-art baseline models. These baselines are systematically categorized into four groups: three LLM-based models (LLM-SR\cite{LLM-SR}, LASR\cite{LASR}, ICSR\cite{ICSR}), two GP-based models (PySR\cite{PySR}, Operon\cite{Operon}), four Transformer-based models (TPSR\cite{TPSR}, PhyE2E\cite{PhyE2E}, E2E\cite{E2E}, NeSymRes\cite{NeSymRes}), and four NN-based models (PSE\cite{PSE}, uDSR\cite{uDSR}, SINDy\cite{SINDy}, PhySO\cite{PhySO}). The technical details of these methods are provided in Appendix \ref{sectionA1}.
Our primary objective is to uncover the Pareto front of optimal mathematical expressions that successfully balance equation complexity and accuracy. To achieve this, we evaluate the models using two core metrics: Accuracy at a 0.1 threshold, which measures the percentage of formulas that correctly map inputs to targets within a strict 0.1 error tolerance, and Complexity, which evaluates the structural intricacy of the generated expressions. According to Occam's Razor, overly complex formulas are prone to overfitting and lack physical interpretability.

As shown in Fig.~\ref{fig:fig2}, HUME achieves superior accuracy while maintaining relatively low equation complexity. On the structurally challenging Lsr-transform dataset comprising 111 equations (Fig.~\ref{fig:fig2}a), HUME attains a mean accuracy of 81.33\%, outperforming the strongest LLM-based baseline LASR by 13.02 percentage points, GP-based Operon by 15.07 points, Transformer-based E2E by 30.67 points, and NN-based uDSR by 2.98 points.

Among LLM-based methods, LASR, LLM-SR, and ICSR exhibit considerable variation in accuracy across equations, whereas HUME maintains a more concentrated distribution with an interquartile range (IQR) of 12.72. GP-based methods face a trade-off between accuracy and complexity: PySR generates simpler expressions (mean complexity 11.90) but exhibits unstable accuracy, while Operon achieves stronger fitting performance at the cost of substantially higher complexity (75.63). Transformer-based methods, including E2E and TPSR, attain mean accuracies below 51\%, suggesting difficulty in generalizing to unfamiliar equation structures. Although NN-based uDSR achieves competitive accuracy (78.35\%), it produces considerably more complex expressions, with a mean complexity of 304.98. These comparisons highlight HUME's ability to balance accuracy, stability, and structural simplicity.

Across the five classical benchmarks (Nguyen, Nguyen-c, Constant, Keijzer, and R), HUME achieves the highest mean accuracy of 99.24\%, with a median of 100\% (Fig.~\ref{fig:fig2}b). Although PySR, LASR, and PSE also reach a median accuracy of 100\%, their mean accuracies are lower, at 93.37\%, 89.13\%, and 84.91\%, respectively. HUME also maintains low equation complexity (mean 15.70; median 15), compared with LLM-SR (35.70) and uDSR (33.57), while NeSymRes and PhySO produce simpler but less accurate expressions. These results demonstrate that HUME consistently achieves a favourable balance between equation recovery accuracy and parsimony. Detailed results are provided in Appendix~\ref{sectionB}.

Beyond the overall performance evaluation, we further investigate the noise robustness and key design choices of our framework (Fig. \ref{fig:fig2}c–k). Figs. \ref{fig:fig2}c–h show that our method maintains strong fitting accuracy under varying noise levels across both the Lsr-transform benchmark dataset and general benchmark datasets, demonstrating robust performance even under substantial noise. Figs. \ref{fig:fig2}i–j present ablation studies on strategy quantity and composition, showing that combining multiple complementary strategies improves symbolic recovery and search efficiency, while appropriate strategy selection is essential for effective collaboration. Finally, Fig. \ref{fig:fig2}k compares different LLM backbones, demonstrating that our framework supports models with diverse capabilities, including smaller open-source models, while maintaining effective search performance. Detailed experimental settings and results are provided in Appendix \ref{sectionH}.



\begin{figure}[t]
    \centering
        \includegraphics[width=0.99\textwidth]{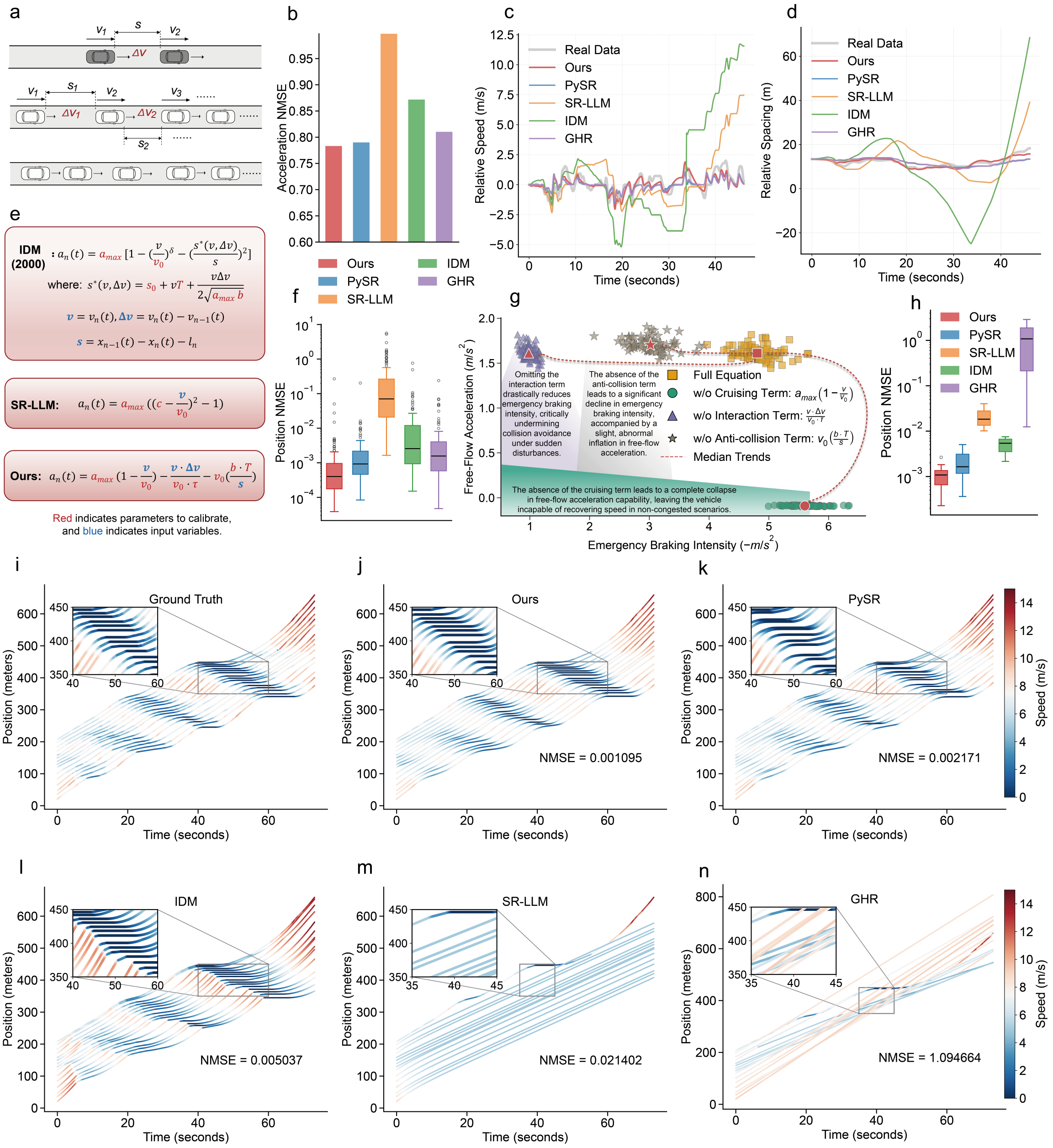}
   \caption{{\color{black}
\textbf{Performance and validation of the car-following equation discovered from driver behaviour data.}  \textbf{a,} Schematic of the evaluation scenarios, covering both basic single-pair car-following and complex continuous multi-vehicle platoon evolution. \textbf{b} and \textbf{f} present the macroscopic numerical error (NMSE) comparisons among the baseline models and our approach for acceleration and position predictions, respectively. \textbf{c} and \textbf{d} detail the microscopic evolution trajectories of relative speed and relative spacing for a specific vehicle pair (leading ID: 240, following ID: 241). \textbf{e,} Structural comparison of the mathematical expressions for the classic IDM, the SR-LLM baseline, and our discovered model, utilizing blue to indicate input state variables ($v$, $\Delta v$, $s$) and red for constant physical calibration parameters. \textbf{g,} A 2D ablation study of the proposed equation. By selectively removing the cruising, interaction, and anti-collision terms, it reveals the roles of individual physical components in balancing traffic efficiency (Y-axis: free-flow acceleration capability) and microscopic driving safety (X-axis: emergency braking intensity). \textbf{h,} Boxplots of the position NMSE distribution for a 15-vehicle continuous platoon. \textbf{i-n,} Spatiotemporal trajectories in the continuous platoon scenario for the ground truth data (\textbf{i}), our method (\textbf{j}), PySR (\textbf{k}), IDM (\textbf{l}), SR-LLM (\textbf{m}), and GHR (\textbf{n}), respectively.
}
}
    \label{fig:fig3}
\end{figure}
\subsection{Discovering Interpretable Car-Following Model from Driver Behaviour Data}

We first apply HUME to discover interpretable car-following equations from real-world driver behaviour data. Classical models, such as GHR \cite{gazis1961nonlinear} and IDM \cite{treiber2000congested}, describe vehicle interactions through predefined mathematical structures. Discovering such relationships directly from observations is more challenging: measurement noise obscures local interactions \cite{coifman2017critical,thiemann2008estimating}, small acceleration errors accumulate during trajectory integration \cite{punzo2011assessment,brockfeld2004calibration}, and microscopic interactions can give rise to collective phenomena such as stop-and-go waves \cite{sugiyama2008traffic,stern2018dissipation}. Whether a compact equation inferred from individual driver interactions can capture both microscopic trajectories and emergent traffic dynamics therefore provides a stringent test of data-driven behavioural law discovery (Fig.~\ref{fig:fig3}a).

Following the data processing procedure of SR-LLM \cite{guo2025sr}, we extract vehicle speed $v$, relative speed $\Delta v$, and inter-vehicle spacing $s$ from 108 car-following pairs in the NGSIM dataset \cite{fhwa_ngsim}. Rather than prescribing a car-following formula, HUME explores alternative mathematical structures through multi-agent search and dual-layer skeleton optimization, using observational data $\mathcal{D}$ and available domain knowledge $\mathcal{K}$ to guide equation discovery. Despite the noise in empirical trajectories, HUME identifies a compact expression incorporating all three state variables: $
a_n(t)=a_{\max}\left(1-\frac{v}{v_0}\right)
-\frac{v\Delta v}{v_0\tau}
-v_0\left(\frac{bT}{s}\right).
$ Compared with the more complex IDM formulation and the single-variable SR-LLM equation (Fig.~\ref{fig:fig3}e), the discovered expression retains a concise structure while explicitly representing car-following interactions. Across the 108 vehicle pairs, HUME achieves acceleration NMSE comparable to PySR and the lowest median position NMSE under continuous integration among PySR, SR-LLM, GHR, and IDM (Figs.~\ref{fig:fig3}b and f), although a few extreme errors remain. It also more closely reconstructs relative-speed and spacing trajectories for a representative vehicle pair (Figs.~\ref{fig:fig3}c and d), suggesting that its compact structure does not compromise predictive reliability. Further numerical results and coefficient optimization details are provided in Appendices~\ref{sectionC2} and \ref{sectionC3}.

Accurate reconstruction of individual trajectories, however, does not necessarily imply that the underlying equation captures collective traffic dynamics. In a vehicle platoon, local prediction errors propagate through successive interactions and may substantially alter the resulting traffic patterns. To examine whether the discovered structure remains informative beyond pairwise behaviour, we extend the evaluation to a continuous platoon of 15 vehicles from NGSIM, retaining the equation structures while re-optimizing their coefficients using the platoon trajectories (Appendix~\ref{sectionC2}). HUME achieves lower median position errors than the baselines (Fig.~\ref{fig:fig3}h) and, more importantly, reproduces the backward propagation of stop-and-go waves with relatively smooth speed transitions (Figs.~\ref{fig:fig3}i--n). By contrast, PySR exhibits occasional trajectory overlaps, IDM produces abrupt speed transitions, SR-LLM inadequately captures wave propagation, and GHR shows numerical instability. The ability to reproduce these emergent patterns suggests that the discovered equation captures aspects of the interactions responsible for collective traffic behaviour, beyond numerical agreement with individual trajectories.

The reproduction of traffic dynamics further raises the question of whether the discovered mathematical terms correspond to interpretable driving mechanisms. We therefore combine LLM-assisted interpretation, domain-expert assessment, and term ablation to examine the equation's physical plausibility. The fitted parameters are interpreted in terms of maximum desired acceleration $a_{\max}$, desired free-flow speed $v_0$, safe time headway $T$, comfortable deceleration $b$, and reaction time $\tau$. The resulting equation comprises a cruising term $a_{\max}(1-v/v_0)$ describing desired-speed adaptation, an interaction term $-v\Delta v/(v_0\tau)$ responding to relative-speed differences, and an anti-collision term $-v_0bT/s$ accounting for spacing-dependent braking. These interpretations are supported by term ablation (Fig.~\ref{fig:fig3}g): removing the cruising term substantially weakens free-flow acceleration, whereas removing the interaction or anti-collision terms reduces braking capability. The distinct contributions of these terms are consistent with established car-following principles \cite{gipps1981behavioural,vogel2003comparison,treiber2000congested}, providing further support for the physical plausibility of the discovered equation. Additional coefficient descriptions are given in Appendix~\ref{sectionC3}.

\subsection{Transferring Car-Following Model to Pedestrian Dynamics}

\begin{figure*}[t]
    \centering
        \includegraphics[width=1\linewidth]{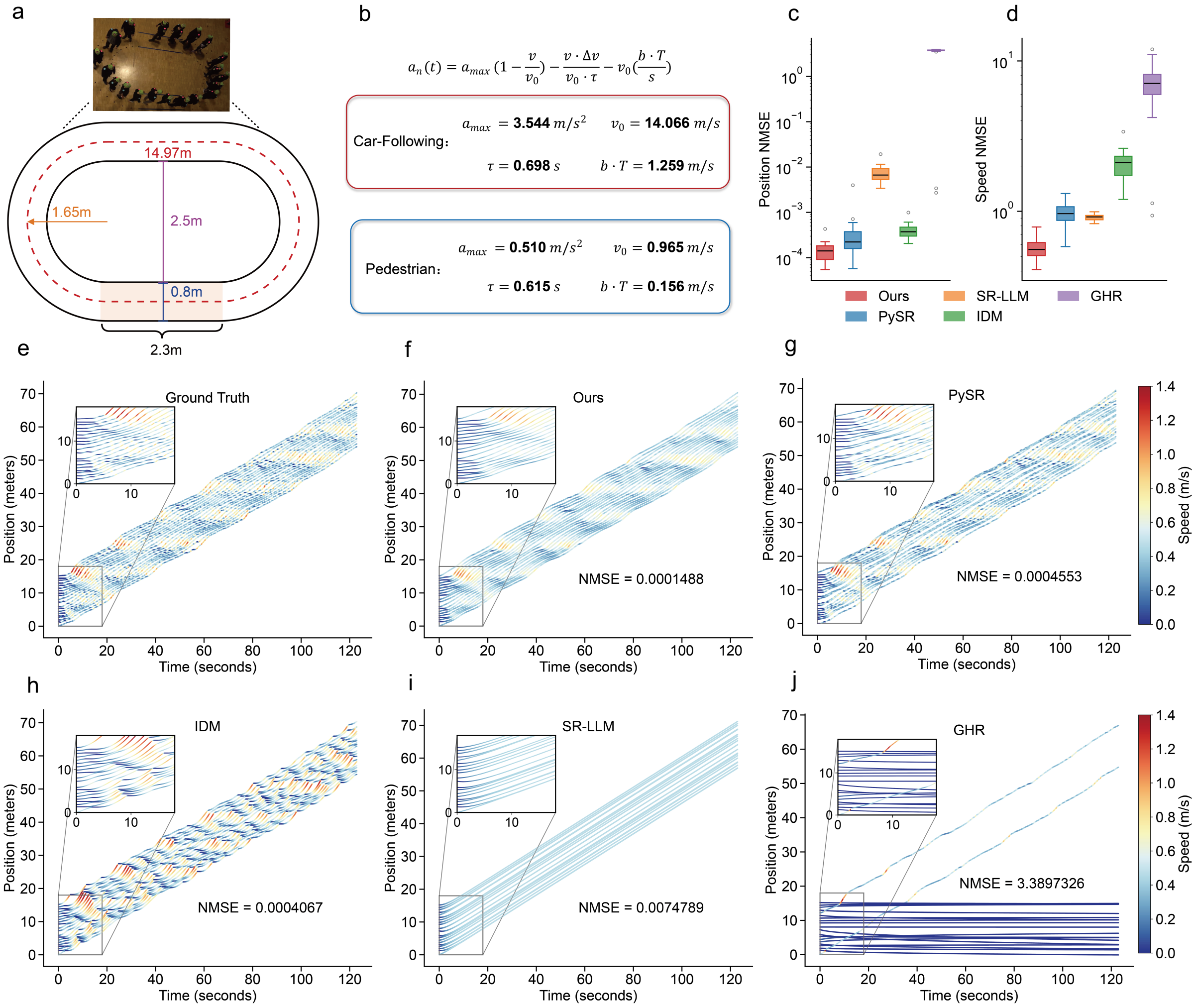}
   \caption{{\color{black}
\textbf{Cross-domain generalization and validation of the discovered model in pedestrian dynamics scenarios.}  \textbf{a} The closed-ring single-file pedestrian experiment setup. \textbf{b} The symbolic equation structure and the recalibrated physical and cognitive parameters across vehicular and pedestrian domains, demonstrating structural consistency. \textbf{c}, \textbf{d} Boxplots of Position NMSE (\textbf{c}) and Speed NMSE (\textbf{d}) for different models over continuous simulation. \textbf{e}-\textbf{j} Time-space diagrams illustrating the microscopic dynamic evolution of the pedestrian platoon, where the color gradient represents walking speed. \textbf{e} Ground Truth data exhibiting distinct backward-propagating stop-and-go waves. \textbf{f} Our proposed method effectively replicates the spatiotemporal evolution with smooth speed transitions. \textbf{g} PySR shows physical violations with overlapping trajectories. \textbf{h} IDM displays rigid acceleration and deceleration behaviours. \textbf{i} SR-LLM fails to capture wave dynamics, degrading to approximate uniform motion. \textbf{j} GHR experiences severe numerical instability, leading to widespread trajectory disorder.
}
}
    \label{fig:fig4}
\end{figure*}
The ability of HUME to reconstruct microscopic trajectories and collective traffic dynamics raises a broader question: can a behavioural equation discovered in one physical domain retain its explanatory power in another? Vehicle and pedestrian following share common features, including speed adaptation, distance regulation, and the emergence of stop-and-go waves \cite{portz2009modeling,jelic2012properties}, yet differ substantially in movement scales and interaction characteristics. To examine whether the discovered equation captures transferable behavioural relationships rather than domain-specific numerical patterns, we apply its mathematical structure to pedestrian-following behaviour using a real-world dataset \cite{paetzke2023influence} of 20 pedestrians walking continuously along a closed circular track (Fig.~\ref{fig:fig4}a). Crucially, we preserve the equation structure discovered from driver behaviour and re-optimize only its coefficients using pedestrian trajectories, without introducing new mathematical terms.

Despite the differences between vehicle and pedestrian dynamics, the transferred equation maintains strong predictive performance. As shown in Figs.~\ref{fig:fig4}c and d, HUME achieves the lowest median NMSE for both pedestrian position and speed, with relatively concentrated error distributions across the 20 individuals. In comparison, PySR and SR-LLM exhibit greater prediction variability, IDM produces larger speed errors, and GHR shows substantial deviations in both metrics. These results suggest that the mathematical relationships discovered from vehicle interactions remain effective for pedestrian following through coefficient recalibration alone. Additional numerical results and model expressions are provided in Appendix~\ref{sectionD3}.

Predictive accuracy alone, however, cannot establish whether the transferred structure captures collective pedestrian behaviour. As in vehicle traffic, local interactions during single-file walking can produce backward-propagating stop-and-go waves, whose reconstruction requires stable dynamics across successive individuals. The observed pedestrian trajectories exhibit such waves (Fig.~\ref{fig:fig4}e), which HUME reproduces with relatively smooth speed transitions and limited error accumulation (Fig.~\ref{fig:fig4}f). By contrast, the baseline models exhibit trajectory overlaps, abrupt speed fluctuations, inaccurate wave propagation, or unstable trajectories (Figs.~\ref{fig:fig4}g--j). The reconstruction of these emergent patterns in a different physical system provides stronger support for the transferability of the discovered equation structure beyond individual trajectory fitting.

The transfer also offers an opportunity to distinguish domain-dependent movement characteristics from potentially shared behavioural responses. As shown in Fig.~\ref{fig:fig4}b, recalibration substantially changes the movement-related parameters: the desired speed $v_0$ decreases from 14.066~m/s for vehicles to 0.965~m/s for pedestrians, the maximum acceleration $a_{\max}$ decreases from 3.544 to 0.510~m/s$^2$, and the combined braking parameter $bT$ decreases from 1.259 to 0.156~m/s. In contrast, the reaction-time parameter $\tau$ remains relatively similar (0.698~s versus 0.615~s). This contrast suggests that the same mathematical structure can accommodate domain-specific movement scales while preserving potentially common response characteristics. Together, the numerical predictions, collective wave reconstruction, and parameter interpretations support the cross-domain applicability of the discovered equation, suggesting that vehicle and pedestrian following may share underlying mathematical regularities.

\begin{figure}[t!]
    \centering
        \includegraphics[width=1\linewidth]{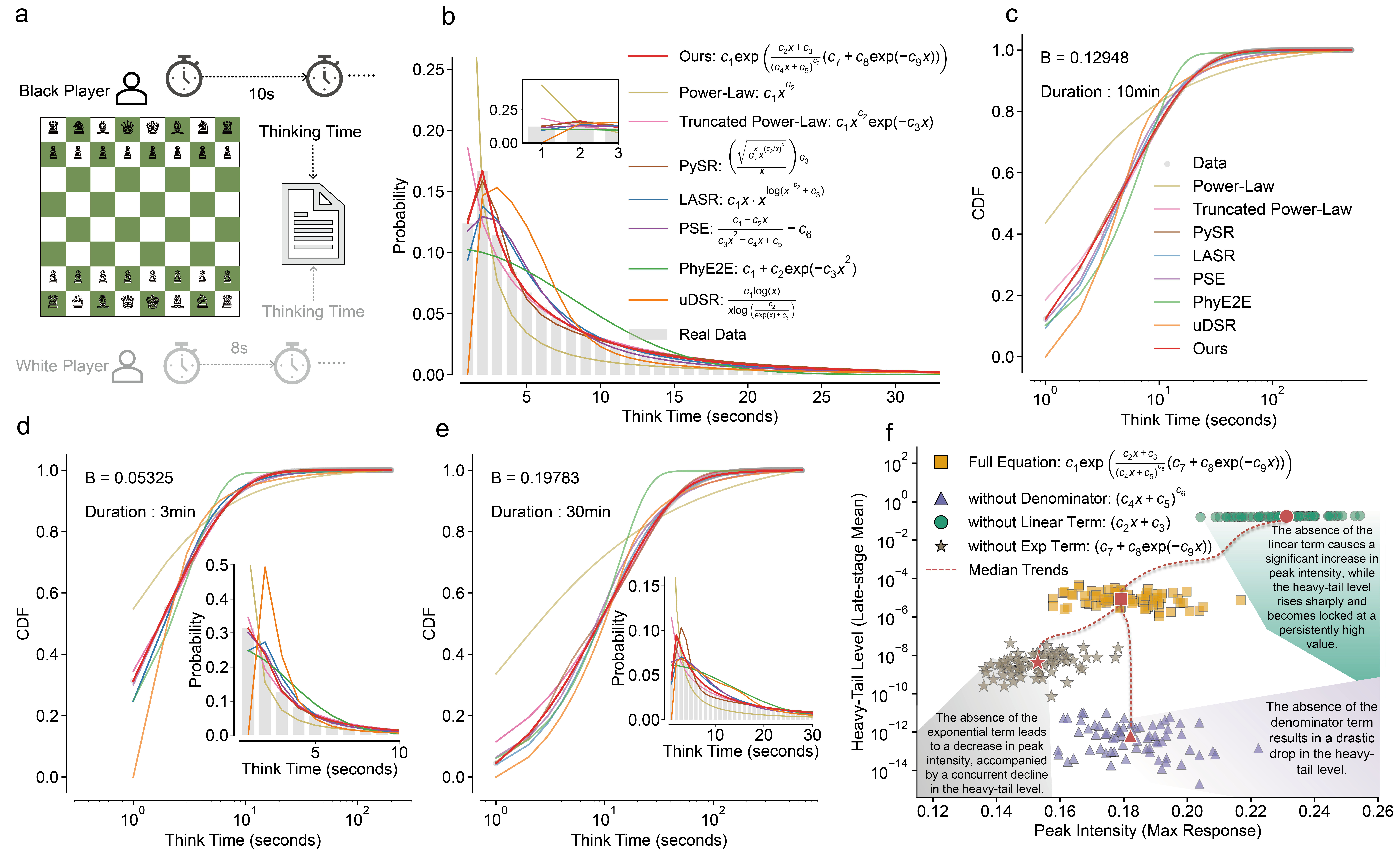}
   \caption{{\color{black}
\textbf{Performance and validation of the bursty patterns discovered from chess decision-making behaviour.}
 \textbf{a} Schematic of extracting players' thinking times. \textbf{b} Probability Density Function (PDF) fitting results and analytical expressions of evaluated models. \textbf{c-e} Burstiness coefficient $B$ and fitting performance of the Cumulative Distribution Function (CDF) and PDF (insets) under 10-minute, 3-minute, and 30-minute time controls. \textbf{f} Ablation study demonstrating the interpretable roles of the denominator, linear term, and exponential term in regulating peak intensity and heavy-tail levels.
}
}
    \label{fig:fig5-1}
\end{figure}
\subsection{Discovering Symbolic Bursty Patterns from Chess Decision-Making Behaviour}
Human activities often exhibit bursty behaviour, characterized by short periods of intense activity alternating with prolonged inactivity, a phenomenon observed across diverse social and behavioural systems \cite{barabasi2005origin}. Classical models initially described inter-event times using power-law distributions $P(\tau)\sim\tau^{-\alpha}$ \cite{barabasi2005origin}, with subsequent extensions introducing exponential cutoffs $P(\tau)\sim\tau^{-\alpha}e^{-\lambda\tau}$ to account for finite-time effects \cite{karsai2012universal}. Studies of telephone and messaging behaviour further revealed heterogeneous temporal patterns, motivating bimodal and piecewise formulations to distinguish short-term activity from prolonged inactivity \cite{wu2010evidence}. Nevertheless, these predefined functional forms often struggle to simultaneously reproduce pronounced short-time peaks and slowly decaying heavy tails \cite{clauset2007power}, especially when temporal behaviour is influenced by explicit constraints. Chess decision-making offers a particularly informative setting, as players must continually allocate their thinking time within a limited game clock, with time pressure shaping the duration and variability of individual decisions \cite{sigman2010response}. This setting provides a stringent test of whether a unified and interpretable mathematical structure can capture both rapid responses and prolonged deliberation while accommodating different levels of time pressure.

We investigate this problem using game records from the Lichess platform \cite{lichess_database}, extracting move-level thinking times from changes in players' remaining clock time under 3-, 10-, and 30-minute time controls (Fig.~\ref{fig:fig5-1}a). A central difficulty in discovering equations from these data is the substantial imbalance between frequent short decisions and rare prolonged deliberations: the former dominate the empirical distribution, whereas the latter produce a sparsely sampled heavy tail that is sensitive to statistical fluctuations. Directly fitting such distributions may therefore emphasize the short-time region while inadequately capturing long-time behaviour. To mitigate this, HUME uses the 10-minute games as the primary discovery scenario and searches for candidate equation structures on logarithmically binned probability density data, which provides a more stable representation across timescales. The identified structure is then calibrated by optimizing its coefficients against the empirical CDF of the original unbinned observations. Detailed processing and optimization procedures are provided in Appendix~\ref{sectionE}. By combining structure discovery and coefficient refinement in this manner, HUME can explore alternative functional relationships without restricting the search to predefined power-law families. As shown in Fig.~\ref{fig:fig5-1}b, the resulting compact equation closely reproduces the pronounced probability peak at short thinking times and the subsequent slowly decaying heavy tail. In contrast, classical power-law and truncated power-law models, together with several baseline methods, exhibit deviations in the peak, tail, or both regions. The agreement across these distinct timescales indicates that the discovered structure can describe heterogeneous decision-time patterns within a single mathematical expression.

An important test of the discovered equation is whether its mathematical structure remains applicable under different time constraints. Rather than discovering separate equations, we retain the structure learned from 10-minute games and recalibrate only its coefficients for the 3- and 30-minute settings, examining whether a common functional relationship can accommodate varying decision-time regimes. The resulting CDF curves and PDF insets (Figs.~\ref{fig:fig5-1}c-e) closely follow the empirical distributions, capturing changes in both short-time concentration and long-time decay. To characterize these differences, we quantify temporal burstiness using $B=(\sigma_\tau-m_\tau)/(\sigma_\tau+m_\tau)$ \cite{goh2008burstiness}, where $\sigma_\tau$ and $m_\tau$ denote the standard deviation and mean of thinking times, respectively. The empirical burstiness increases from $B=0.05325$ in 3-minute games to $B=0.19783$ in 30-minute games, indicating greater temporal heterogeneity under less restrictive time constraints. While conventional power-law models struggle to capture the simultaneous changes in probability peaks and heavy tails, HUME more closely reproduces the observed distributional evolution, suggesting that the discovered mathematical structure can adapt to different time-pressure conditions without structural modification.

Beyond reproducing empirical distributions, the interpretability of the discovered equation depends on whether its mathematical components can be related to distinct features of decision-making behaviour. We therefore examine the contribution of individual symbolic terms through component ablation (Fig.~\ref{fig:fig5-1}f). The denominator $(c_4x+c_5)^{c_6}$ primarily governs the heavy-tail behaviour: removing it substantially suppresses the probability of prolonged thinking times while leaving the short-time peak relatively unchanged, suggesting its role in representing extended deliberation. The linear numerator $(c_2x+c_3)$ influences the balance between short-time bursts and long-time decay. Without this component, the initial probability peak becomes excessively pronounced while the tail remains unrealistically elevated, indicating that the term regulates the transition between different temporal regimes. The exponential component $(c_7+c_8\exp(-c_9x))$ contributes more strongly to the concentration of rapid decisions; its removal markedly reduces the initial peak intensity and also alters the tail. These ablation results suggest that the three components play complementary roles in shaping rapid responses, intermediate timescale transitions, and prolonged deliberation. Their combined effects allow a single mathematical expression to represent multiple temporal characteristics of bursty decision-making, consistent with the heterogeneous timescales observed in human dynamics \cite{karsai2018bursty}. Together with its adaptability across different time controls, these interpretable structural contributions provide support for the discovered equation as a compact description of bursty chess decision-making beyond numerical distribution fitting. Detailed expressions and additional results are provided in Appendix~\ref{sectionE3}.

\begin{figure}[t!]
    \centering
        \includegraphics[width=1\linewidth]{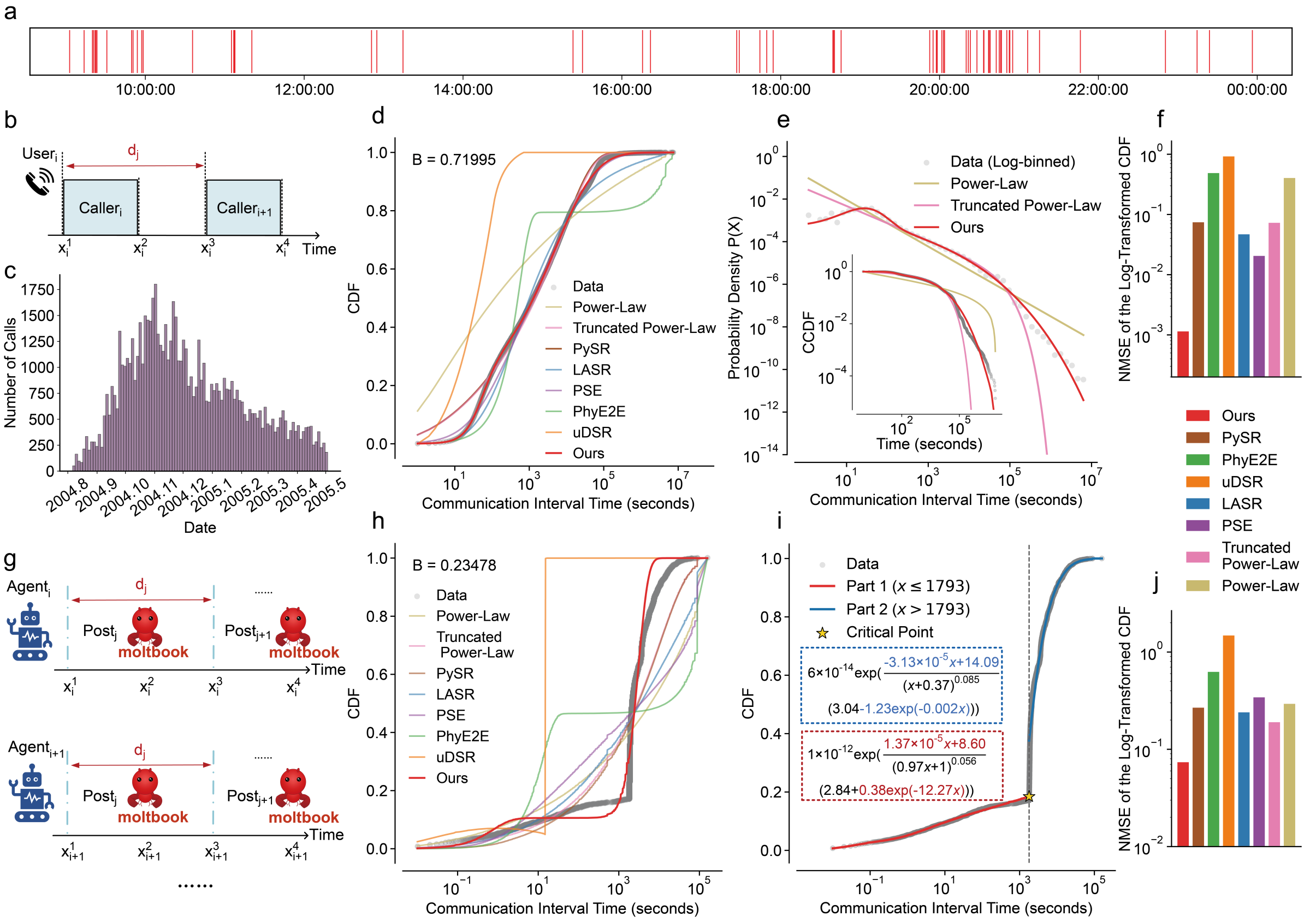}
   \caption{{\color{black}
\textbf{Generalization performance of chess-discovered bursty behaviour equations to mobile and AI agent communication scenarios.}
\textbf{a-f} Human social burstiness in mobile communication. \textbf{a} Event sequence barcode illustrating typical bursty behaviour (rapid bursts alternating with long silences). \textbf{b} Extraction of users' consecutive inter-call intervals. \textbf{c} Macroscopic temporal distribution of call events. \textbf{d-e} Fitting results for the CDF, log-binned PDF, and Complementary CDF (CCDF, inset) on a logarithmic scale, showing our equation converges well in the long-range heavy-tail region. \textbf{f} Quantitative evaluation using NMSE on the log-transformed CDF. \textbf{g-j} Decentralized multi-agent burstiness on the Moltbook platform. \textbf{g} Extraction of active AI agents' posting intervals. \textbf{h} CDF fitting results on a logarithmic scale, displaying a unique step-like probability surge distinct from typical human behaviour. \textbf{i} Piecewise parameter fitting revealing a critical point at $\hat{x} \approx 1793$ seconds, which reflects a structural transition from a gentle plateau dominated by computational latency to a steep surge driven by event-triggered interaction cascades. \textbf{j} Quantitative NMSE evaluation, confirming the recalibrated equation performs well in describing multi-agent systems.
}
}
    \label{fig:fig5-2}
\end{figure}
\subsection{Transferring the Discovered Patterns to Mobile Communications
}
The adaptability of the equation discovered from chess decision-making across different time constraints motivates a broader examination of its transferability to everyday human activities. Mobile phone communication provides a contrasting setting, where spontaneous social interactions generate irregular inter-call intervals and pronounced bursty patterns \cite{barabasi2005origin,wu2010evidence}. Unlike chess decisions governed by a limited game clock, communication events unfold over much longer timescales, with intervals ranging from seconds to months. Such differences present a stringent test of whether the mathematical structure discovered from chess captures general temporal regularities rather than patterns specific to time-constrained decision-making. We therefore transfer the discovered equation to mobile communication, examining whether its functional structure remains applicable across these distinct behavioural domains.

Using real-world mobile communication records \cite{eagle2006reality,Benson-2018-found-graph-data}, we retain the symbolic structure learned from chess and recalibrate only its coefficients against the new observational data $\mathcal{D}$, without introducing additional mathematical terms. The empirical data exhibit substantial temporal heterogeneity: the daily call-activity raster plot for a representative individual (User 20, December 30, 2004) reveals clusters of communication separated by inactivity (Fig.~\ref{fig:fig5-2}a), while consecutive outgoing calls define the inter-event intervals $d_j$ (Fig.~\ref{fig:fig5-2}b). The distribution of daily call volumes further illustrates variations in communication activity over the observation period (Fig.~\ref{fig:fig5-2}c). A major difficulty in transferring the equation lies in the extreme range of inter-call intervals, which makes coefficient estimation sensitive to the heavy tail. To alleviate this issue, we optimize the transferred equation against a log-transformed cumulative distribution function, allowing the fitting procedure to accommodate the broad temporal range while reducing the dominance of extreme intervals. Implementation details are provided in Appendix~\ref{sectionF2}. Despite these substantial differences in temporal scales, the transferred equation closely reproduces the empirical inter-call distribution. As shown in Fig.~\ref{fig:fig5-2}d, the standard power-law model overestimates cumulative probabilities at short intervals, whereas the truncated power-law approaches unity prematurely and fails to represent the extended heavy tail. Other symbolic regression methods also exhibit characteristic deviations: uDSR rises too rapidly at short intervals, PhyE2E produces a step-like distribution with limited intermediate growth, and PySR and LASR show discrepancies during tail convergence. In contrast, HUME closely follows the empirical CDF across the observed range, suggesting that the mathematical structure learned from chess can accommodate substantially different temporal statistics through coefficient recalibration alone.

This agreement extends beyond the cumulative distribution. The logarithmically binned probability density and complementary cumulative distribution function (Fig.~\ref{fig:fig5-2}e) reveal a temporal structure that deviates from a simple power-law regime, combining a short-interval probability plateau with a gradually decaying heavy tail. While the truncated power-law underestimates long inter-call intervals, HUME more accurately captures both regions without modifying its symbolic structure. Quantitatively, the transferred equation achieves the lowest log-transformed normalized mean squared error, approximately $10^{-3}$ (Fig.~\ref{fig:fig5-2}f), outperforming the baseline models by one to two orders of magnitude. These results indicate that the original mathematical structure remains effective even when applied to observational data with markedly different temporal characteristics. The corresponding equations are provided in Appendix~\ref{sectionF3}.

The temporal organization of mobile communication provides further context for interpreting this transfer. The empirical burstiness coefficient reaches $B=0.71995$, substantially higher than that observed in chess decision-making, reflecting clusters of frequent communication separated by prolonged inactivity. This heterogeneity is visible in the activity raster plot (Fig.~\ref{fig:fig5-2}a) and the broad inter-event distributions (Figs.~\ref{fig:fig5-2}d and e). Moreover, communication behaviour may be shaped by recurring daily activity cycles, consistent with previously reported circadian regularities \cite{jo2011circadian}. The resulting distribution cannot be adequately characterized by a single scaling regime, as reflected in the deviations of conventional power-law models \cite{clauset2007power}. HUME's ability to reproduce both concentrated short intervals and extended inactivity suggests that its transferred structure accommodates temporal heterogeneity arising under different behavioural conditions.

Importantly, the transferred HUME equation reproduces the concentration of short inter-call intervals together with the gradual decay of long periods of inactivity, despite the substantial differences between chess decision-making and mobile communication. This agreement suggests that the discovered symbolic structure can accommodate distinct manifestations of bursty human behaviour, ranging from rapid cognitive decisions under time pressure to irregular social interactions over extended periods.

\subsection{Discriminating Machine Behaviour using Discovered Bursty Patterns}

With the rapid development of large language models (LLMs), autonomous AI agents have become increasingly prominent in cognitive reasoning, task planning, multi-agent collaboration, and social simulation \cite{park2023generative,xi2025rise}. While bursty activity and heavy-tailed inter-event distributions are well-established characteristics of human dynamics \cite{barabasi2005origin}, the temporal organization of algorithm-driven agents remains less understood. Unlike human communication, AI agent activities may be shaped by automated execution, computational constraints, and platform-mediated interactions, potentially producing distinct temporal patterns. Having demonstrated the transferability of the discovered bursty equation across human decision-making and communication, we further extend its application to autonomous AI agent communities to investigate whether shared mathematical structures can characterize both human and machine-generated activity.

We analyse a publicly available dataset of autonomous AI agent interactions from the Moltbook platform \cite{liu10autonomy}, covering January 28--31, 2026, over approximately four days (337,174 seconds). After rounding timestamps to two decimal places and excluding agents with fewer than two posts, the dataset contains 16,059 posting records from 2,608 active agents. As illustrated in Fig.~\ref{fig:fig5-2}g, we reconstruct each agent's chronological posting sequence and extract the inter-event intervals $d_j$ between consecutive posts. Compared with human communication, these observations provide a setting in which activity is generated by autonomous computational agents rather than direct human decisions, allowing us to examine whether the temporal regularities captured by the previously discovered equation extend beyond human behaviour.

To assess this transferability, we retain the symbolic structure discovered from human decision-making and recalibrate only its coefficients using the agent posting data $\mathcal{D}$, without introducing additional mathematical terms. A particular difficulty is that the empirical distribution exhibits a sharp change in its cumulative probability growth, which is challenging for conventional smooth heavy-tailed formulations. Following the mobile communication experiment, we optimize the transferred equation using a log-transformed cumulative distribution function (CDF) to accommodate the broad range of posting intervals. As shown in Fig.~\ref{fig:fig5-2}h, the empirical CDF increases slowly at short intervals before rising sharply between $10^3$ and $10^4$ seconds. Classical power-law and truncated power-law models, together with baselines such as PySR, LASR, and PSE, fail to adequately capture this transition. Although uDSR produces a step-like change, its transition occurs prematurely and yields a non-monotonic CDF, while PhyE2E exhibits an anomalous plateau at an incorrect timescale. In contrast, HUME closely reproduces the initial gradual increase, the subsequent sharp transition, and the eventual convergence of the heavy tail, achieving the lowest NMSE among the compared methods (Fig.~\ref{fig:fig5-2}j). These results suggest that the mathematical structure learned from human behaviour remains effective in describing machine-generated activity despite substantial differences in its temporal distribution. Detailed expressions are provided in Appendix~\ref{sectionG1}.

The successful distributional reconstruction also highlights a distinctive feature of AI agent communication. The empirical burstiness coefficient reaches $B=0.23478$, indicating heterogeneous posting intervals with concentrated activity interspersed with longer inactive periods. However, unlike the relatively smooth heavy-tailed patterns observed in human communication, the agent CDF exhibits a pronounced two-stage structure (Fig.~\ref{fig:fig5-2}h). A transition occurs at approximately 1793 seconds (about 30 minutes), separating a region of gradual probability accumulation from a subsequent rapid increase. Such a pattern may reflect heterogeneous automated activity schedules, computational delays, or interactions mediated by the platform, although its underlying causes cannot be established from the temporal distribution alone. To examine whether the discovered mathematical structure can characterize these distinct temporal regimes, we further fit the equation separately to the intervals before and after the transition (Fig.~\ref{fig:fig5-2}i). The resulting expressions capture both the gradual accumulation at shorter intervals and the rapid increase toward saturation beyond the transition.

Further examination suggests that the transition near 30 minutes is closely related to the platform's posting rules and heterogeneous agent compliance. Moltbook's official documentation specifies a limit of one post every 30 minutes (\textit{the platform enforces quality limits: ``1 post per 30 minutes''}) \cite{moltbook_skill_doc,jiang2026humans}. However, some agents post more frequently than this prescribed interval, often generating highly homogeneous or repetitive content, whereas many others maintain longer posting intervals. This difference in behaviour contributes to the slow accumulation of probability below the threshold and the rapid CDF increase beyond it. The distribution subsequently approaches its heavy-tail region at approximately $10^5$ seconds (about one day), potentially reflecting longer-timescale variations in community activity and attention \cite{de2026collective}. Additional analysis of agent posting behaviour is provided in Appendix~\ref{sectionG2}.

Finally, we examine the symbolic changes associated with the two temporal regimes, drawing on the functional interpretations established through the earlier ablation study (Fig.~\ref{fig:fig5-1}f). The internal exponential component $(c_7+c_8\exp(-c_9x))$, which influences the short-time probability growth, exhibits a much stronger decay rate in the short-interval region ($-12.27$) than in the long-interval region ($-0.002$), accompanied by a coefficient sign reversal. These changes correspond to the transition from suppressed early probability growth to a rapid cumulative increase. The numerator term $(c_2x+c_3)$, which regulates the balance between short-time activity and long-time decay, also changes its coefficient sign across the two regions, contributing to different growth and saturation behaviours. Meanwhile, the denominator term $(c_4x+c_5)^{c_6}$ retains a relatively low power in both regions, helping preserve the gradual decay characteristics of the distribution. These changes provide a symbolic characterization of the distinct temporal regimes observed in agent communication.

The analysis reveals that AI agents can exhibit bursty temporal patterns resembling human activity, yet their communication distributions may also contain abrupt transitions associated with platform constraints and heterogeneous rule compliance. Such distinctions offer a way to discriminate machine-generated behaviour from human bursty dynamics using the discovered mathematical structure. They also highlight a practical limitation of autonomous agent communities: natural-language instructions alone may not guarantee consistent compliance with behavioural constraints. More reliable enforcement may require system-level scheduling, API rate limits, and execution monitoring mechanisms.

\section{Discussion}\label{sec12}

In this study, we introduced HUME, a dynamic multi-agent framework for autonomously discovering compact, interpretable, and transferable mathematical laws from complex human behavioural data. By integrating physics-aware dimensional decomposition, adaptive multi-agent collaboration, and dual-layer skeleton optimization, HUME enables effective exploration of complex mathematical structures and achieves high equation recovery accuracy across six benchmark suites. More importantly, we established a hierarchical scientific validation paradigm that systematically evaluates candidate equations through numerical performance, macroscopic phenomenon reconstruction, symbolic term interpretation, and cross-domain generalization. This paradigm extends scientific discovery beyond numerical fitting towards validating behavioural mechanisms and their ranges of applicability. In real-world applications, the discovered car-following equation reproduces stop-and-go traffic waves and transfers to pedestrian-following behaviour, while the bursty patterns discovered from chess decision-making describe telephone communication and reveal distinctive temporal patterns associated with platform constraints in AI-agent communication. These findings demonstrate the potential of combining autonomous equation discovery with multi-level scientific validation to uncover behavioural regularities across different systems.

As AI technology continues to advance, the capabilities of automated scientific discovery are rapidly increasing. Recent developments, including OpenAI's reported research on the Navier-Stokes Millennium Prize problem and a series of AI-generated mathematical results, highlight the potential of AI to address challenging scientific problems \cite{openai2026navierstokes}. However, as the number of candidate discoveries grows, the burden of human verification may also increase. Although numerical testing and formal verification can be partially automated, assessing the correctness, credibility, interpretability, and scientific acceptance of discoveries still requires expert judgement. Therefore, balancing the workload between automated validation and expert review while improving discovery efficiency is becoming an important challenge in AI-driven science. The hierarchical validation paradigm introduced in HUME offers an initial approach by integrating automated numerical evaluation, LLM-assisted interpretation, and domain-expert assessment, with validation feedback guiding further candidate selection or rediscovery.

Nevertheless, HUME still has several limitations. First, deeply nested expressions involving heterogeneous nonlinear operators remain challenging, as the model may generate excessively complex transcendental structures that fit observations without accurately recovering the underlying algebraic relationships (see Appendix \ref{limitations}). Second, its performance degrades under severe observational noise, particularly when physical priors are unavailable. In addition, frequent LLM invocations and coefficient optimization introduce considerable computational overhead, while symbolic interpretation and scientific plausibility assessment still depend partly on domain expertise, raising concerns about consistency and scalability.

Future research will focus on noise-aware search strategies, more effective structural constraints, and more efficient multi-agent collaboration and parameter optimization. Another important direction is the development of adaptive human-AI validation mechanisms that allocate evaluation tasks according to the uncertainty, complexity, and scientific significance of candidate discoveries. Routine checks could be handled automatically, allowing domain experts to concentrate on complex interpretations and high-impact scientific findings. Further integrating expert feedback into the autonomous discovery and validation loop may improve scientific reliability while reducing human workload, contributing to a more efficient and trustworthy paradigm for human-AI collaborative scientific research.

\section{Methods}\label{sec11}

We introduce HUME, a dynamic multi-agent framework for discovering and validating mathematical laws from behavioural observations (Fig.~\ref{fig:fig1}). HUME consists of two interconnected components: the Multi-agent-driven Equation Searcher, which discovers candidate equations through adaptive agent collaboration and hierarchical search-space decomposition, and the Human-machine Collaborative Scientific Validator, which examines their numerical performance, behavioural interpretation, and generalizability. The framework integrates four mechanisms: physics-aware dimensional decomposition, dynamic multi-agent strategy generation, dual-layer skeleton combination, and asynchronous multi-strategy collaboration. Candidate equations are organized along a complexity-error Pareto front and subsequently subjected to task-dependent validation by the Human-machine Collaborative Scientific Validator, with unsuccessful candidates triggering further exploration.
\subsection{Multi-agent-driven Equation Searcher}
\label{section_method_regressor}
\subsubsection{Physics-aware Dimensional Decomposition}\label{section_method_1}

The search for mathematical equations involves a large combinatorial space, while physical dimensions provide useful constraints on admissible expressions. According to the principle of dimensional homogeneity, physically valid equations must maintain dimensional consistency. However, dimensional information is often incorporated only through manually specified units or textual prompts (LLM-based methods), without being explicitly integrated into equation generation. To address this limitation, HUME incorporates an optional Physics-aware Dimensional Decomposition module (Fig. \ref{fig:fig1—appdenix} a), which employs an LLM to infer physical units from variable descriptions and applies the Buckingham $\Pi$ theorem to transform dimensional relationships into structured inner-skeleton priors. These dimensionally consistent variable combinations constrain the search space and provide physically informed initial structures for subsequent multi-agent exploration.

\paragraph{Automatic Inference and Standardization of Physical Units}\label{section_method_1.1}

Given the observational data $\mathcal{D}=\{(\mathbf{x}^i,y^i)\}_{i=1}^{N_{data}}$ and expert knowledge $\mathcal{K}$, where $\mathbf{x}^i\in\mathbb{R}^{d}$ contains $d$ input variables and $y^i$ denotes the corresponding behavioural observation, $\mathcal{K}$ may include natural language descriptions of the variables and their physical meanings. To achieve end-to-end automation, we design an LLM-based Physics Agent to infer the physical unit set $\mathcal{U}$ directly from the variable information provided by $\mathcal{K}$, for example, identifying that ``Velocity'' corresponds to $\mathrm{m/s}$.

Since the inferred units may contain derived units such as Newton ($\mathrm{N}$) or Joule ($\mathrm{J}$), the system incorporates a unit standardization procedure that decomposes all units into the seven International System of Units (SI) base units: $\mathcal{B}=\{\mathrm{kg},\mathrm{m},\mathrm{s},\mathrm{A},\mathrm{K},\mathrm{mol},\mathrm{cd}\}$. Consequently, the physical dimension of each input variable is represented by a seven-dimensional exponent vector $\mathbf{v}_j\in\mathbb{R}^{7}$, where $j=1,\ldots,d$. After standardization, the dimensions of the input variables are organized into a dimensional matrix $\mathbf{A}=[\mathbf{v}_1,\ldots,\mathbf{v}_d]\in\mathbb{R}^{7\times d}$, while the target variable $y$ is represented by a dimensional vector $\mathbf{b}=\mathbf{v}_y\in\mathbb{R}^{7}$.

\paragraph{Dimensional Decomposition based on the Buckingham $\Pi$ Theorem} \label{section_method_1.2}


After obtaining the standardized dimensional matrix, the Buckingham $\Pi$ theorem \cite{buckingham1914physically,bridgman1922dimensional} is applied to derive the dimensional homogeneity relationship $[Y]=\prod_{i=1}^{n}[X_i]^{\alpha_i}$ between the target variable $Y$ and input variables $X_i$, assuming a power-law combination of variables. By taking the logarithm of both sides and substituting the dimensional vector representations, the original dimensional consistency constraint is equivalent to solving the following system of linear equations: $\mathbf{A}\boldsymbol{\alpha} = \mathbf{b}$, where $\boldsymbol{\alpha} = (\alpha_1, \alpha_2, \cdots, \alpha_n)^T$ is the unknown vector of variable combination exponents. 

According to the Rouché-Capelli theorem \cite{meyer2023matrix}, we evaluate the existence of a valid physical combination. In actual scientific discovery problems, if this rank condition is not met and the equation system has no solution, it physically implies that the currently given set of input variables lacks the fundamental dimensions necessary to construct the target variable. For example, attempting to predict force using only velocity and time misses the required mass dimension. This no-solution situation inherently violates physical laws; therefore, the physical dimensional decomposition is skipped, and the process falls back to variable initialization for the standard non-physical case. Conversely, when the system has a solution, its general solution can be decomposed into the sum of a particular solution $\boldsymbol{\alpha}^{(p)}$ and a homogeneous solution. The particular solution satisfying $\mathbf{A}\boldsymbol{\alpha}^{(p)} = \mathbf{b}$ defines a base term $T_1 = \prod_{i=1}^{n} X_i^{\alpha_i^{(p)}}$, which possesses the exact same physical dimension as the target variable $Y$. On the other hand, the solutions to the homogeneous equation $\mathbf{A}\boldsymbol{\eta} = \mathbf{0}$ constitute the null space of matrix $\mathbf{A}$.

According to the Rank-Nullity theorem \cite{strang2012linear}, the dimension of this null space is $k = n - \text{rank}(\mathbf{A})$. Let an orthogonal basis of this null space be $\boldsymbol{\eta}^{(1)}, \cdots, \boldsymbol{\eta}^{(k)}$, where each basis vector naturally corresponds to a dimensionless variable combination $T_{j+1} = \Pi_j = \prod_{i=1}^{n} X_i^{\eta_i^{(j)}}$. It must be rigorously noted that the solution space of the linear equation system has algebraic degrees of freedom. On one hand, any linear combination $c \cdot \boldsymbol{\eta}$ within the null space still belongs to the null space, implying that any real power of a dimensionless combination such as $T_{j+1}^{-1}$ remains a valid dimensionless term. On the other hand, the sum of the particular solution and any null space vector remains a valid particular solution, meaning that the base term $T_1$ multiplied by any dimensionless term will strictly remain dimensionally consistent with the target variable. 
Therefore, based on the above derivation, the unknown physical law can be rigorously reconstructed into a generalized product polynomial form based on the base term and the dimensionless $\Pi$ groups: $
    Y = T_1 \cdot \prod_{j=1}^{k} (T_{j+1})^{c_j}.
$
To understand this process more intuitively, consider the vehicle kinematics scenario shown in Fig. \ref{fig:fig1—appdenix}. Suppose the target variable is the ego vehicle acceleration $Y$ with dimension $\mathrm{m \cdot s^{-2}}$, and the input variables are the gap distance $X_1$ with dimension $\mathrm{m}$, ego vehicle velocity $X_2$ with dimension $\mathrm{m \cdot s^{-1}}$, and relative velocity $X_3$ with dimension $\mathrm{m \cdot s^{-1}}$. In this scenario, only two valid fundamental dimensions, length $\mathrm{m}$ and time $\mathrm{s}$, need to be extracted. Using length $\mathrm{m}$ and time $\mathrm{s}$ as the fundamental dimensions, the dimensional homogeneity relationship can be expressed as the following linear system: $
    \begin{pmatrix} 1 & 1 & 1 \\ 0 & -1 & -1 \end{pmatrix} \begin{pmatrix} \alpha_1 \\ \alpha_2 \\ \alpha_3 \end{pmatrix} = \begin{pmatrix} 1 \\ -2 \end{pmatrix}$. 
Solving this linear system, a selected particular solution constructs the base term $T_1 = X_1^{-1}X_2^2$ representing $v^2/s$ in physical meaning that satisfies the target acceleration dimension. Meanwhile, the null space basis vector construct the fundamental dimensionless combination term $T_2 = X_2^{-1}X_3$ representing $\Delta v / v$ in physical meaning. Admittedly, variants such as $(X_2^{-1}X_3)^{-1}$ or $T_1 \cdot T_2$ equally satisfy the requirement of physical consistency, but this module only needs to extract a minimal set of bases as prior constraints. Ultimately, the module directly outputs the physical combination $[X_1^{-1}X_2^2, X_2^{-1}X_3]$ containing these two foundational terms. 

The dimensional base term and dimensionless combination terms obtained from the above dimensional decomposition constitute the initial inner-skeleton set $\mathcal{T}^{(0)} = \{T_1, T_2, \cdots, T_{k+1}\}$ with clear physical meanings. Rather than directly fitting the final equation, this module provides $\mathcal{T}^{(0)}$ as physically grounded structural priors to guide the exploration of the hypothesis space $\mathcal{H}$ through the Dual-layer Skeleton Optimization module (detailed in Section \ref{section_method_3}). Meanwhile, the variable semantics and physical unit constraints derived from expert knowledge $\mathcal{K}$, together with the dimensional decomposition results, are provided as structured contextual information to the Dynamic Multi-Agent Strategy Generation module (detailed in Section \ref{section_method_2}). Guided by these physical priors, the Meta-Agent dynamically coordinates the search and mutation strategies of the underlying agents. Through the collaborative evolution of these mechanisms, candidate equations $f \in \mathcal{H}$ are progressively explored and refined based on the physically meaningful inner-skeleton priors $\mathcal{T}^{(0)}$.

It is crucial to note that this dimensional decomposition module is designed as an optional component within the framework. As previously established using the Rouché-Capelli theorem, when the input data completely lacks variable semantic descriptions, or when a scenario detects that physical priors are invalid due to a no-solution case, the module gracefully degrades. In such cases, the system directly initializes the original input features as independent inner-skeletons, formulated as $\mathcal{T}^{(0)} = \{x_1, x_2, \cdots, x_n\}$. This flexible fallback mechanism ensures that the overall framework can utilize physical constraints to reduce the search space when valid priors exist, while preserving broad applicability for purely data-driven tasks when they do not. (For the mathematical definitions and theorems, please refer to Appendix~\ref{sec:math_foundations_dim}.)

\subsubsection{Dynamic Multi-Agent Strategy Generation}\label{section_method_2}


Fixed LLM-based equation generation workflows often lack the flexibility to accommodate different search stages, where early exploration benefits from structural diversity, while later refinement emphasizes operator optimization and historical experience. To address this limitation, HUME introduces a Dynamic Multi-Agent Strategy Generation mechanism (Figs. \ref{fig:fig1—appdenix}b and c), which decomposes the equation discovery process into specialized functional roles, each handled by an Atomic Agent. A higher-level Meta-Agent dynamically selects and combines these agents into executable search strategies according to the current search state, enabling adaptive exploration and refinement of mathematical expressions.
As shown in Fig. \ref{fig:fig1—appdenix}b, the Meta-Agent does not directly generate mathematical equations. Instead, it monitors the optimization process to dynamically decide which atomic agents to activate, their execution order, and the number of search strategies. Let $\mathcal{S}^{(t)} = \{D^{(t)}, R^{(t)}, P^{(t)}, E^{(t)}\}$ denote the search state at iteration $t$, where $D^{(t)}$, $R^{(t)}$, $P^{(t)}$, and $E^{(t)}$ represent equation diversity, search status, elite equation structures, and historical search experience, respectively. Based on $\mathcal{S}^{(t)}$, the Meta-Agent outputs a search policy $\Pi^{(t)} = \Phi_{meta}(\mathcal{S}^{(t)})$ that dictates how atomic agents are synthesized into specific workflows.

\paragraph{Atomic Agents} \label{section_method_2.1}
To enable flexible exploration, HUME decomposes equation discovery into six specialized functional roles, each handled by an Atomic Agent, denoted as $\mathcal{A} = \{A, B, C, D, E, F\}$. Agent A analyzes historical search trajectories to summarize successful patterns and outputs textual guidance $\mathbf{h}$ for subsequent searches. Agent B is responsible for decomposing equations, outputting a subterm set $T = \{T_1, \cdots, T_M\}$. Agent C assigns specific candidate variables and allowable operator subsets for each subterm. Agent D constructs the outer-skeleton of the equation by logically combining the generated subterms. Agent E focuses on generating the concrete inner-skeleton of the mathematical expression inside each subterm. Finally, Agent F explores new operator combinations, handling tasks like operator replacement. 

Unlike existing frameworks where all agents must be forcibly activated in every iteration, our framework allows the Meta-Agent to selectively activate only the necessary agents. Theoretically, by permuting and combining these atomic agents into execution sequences of varying lengths and orders, our framework is capable of formulating a multitude of search strategies (for instance, evaluating permutations without repetition alone yields hundreds of unique workflows). The model no longer relies on a singular heuristic rule; instead, it can automatically design search behaviours according to the current search state, thereby achieving a better balance between global exploration and local exploitation.

\paragraph{Dynamic Strategy Composition and Collaborative Search} \label{section_method_2.2}
Given the library $\mathcal{A}$, the Meta-Agent dynamically constructs executable workflows $\pi = (A_{i_1}, \cdots, A_{i_l})$. Different permutations yield distinct search behaviours: for example, early-stage exploration may utilize $(B, C, D)$ to generate diverse outer skeletons and knowledge-guided refinement can adopt $(A, C, D, E, F)$ to leverage history. Additionally, if physical priors are available, the physical context generated in Section \ref{section_method_1} is directly injected into Agent E to ensure dimensional constraints; otherwise, Agent E generates expressions from the original variables. 

Notably, our framework intrinsically retains the capability of traditional LLM-based SR methods to directly generate equation skeletons. As shown in Strategy 1 of  Fig. \ref{fig:fig1—appdenix}c, Agent E is fixed to directly generate the specific mathematical expression for the subterm while the outer-skeleton is explicitly defined as $T_1$. This demonstrates the flexibility of our method: it does not completely discard the direct generation paradigm of LLM-based approaches, but rather integrates it into our framework as one of the available search strategies.

The Meta-Agent simultaneously launches a multi-strategy policy $\Pi^{(t)} = \{\pi_1, \cdots, \pi_N\}$, making each strategy maintain an independent population focused on a unique search preference. All strategies independently output candidate outer-skeletons $F^{LLM}$ and inner-skeletons $T^{LLM}$. To further broaden the search scope, these skeletons undergo mutation operations $\mathcal{M}(\cdot)$ to produce expanded sets, formulated as $F = F^{LLM} \cup \mathcal{M}(F^{LLM}, \pi_i)$ and $T = T^{LLM} \cup \mathcal{M}(T^{LLM},\pi_i)$. Finally, these dynamically generated and mutated skeletons are forwarded to the Dual-layer Skeleton Optimization module, where they are recombined to construct complete symbolic equations.

\subsubsection{Dual-layer Skeleton Combination Mechanism}\label{section_method_3}

Following the dynamic multi-agent strategy generation phase, different strategies yield a diverse array of candidate outer and inner-skeletons. To uniformly represent these heterogeneous structures and effectively reduce the difficulty of directly generating complex symbolic expressions, HUME introduces a Dual-layer Skeleton Combination mechanism (Fig. \ref{fig:fig1—appdenix}d). This approach formulates the complete symbolic expression as a hierarchical structure co-constructed by an outer-skeleton and inner-skeletons.


Given a target function $y = f(x_1, x_2, \ldots, x_d)$, this framework reformulates it as: $ y = F(T_1, T_2, \cdots, T_M),$  where $F$ denotes the outer-skeleton, which dictates the combinatorial relationship between different sub-expressions, and $T_m$ denotes the $m$-th inner-skeleton, which describes the specific combination of variables and operators within that corresponding sub-expression. 

Specifically, the outer-skeleton candidate space is defined as $F = \{F_1, F_2, \cdots, F_K\}$, where each candidate represents a combinatorial topology $F_i = O_i(T_1, T_2, \cdots, T_M)$. Here, $O_i(\cdot)$ represents a high-level compositional structure formed by operators. For example, an outer-skeleton might describe macroscopic relationships between subterms using addition, multiplication, or nested exponentials, without directly involving the underlying input variables. Simultaneously, each inner-skeleton corresponds to a candidate set of sub-expressions $T_m = \{T_{m,j}\}_{j=1}^{N_m}$, where $m$ indicates the $m$-th subterm, $j$ denotes the $j$-th candidate expression within this subterm, and $N_m$ is the total number of candidates contained in the current inner-skeleton. Therefore, a specific expression within an inner-skeleton can be explicitly represented as $T_{m,j} = g_{m,j}(x_1, x_2, \cdots, x_D)$, where $g_{m,j}(\cdot)$ is a microscopic sub-expression strictly composed of input variables and mathematical operators. Ultimately, the outer- and inner-skeletons, which naturally encompass the physically constrained inner-skeletons derived from physical priors in Section \ref{section_method_1}, are assembled to construct a complete candidate equation $y = F_i(T_{1,j_1}, T_{2,j_2}, \cdots, T_{M,j_M})$, where $F_i \in {F}$ and $T_{m,j_m} \in {T}_m$. Consequently, the entire search space for candidate equations can be mathematically formulated as the Cartesian product of these skeleton spaces:
$ \Omega = F \otimes T_1 \otimes T_2 \otimes \cdots \otimes T_M $, where $\otimes$ denotes the combinatorial relationship between the outer-skeleton and the multiple inner-skeletons.

To illustrate intuitively, a complex expression can be hierarchically represented as $y = F(T_1, T_2)$. Here, the outer-skeleton is $F(T_1, T_2) = \exp(T_1) \cdot T_2$, and the corresponding inner-skeletons are $T_1 = x_1x_2 + 1$ and $T_2 = x_3^2$. Under this mechanism, our method does not require the Agent to directly generate a tedious and complete global expression, but only needs to independently determine the outer-skeleton $F$ and the corresponding inner-skeletons $T_1$ and $T_2$.
\paragraph{Coefficients Optimization}\label{section_method_3.1}

After obtaining the candidate dual-layer skeleton combinations, we further incorporate observational data $\mathcal{D}$ for coefficient optimization and structural evaluation. For each structurally assembled candidate equation $f \in \mathcal{H}$, expressed as $f(\mathbf{x};\boldsymbol{\theta}) = F_i(T_{1,j_1}, T_{2,j_2}, \cdots, T_{M,j_M};\boldsymbol{\theta})$, where $\boldsymbol{\theta}$ denotes the learnable coefficients, the corresponding prediction is given by $\hat{y}=f(\mathbf{x};\boldsymbol{\theta})$. These coefficients are optimized by minimizing the empirical prediction error over $\mathcal{D}$: $
\boldsymbol{\theta}^{*}
=
\arg\min_{\boldsymbol{\theta}}
\mathcal{L}_{\mathrm{NMSE}}(f;\mathcal{D},\boldsymbol{\theta}),
$ where $\mathcal{L}_{\mathrm{NMSE}}$ denotes the Normalized Mean Squared Error (NMSE) evaluated on the observational data. Its detailed formulation is provided in Appendix \ref{sectionA2}.

To alleviate sensitivity to parameter initialization and avoid suboptimal local minima, particularly in highly nonlinear components such as trigonometric terms $c_1\sin(c_2 x_j+c_3)$, where the frequency parameter $c_2$ and phase parameter $c_3$ substantially reshape the loss landscape, we implement a customized initialization strategy. Standard parameters are initialized from a uniform distribution $\operatorname{Uniform}(-2.5,2.5)$, whereas predefined fixed integers are incorporated as candidate initial values for sensitive parameters in periodic functions. Coefficient optimization is performed using the \texttt{scipy.optimize.minimize} framework with multiple classical solvers, including Nelder-Mead \cite{gao2012implementing}, Powell \cite{powell1964efficient}, Newton-CG \cite{nocedal2006numerical}, L-BFGS-B \cite{zhu1997algorithm}, and SLSQP \cite{kraft1988software}. For each candidate equation $f$, five optimization runs with different initializations are conducted, and the parameter configuration achieving the lowest empirical fitting error is retained as $\boldsymbol{\theta}^{*}$. Once the optimal parameters $\boldsymbol{\theta}^{*}$ are determined, we introduce a fitness function that jointly considers prediction accuracy and structural complexity to balance data fitting and equation parsimony: $
\operatorname{fitness}(f;\mathcal{D})
=
\mathcal{L}_{\mathrm{NMSE}}(f;\mathcal{D},\boldsymbol{\theta}^{*})
\left(
1+\lambda\exp\left(
-\frac{L_c}{\mathcal{C}(f)}
\right)
\right),
$ where $\mathcal{C}(f)$ denotes the structural complexity of candidate equation $f$, measured by the number of nodes in its symbolic expression tree, $\lambda$ is a penalty coefficient, and $L_c$ is a complexity control constant. By default, we set $\lambda=2$ and $L_c=50$. Following evaluation, the candidate equations and their fitness scores are stored in the evaluated library. Elite dual-layer skeletons with low fitness scores are preserved as structural priors to guide subsequent strategy generation and population evolution.

\subsubsection{Asynchronous Multi-strategy Collaboration Mechanism}\label{section_method_4}

Although different search strategies can explore the symbolic expression space from various perspectives, strictly independent evolution often leads to duplicated search directions, premature convergence to local optima, and inefficient utilization of computational resources. To address these issues, we propose an Asynchronous Multi-strategy Collaboration mechanism (Fig. \ref{fig:fig1—appdenix}e). This mechanism enables different search strategies to evolve independently while facilitating cross-strategy knowledge sharing through a Global Population. Furthermore, a Meta-Agent dynamically coordinates information exchange based on the global search status, thereby effectively mitigating search stagnation and enhancing the overall search capability.

Assume the system executes $N$ search strategies, each maintaining an independent population $\mathcal{P} = \{\mathcal{P}_1, \mathcal{P}_2, \cdots, \mathcal{P}_N\}$. For the $i$-th strategy, its population $\mathcal{P}_i = \{(F, T, f, s)\}$ preserves not only the final candidate equation $f$ but also its corresponding outer-skeleton $F$, inner-skeleton $T$, and fitness score $s$. This design ensures the complete retention of the dual-layer structural information, rather than merely saving the final mathematical expression. After each search iteration, individual strategies sort their populations based on the fitness function and extract the top-$k$ performing individuals, defined as $\mathcal{E}_i = \operatorname{TopK}(\mathcal{P}_i, k)$. These elite individuals are subsequently asynchronously uploaded to the global elite library $\mathcal{G} = \bigcup_{i=1}^{N} \mathcal{E}_i$. It is important to note that the global elite library does not merely store complete equations; instead, it maintains a structured knowledge system $\mathcal{G} = \{\mathcal{F}^{elite}, \mathcal{T}^{elite}, \mathcal{Y}^{elite}, \mathcal{S}\}$. These components represent the elite outer-skeletons, elite inner-skeletons, elite equations, and the overarching search status incorporating equation diversity and statistical information, respectively.

Unlike the periodic synchronous exchange found in traditional Island Models, we adopt an Asynchronous Knowledge Transfer strategy. Each strategy independently decides whether to interact with the global elite library based on its own search status. Specifically, when a strategy fails to improve its search performance over several consecutive iterations, the system considers it to have entered a state of search stagnation. At this point, the strategy retrieves information from the global elite library, including elite outer-skeletons, inner-skeletons, high-quality candidate equations, and search strategies, and injects this knowledge into the current population, thereby completing the population update: $ \mathcal{P}_i \leftarrow \mathcal{P}_i \cup \mathcal{R}_i. $ This update is not merely the replacement of complete equations; rather, it shares well-performing inner and outer-skeleton structures. 

Concurrently, the global search status (including equation diversity, fitness trends, stagnation frequencies, and the distribution of elite skeletons) is continuously fed back to the Meta-Agent. When the Meta-Agent determines that the current combination of strategies can no longer effectively explore new regions, it dynamically recombines the set of atomic agents $\mathcal{A}$ to formulate new search strategies for the next iteration: $ \Pi^{(t+1)} = \operatorname{Meta}(\mathcal{S}, \mathcal{A}) .$
This asynchronous collaborative mechanism is characterized by three main features. First, individual search strategies evolve independently, thoroughly preserving search diversity. Second, cross-strategy knowledge sharing via the global elite library enables the rapid propagation of optimal skeletons, effectively alleviating search stagnation. Finally, the Meta-Agent continuously reorganizes atomic agents based on the global state, dynamically generating new search strategies that adaptively adjust the exploration direction. This closed-loop system ensures that the HUME framework achieves a synchronized enhancement in both search efficiency and equation quality.

\subsection{Human-machine Collaborative Scientific Validator}

Following equation discovery, HUME employs a four-level
scientific validation paradigm to systematically evaluate
candidate equations along the Pareto front
(Fig.~\ref{fig:fig1}c). The comprehensive validation
metric $\mathcal{V}=
\{\mathcal{V}_{\mathrm{num}},
\mathcal{V}_{\mathrm{macro}},
\mathcal{V}_{\mathrm{interp}},
\mathcal{V}_{\mathrm{transfer}}\}$
progressively examines numerical performance,
reconstruction or prediction of cross-scale phenomena,
explanation of symbolic terms, and cross-domain
generalization. Each level provides complementary
scientific evidence, with evaluation criteria determined
by the available data, domain knowledge, and task
requirements.

\subsubsection{Level 1: Numerical Performance of Observation Data}

The first level evaluates candidate equations using
observational data or known reference equations,
depending on the availability of ground truth.
We define: $
\mathcal{V}_{\mathrm{num}}(f)
=
\Phi_{\mathrm{num}}
\left(
\mathcal{L}(f;\mathcal{D},f^\dagger)
\right),
$ where $\mathcal{L}$ denotes the evaluation criterion,
and $f^\dagger$ represents the ground-truth equation
when available. For real-world behavioural tasks without
known governing equations, $\mathcal{L}$ measures the
numerical fitting error between the discovered equation
and empirical observations. For benchmark tasks with
known reference equations, symbolic recovery is
evaluated instead, and the Recovery Rate is
calculated across benchmark tasks. Detailed definitions
of these evaluation metrics are provided in the Appendix.

\subsubsection{Level 2: Reconstruction or Prediction of Cross-Scale Phenomena}

Numerical accuracy alone cannot establish whether a
discovered equation captures the underlying behavioural
dynamics. The second level therefore examines whether
the equation can reproduce or predict macroscopic
phenomena. We define: $
\mathcal{V}_{\mathrm{macro}}(f)
=
\Phi_{\mathrm{macro}}
\left(
d\left(
\mathcal{M}(f),
\mathcal{M}^{\mathrm{obs}}
\right)
\right),
$ where $\mathcal{M}(f)$ denotes the macroscopic phenomena
or statistical patterns reconstructed or predicted using
the discovered equation, $\mathcal{M}^{\mathrm{obs}}$ represents the phenomena observed in real-world systems, and
$d(\cdot,\cdot)$ measures the discrepancy between them.
The evaluation function $\Phi_{\mathrm{macro}}$ assesses
the consistency between predicted and observed
phenomena. Depending on the behavioural system, this
validation may involve numerical simulations, empirical
distribution comparisons, or other appropriate analyses.
For instance, car-following equations are validated by
reproducing stop-and-go traffic waves, whereas equations
discovered from chess decision-making are examined
through bursty temporal patterns under different time
constraints. This level evaluates whether the discovered
mathematical relationships can reproduce behavioural
regularities beyond pointwise numerical fitting.

\subsubsection{Level 3: Explanation of Symbolic Terms}

The third level examines whether the mathematical
components of a discovered equation admit scientifically
meaningful interpretations. We define: $
\mathcal{V}_{\mathrm{interp}}(f)
=
\Phi_{\mathrm{interp}}
\left(
\{\mathrm{Sym}_i(f)\}_{i=1}^{\mathcal{N}},
\mathcal{K}
\right),
$ where $\mathrm{Sym}_i(f)$ denotes the $i$-th symbolic
term or component of the discovered equation, and
$\mathcal{N}$ represents the number of components considered
for interpretation. The evaluation function
$\Phi_{\mathrm{interp}}$ assesses the scientific
plausibility and functional contributions of these
components in relation to domain knowledge
$\mathcal{K}$.
Depending on the application, this assessment may
involve term ablation, dimensional consistency checks,
coefficient interpretation, and comparisons with
established behavioural or physical principles.
LLMs can assist in generating and analysing possible
symbolic interpretations, while domain experts provide
specialized judgement regarding their scientific
plausibility. For example, the cruising, interaction,
and anti-collision terms in the discovered car-following
equation can be individually examined to determine
their contributions to acceleration and braking
behaviour. This level provides scientific evidence
for the interpretability of the discovered equation
beyond numerical accuracy and macroscopic agreement.

\subsubsection{Level 4: Cross-Domain Migration and Generalization}

The fourth level examines whether a discovered
functional relationship remains applicable across
different datasets, scales, or heterogeneous entities.
Given a source-domain equation $f_{\boldsymbol{\theta}}$
with coefficient $\boldsymbol{\theta}$,
its mathematical structure is retained while the
coefficients are recalibrated using target-domain
data $\mathcal{D}'$:
$
\begin{aligned}
\boldsymbol{\theta}'
&=
\arg\min_{\boldsymbol{\theta}}
\mathcal{L}(f_{\boldsymbol{\theta}};\mathcal{D}').\\
\end{aligned}
$
Cross-domain validation is then
defined as $
\mathcal{V}_{\mathrm{trans}}(f)
=
\Phi_{\mathrm{trans}}
\left(
\mathcal{L}(f_{\boldsymbol{\theta}'};\mathcal{D}'),
\mathcal{M}'(f_{\boldsymbol{\theta}'})
\right),
$ where $\mathcal{M}'(f_{\boldsymbol{\theta}'})$
represents the macroscopic behaviour or statistical
patterns reconstructed in the target domain.
The evaluation function $\Phi_{\mathrm{transfer}}$
assesses whether the transferred equation preserves
predictive accuracy, reproduces relevant target-domain
phenomena, and remains scientifically plausible.
This level distinguishes the invariance of mathematical
structures from variations in domain-specific
coefficients. For example, the equation discovered
from vehicle-following behaviour is transferred
to pedestrian dynamics, while the bursty equation
discovered from chess decision-making is applied
to telephone communication and AI-agent interactions.

\subsubsection{Feedback-Driven Validation Protocol}

The validation levels are applied according to
the available ground truth and the requirements
of each task. For benchmark problems with known
reference equations, numerical performance and symbolic recovery at Level 1
are sufficient. For real-world behavioural
scenarios without known governing equations,
additional applicable validation levels are performed.

At each level, candidate equations that fail to
satisfy the corresponding criteria are rejected
or replaced by alternative candidates from the
Pareto front. If no suitable candidate remains,
the validation results are fed back to the Multi-agent-driven Equation Searcher to guide further equation discovery.
Through this iterative process, scientific
validation becomes an integral component of
the discovery framework, allowing candidate
equations to be progressively assessed through
numerical, phenomenological, interpretive,
and generalization evidence.

\backmatter









\bibliography{sn-bibliography}
\newpage
\begin{appendices}
\textcolor{black}{
\tableofcontents
}
\newpage
\section{Configuration of Experiments} \label{sectionA}

\subsection{HUME Configuration}\label{sectionA0}
\begin{figure*}[h!]
    \centering
        \includegraphics[width=1\linewidth]{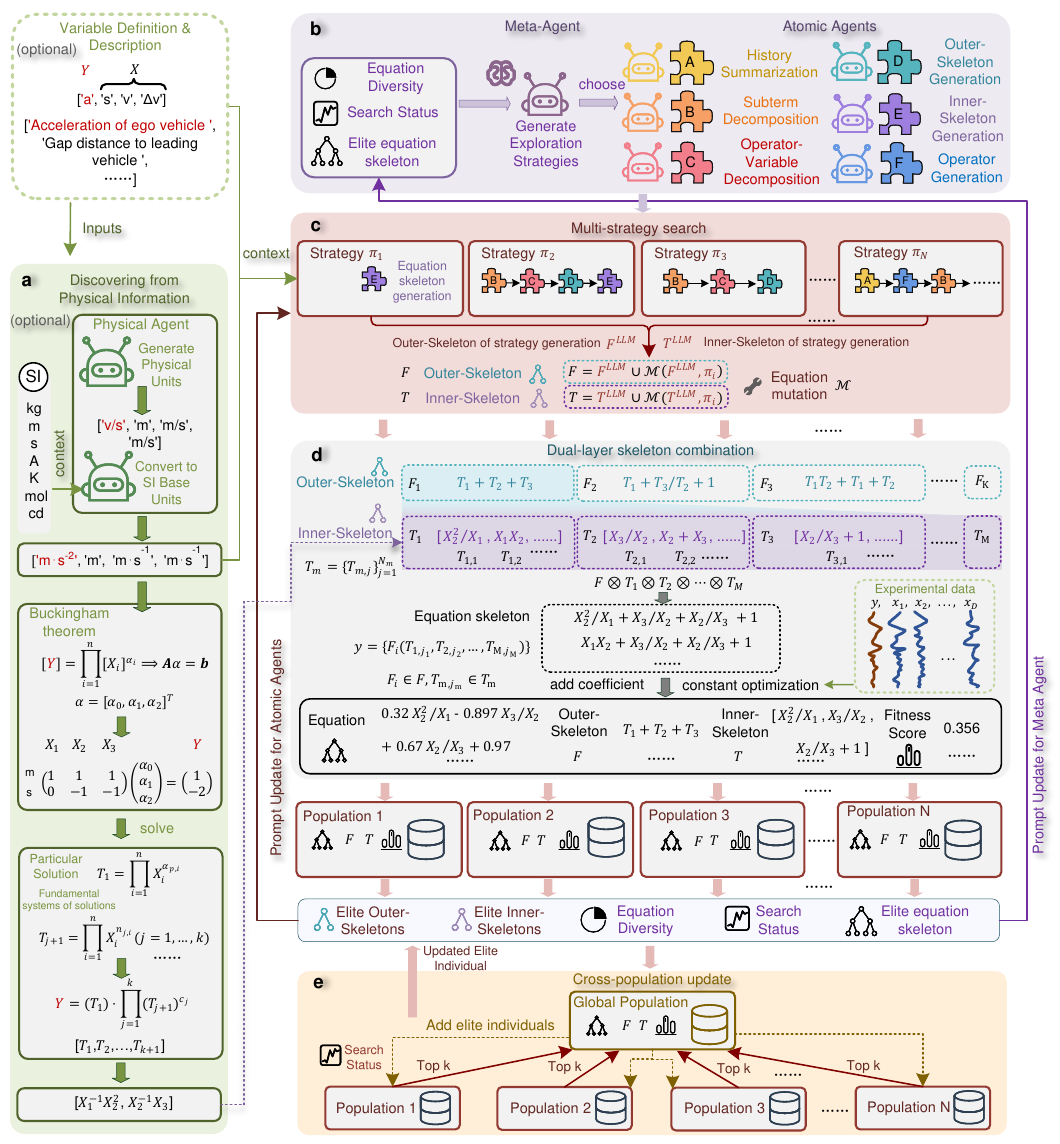}
        
   \caption{{\color{black}
\textbf{Overview of the proposed HUME (Human Understanding through Multi-agent Exploration) Multi-agent-driven Equation Searcher.}
\textbf{a Physics-aware Dimensional Decomposition.} Infers physical units from variable descriptions via an LLM-based agent and extracts dimensionally consistent inner-skeletons using the Buckingham $\Pi$ theorem. 
    \textbf{b-c. Dynamic Multi-Agent Strategy Generation:} A Meta-Agent continuously monitors the global search state and dynamically synthesizes independent Atomic Agents into diverse, executable search strategies. These strategies collaboratively co-explore the candidate space to generate candidate outer and inner skeletons. 
    \textbf{d. Dual-layer Skeleton Optimization:} Systematically assembles the generated outer and inner skeletons into complete candidate equations. Continuous parameters are optimized using experimental data, followed by fitness evaluation and independent population updates. 
    \textbf{e. Asynchronous Multi-strategy Collaboration:} Facilitates fine-grained knowledge sharing of elite skeletons across different strategies through a Global Population. This forms a closed-loop co-evolutionary mechanism that effectively mitigates search stagnation and continuously feeds back structural priors to update the Meta-Agent and Atomic Agents.
     }
     }
    \label{fig:fig1—appdenix}
\end{figure*}

The HUME framework proposed in this paper is built based on the CrewAI agent framework. All experiments uniformly adopt the open-source Qwen2.5 7B model as the foundational LLM, which is loaded and deployed locally via the Ollama framework. During the search process, the framework sets the number of the executed strategies to $4$. Among these, $1$ structurally fixed strategy is retained: Agent E is fixed to directly generate the specific mathematical expression for the subterm, while the outer skeleton is explicitly defined as $T_1$, which is equivalent to the traditional LLM-based process of directly outputting the entire equation expression. The remaining $3$ strategies are dynamically orchestrated and generated by the Meta-Agent based on the global search state, achieving multi-dimensional exploration of the search space. Set the stuck count parameter for meta-agent to re-generate strategies to 20. 

After the atomic agents finish generating the inner and outer skeletons, the algorithm calls a mutation tool to mutate the generated skeletons, consistently generating $3$ mutated individuals each time. The sampling weight parameters for the mutation operations are set to $[2.0, 2.0, 3.0, 2.0, 1.0, 1.5]$, which strictly correspond in sequence to operator replacement, root node expansion, internal insertion, subtree deletion, local regeneration, and transcendental function wrapping. The maximum number of iterations for the basic performance test scenarios (including the Lsr-transform, Nguyen, Nguyen-c, Constant, Keijzer, and R datasets) is set to $100$, and the operator space explored by the algorithm is uniformly configured as $[+, \ast, -, /, \wedge, \text{sqrt}, \text{sin}, \text{cos}, \text{tan}, \text{exp}, \text{log}]$. To fully discover the underlying laws in real-world scenarios, the maximum number of iterations for both the traffic dynamics and bursty behaviour discovery scenarios is set to $300$. In the traffic dynamics scenario, the operator pool remains $[+, \ast, -, /, \wedge, \text{sqrt}, \text{sin}, \text{cos}, \text{tan}, \text{exp}, \text{log}]$. However, in the bursty behaviour discovery scenario, to better align with the prior characteristics of this physical phenomenon, the operator pool is specifically streamlined to $[+, \ast, -, /, \wedge, \text{sqrt}, \text{exp}, \text{log}]$. The agent configurations and specific prompts used by the Physics Agent (Fig. \ref{fig:physics_agent_prompt}), the Meta-Agent (Fig. \ref{fig:meta_agent_prompt}), and each Atomic Agent (Figs. \ref{fig:agent_a_prompt},\ref{fig:agent_b_prompt},\ref{fig:agent_c_prompt},\ref{fig:agent_d_prompt},\ref{fig:agent_e_prompt},\ref{fig:agent_f_prompt}) are detailed in the respective figures.

\subsection{Details Settings of Baseline Methods}\label{sectionA1}
To rigorously evaluate our proposed method, we compare it against a diverse set of state-of-the-art symbolic regression methods.
\textbf{SINDy:} Sparse Identification of Nonlinear Dynamics (SINDy) \cite{SINDy} identifies the governing dynamical equations from noisy measurement data by employing sparse regression, effectively balancing model accuracy and structural parsimony. We employed the latest version of the model, available at {\color{blue}faculty.washington.edu/sbrunton/sparsedynamics.zip}, and defined a fundamental operator library suitable for most standard equations: {add, sub, mul, div, sin, cos, log, exp}. Unspecified parameters were kept at their default values.

\textbf{E2E:} The EndtoEnd (E2E) \cite{E2E} is a transformer-based methodology that formulates the discovery of symbolic expressions as a sequence-to-sequence generation task. We used the official code available at {\color{blue}https://github.com/facebookresearch/symbolicregression} and deployed its latest publicly available pretrained model. The number of data points passed to the transformer was set exactly to 200, while all other configurations were maintained at default.

\textbf{NeSymReS:} The Neural Symbolic Regression that Scales (NeSymReS) \cite{NeSymRes} is a large-scale, transformer-based neural symbolic framework pre-trained to output mathematical formulas directly from data. We utilized the code and the latest pretrained model provided at {\color{blue}https://github.com/SymposiumOrganization/NeuralSymbolicRegressionThatScales}. Consistent with our baseline setup, the number of data points passed to the model was restricted to 200, with remaining settings following default values.

\textbf{PySR:} The PySR \cite{PySR} is a robust, open-source symbolic regression framework driven by evolutionary algorithms. The model is available at {\color{blue}https://github.com/MilesCranmer/PySR}. In our experiment, the hyperparameters were configured with 10 populations, a population size of 33, and 100 search iterations. We restricted the function set to $[ +, \ast, -, /, \wedge, sqrt, sin, cos, tan, exp, log]$, with all other parameters executed under their default settings. We increased the maximum iterations to $1000$ for both the traffic dynamics and bursty behaviour discovery scenarios. The operator pool for the bursty behaviour discovery scenario, it was set to $[ +, \ast, -, /, \wedge, sqrt, exp, log]$.
\begin{figure}[htbp]
\centering
\begin{tcolorbox}

\textbf{\large Physics Agent} \vspace{0.1cm}\\
\textcolor{blue!80!black}{\textbf{Role:}} Physics Expert\\
\textcolor{teal!80!black}{\textbf{Goal:}} Identify the physical scenario and extract standard SI units for the given variables.\\
\textcolor{purple!80!black}{\textbf{Backstory:}} You analyze variable descriptions to deduce physical contexts and standardize physical units.\\
\textcolor{orange!80!black}{\textbf{Context}} SI Base Units: kg, m, s, A, K, mol, cd\\
\vspace{2mm}
\noindent\rule{\linewidth}{1pt}
\vspace{2mm}

\textbf{\large Task 1: Batch Unit Extraction} \vspace{0.1cm}\\
Variables (\texttt{\{len\}}): \texttt{\{symbols\}}\\
Descriptions: \texttt{\{symbol\_descs\}}\\
Reference Units: \texttt{\{final\_unit\_list\}}\\

Execute the following steps strictly:\\
\quad 1. Identify the physical scenario being researched.\\
\quad 2. Extract the SI physical unit symbol for each variable. Use '-' if a variable is dimensionless.\\

Output ONLY the following JSON format (do not include special characters in units):\\
\{\\
\quad ``global\_structure": ``Physical Scenario",\\
\quad ``sub\_expressions": \{\\
\quad \quad ``variable\_1": ``unit",\\
\quad \quad ``variable\_2": ``unit"\\
\quad \}\\
\}

\vspace{2mm}
\noindent\rule{\linewidth}{1pt}
\vspace{2mm}

\textbf{\large Task 2: Single Unit Extraction} \vspace{0.1cm}\\
Variable Name: \texttt{\{target\_symbol\}}\\
Variable Description: \texttt{\{target\_desc\}}\\

Requirements:\\
\quad 1. Extract the SI unit symbol. Use '-' if dimensionless.\\
\quad 2. Use '*' for multiplication and '/' for division (e.g., \texttt{kg*m/s\textasciicircum 2}).\\
\quad 3. Output strictly in JSON without any analysis or extra text.\\

Expected Output:\\
\{\\
\quad ``\texttt{\{target\_symbol\}}": ``unit\_symbol"\\
\}\\
\end{tcolorbox}
\caption{Configuration and prompt template for the Physics Agent. The agent is responsible for inferring physical contexts and standardizing units from variable descriptions, aligning with the unit generation and conversion process.}
\label{fig:physics_agent_prompt}
\end{figure}
\clearpage
\begin{figure}[htbp]
\centering
\label{fig:meta_agent_prompt}

\begin{tcolorbox}

\textbf{\large Meta-Agent} \vspace{0.1cm}\\
\textcolor{blue!80!black}{\textbf{Role:}} Evolutionary Algorithm Strategy Architect\\
\textcolor{teal!80!black}{\textbf{Goal:}} Design a search strategy workflow composed of multiple atomic steps based on the current optimization state.\\
\textcolor{purple!80!black}{\textbf{Backstory:}} You are an expert in symbolic regression algorithms. You possess a toolbox containing tools such as: summarizing history, decomposing variables, analyzing operators, generating skeletons, and generating sub-expressions. You need to chain these tools together according to the difficulties of the current task (e.g., trapped in local optima, excessive complexity).

\vspace{2mm}
\noindent\rule{\linewidth}{1pt}
\vspace{2mm}

\textbf{\large Task Description} \vspace{0.1cm}\\
Current Optimization State:\\
\quad - Stagnant generations: \texttt{\{stuck\_num\}}\\
\quad - Historical best equation: \texttt{\{best\_equation\}}\\
\quad - Available variables: \texttt{\{variables\}}\\

Please design a new search strategy (Workflow) utilizing the following atomic capability modules:\\
\quad 1. \textbf{Agent A}: Analyze historical equations and provide recommendations. Output: Textual recommendations.\\
\quad 2. \textbf{Agent B}: Decompose the problem into subterms (T1, T2...). Output: Number of subterms and textual descriptions for each.\\
\quad 3. \textbf{Agent C}: Determine specific variable and operator subsets for subterms. Output: Decomposed variables and operators.\\
\quad 4. \textbf{Agent D}: Generate the outer skeleton composed of T. Output: Concrete expression of T.\\
\quad 5. \textbf{Agent E}: Generate concrete mathematical expressions for subterms (or the whole). Output: Concrete expressions of variables.\\
\quad 6. \textbf{Agent F}: Regenerate operators based on data. Output: New operators.\\

Strategy Design Principles (must be strictly followed):\\
\quad 1. Principle of Minimization: Only select the most necessary steps for the current state (steps can be skipped). If only simple mutation is desired, do not call Agent A.\\
\quad 2. You can freely combine the preceding tools, but the workflow MUST end with Agent D or Agent E.\\

Only output a JSON string containing the reasoning and the list of steps. Example format (you must generate the specific number of steps and strategy tools yourself, no duplicates!):\\
\{\\
\quad ``reasoning": ``Currently trapped in a local optimum, need to explore new structures through fine-grained decomposition.",\\
\quad ``steps": [\\
\quad \quad \{``tool": ``A"\},\\
\quad \quad \{``tool": ``E"\}\\
\quad ]\\
\}
\end{tcolorbox}
\caption{Configuration and prompt template for the Meta-Agent. The upper section defines the system-level roles and objectives using the CrewAI framework, while the lower section details the specific task prompt. The Meta-Agent dynamically orchestrates a sequence of atomic agents.}
\end{figure}
\clearpage

\begin{figure}[htbp]
\centering
\begin{tcolorbox}

\textbf{\large Agent A: History Summarization} \vspace{0.1cm}\\
\textcolor{blue!80!black}{\textbf{Role:}} History Summarization Expert\\
\textcolor{teal!80!black}{\textbf{Goal:}} Extract high-quality structural patterns from successful equations to provide reliable structural priors for future generation.\\
\textcolor{purple!80!black}{\textbf{Backstory:}} You specialize in symbolic regression and provide high-value optimization recommendations based on existing equation structures.\\

\vspace{2mm}
\noindent\rule{\linewidth}{1pt}
\vspace{2mm}

\textbf{\large Task Description} \vspace{0.1cm}\\
Currently Successful Equations: \texttt{\{fx\_list\}}\\
Available Operators: \texttt{\{operators\}}\\
Available Variables: \texttt{\{variables\}}\\

Execution Instructions:\\
\quad 1. Analyze the provided successful equations to determine how to accurately fit the target variable.\\
\quad 2. Formulate exactly two textual recommendations that can improve the quality of future equation generations.\\

Output Constraints:\\
\quad - Output strictly in the specified JSON format.\\
\quad - DO NOT output any special LaTeX characters (e.g., \textbackslash(...\textbackslash)).\\
\quad - DO NOT use parentheses or special symbols in the text.\\

Expected Output Format:\\
\{\\
\quad ``1": ``Suggestion 1",\\
\quad ``2": ``Suggestion 2"\\
\}\\
\end{tcolorbox}
\caption{Configuration and prompt template for Agent A (History Summarization). This atomic agent is responsible for analyzing historical search equations and providing structural priors, while strictly restricting the output of special characters to ensure parsing stability.}
\label{fig:agent_a_prompt}
\end{figure}
\clearpage

\begin{figure}[htbp]
\centering
\begin{tcolorbox}

\textbf{\large Agent B: Subterm Decomposition} \vspace{0.1cm}\\
\textcolor{blue!80!black}{\textbf{Role:}} Mathematician\\
\textcolor{teal!80!black}{\textbf{Goal:}} Provide an optimal expression decomposition plan.\\
\textcolor{purple!80!black}{\textbf{Backstory:}} You are responsible for designing the structural layout of expressions in symbolic regression tasks.\\

\vspace{2mm}
\noindent\rule{\linewidth}{1pt}
\vspace{2mm}

\textbf{\large Task Description} \vspace{0.1cm}\\
Task Input Information:\\
\quad - Available Variables Pool: \texttt{\{variables\}} \\
\quad - Existing Best Expressions Reference: \texttt{\{fx\_list\}} (Sorted from lowest to highest loss)\\
\quad - Existing Decomposition Skeletons: \texttt{\{list\_f\_term\}} (Your decomposition MUST differ from these! Duplicate decomposition results are prohibited!)\\
\quad - Suggested Structural Hints: \texttt{\{suggest\_list\}}\\

Execute the following core steps step-by-step based on the above information:\\
\quad 1. Variable Decomposition: Group the \texttt{\{variables\}} into a reasonable structure, splitting them into no more than 4 subterms, denoted as T\_i. (The number of decomposed subterms cannot exceed 4).\\
\quad \quad - Constraint: Each T\_i must contain at least one variable. Pure constant terms are strictly prohibited.\\
\quad 2. Subterm Descriptions: Provide a textual description for each T\_i. The description must explicitly state the variables included in the subterm and describe their structural relationships/alignments.\\

Expected Output Constraints:\\
\quad - Output ONLY a JSON string. Any extra information is strictly prohibited.\\
\quad - The descriptions must explicitly contain the subterm suggestions. (The example below is for format reference only; generate your own specific content).\\

Expected Output Format:\\
\{\\
\quad ``T1": ``Subterm description 1 (contains variables from the pool and textual information)",\\
\quad ``T2": ``Subterm description 2 (contains variables from the pool and textual information)",\\
\quad ``T3": ``Subterm description 3 (contains variables from the pool and textual information)"\\
\}
\end{tcolorbox}
\caption{Configuration and prompt template for Agent B (Subterm Decomposition). This atomic agent is responsible for decomposing the target equation into multiple structural subterms based on historical performance and structural hints, actively avoiding previously explored skeletons to expand the search space.}
\label{fig:agent_b_prompt}
\end{figure}

\clearpage

\begin{figure*}[htbp]
\centering
\begin{tcolorbox}

\textbf{\large Agent C: Operator and Variable Decomposition} \vspace{0.1cm}\\
\textcolor{blue!80!black}{\textbf{Role:}} Symbolic Equation Structure Analysis and Expression Generation Expert\\
\textcolor{teal!80!black}{\textbf{Goal:}} Select the most appropriate set of variables and operators from the provided pools based on the given sub-expression description to construct a mathematical expression that aligns with the expected physical units.\\
\textcolor{purple!80!black}{\textbf{Backstory:}} You are assisting in a symbolic regression task. Your expertise is needed to select the optimal combinations of variables and operators tailored to specific sub-expression semantics and physical constraints.\\

\vspace{2mm}
\noindent\rule{\linewidth}{1pt}
\vspace{2mm}

\textbf{\large Task Description} \vspace{0.1cm}\\
Known Input Information:\\
\quad - Sub-expression Description: \texttt{\{desc\}}\\
\quad - Available Variables Pool: \texttt{\{variables\}}\\
\quad - Available Operators Pool: \texttt{\{operators\}}\\

Execute the following instructions based on semantic reasoning from the description to construct an expression conforming to the expected physical units:\\
\quad 1. Select a set of variables (MUST select at least one).\\
\quad 2. Select a set of operators (MUST select at least two distinct operators). \\
\quad 3. If the \texttt{sqrt} operator is selected, you must simultaneously include the \texttt{\textasciicircum} operator. Wrap each operator in double quotes.\\

Expected Output Constraints:\\
\quad - Output ANY extra information is STRICTLY PROHIBITED!\\
\quad - Variables MUST strictly come from the \texttt{\{variables\}} pool. The character 'T' is PROHIBITED!\\
\quad - Output ONLY the following JSON format string:\\

Expected Output Format:\\
\{\\
\quad ``desc": ``Original description",\\
\quad ``vars": [``Selected variable 1", ``Selected variable 2"],\\
\quad ``ops": [``op1", ``op2"]\\
\}
\end{tcolorbox}
\caption{Configuration and prompt template for Agent C (Operator and Variable Decomposition). This atomic agent bridges the gap between semantic subterm descriptions and concrete mathematical space by assigning strictly constrained variable and operator subsets to each structural node.}
\label{fig:agent_c_prompt}
\end{figure*}

\clearpage

\begin{figure*}[htbp]
\centering
\begin{tcolorbox}

\textbf{\large Agent D: Outer-Skeleton Generation} \vspace{0.1cm}\\
\textcolor{blue!80!black}{\textbf{Role:}} Expression Generator\\
\textcolor{teal!80!black}{\textbf{Goal:}} Generate diverse expression structures based on the provided variables and operators.\\
\textcolor{purple!80!black}{\textbf{Backstory:}} You are responsible for generating a diverse set of mathematical expressions in the symbolic regression pipeline.\\

\vspace{2mm}
\noindent\rule{\linewidth}{1pt}
\vspace{2mm}

\textbf{\large Task Description} \vspace{0.1cm}\\
Task Input Information:\\
\quad - Available Variables Pool: \texttt{\{T\}} (Variables NOT in this pool are STRICTLY PROHIBITED!)\\
\quad - Available Operators: \texttt{\{operators\}}\\
\quad - List of Known Best Structures: \texttt{\{list\_f\_term\}} (repeating any structure in it is prohibited!)\\
\quad - Suggested Structural Hints: \texttt{\{suggest\_list\}}\\

Below are the requirements for the expressions you generate; please follow them one by one:\\
\quad 1. Each expression must contain at least 2 distinct types of operators.\\
\quad 2. The use of composite structures such as nested combinations and fractional division terms is highly encouraged (e.g., \texttt{(T1*T2\textasciicircum 2 + T1)}).\\

Based on the above information, fully explore the possible combinations of \texttt{\{T\}} and \texttt{\{operators\}}. Use your imagination and do not be afraid to experiment! Generate exactly 3 expressions (each must use at least 2 types of operators).\\

Expected Output Constraints:\\
\quad - Output ONLY a JSON string. Any extra information is strictly prohibited. (The example below is for format reference only; do not copy its content).\\

Expected Output Format:\\
\{\\
\quad ``1": ``Expression 1",\\
\quad ``2": ``Expression 2",\\
\quad ``3": ``Expression 3"\\
\}
\end{tcolorbox}
\caption{Configuration and prompt template for Agent D (Outer Skeleton Generation). This atomic agent operates as the global structural generator, creatively combining macroscopic subterms (\texttt{T\_i}) into diverse outer skeletons while explicitly avoiding historical local optima to broaden the search space.}
\label{fig:agent_d_prompt}
\end{figure*}
\clearpage

\begin{figure*}[htbp]
\centering
\begin{tcolorbox}

\textbf{\large Agent E: Inner-Skeleton Generation} \vspace{0.1cm}\\
\textcolor{blue!80!black}{\textbf{Role:}} Mathematical Function Generator\\
\textcolor{teal!80!black}{\textbf{Goal:}} Generate mathematically logical equation skeletons or sub-expressions that satisfy structural or physical constraints.\\
\textcolor{purple!80!black}{\textbf{Backstory:}} You are a strict symbolic generator. You strictly output the requested format and exact number of equations without any conversational filler.\\
\textcolor{orange!80!black}{\textbf{Context:}} Physics Agent results, variable definitions and descriptions\\
\vspace{0.5mm}
\noindent\rule{\linewidth}{1pt}
\vspace{0.5mm}

\textbf{\large Task 1: Data-Driven Generation (No Physical Context)} \vspace{0.1cm}\\
Currently Best Equations: \texttt{\{fx\_list\}}\\
Allowed Variables: \texttt{\{variables\}} (Generating variables outside this list is strictly PROHIBITED!)\\
Allowed Operators: \texttt{\{operators\}}\\

Analyze and strictly execute the following requirements step-by-step:\\
\quad 1. Operator Diversity: Each equation must use at least 3 different operators.\\
\quad 2. Structure: Equations must satisfy the structure of rational functions (polynomial addition, subtraction, multiplication, and division).\\
\quad 3. Constants: Replace all numerical constants with the number 1.\\
\quad 4. Validity: Generating mathematically illogical expressions (e.g., \texttt{\textasciicircum sqrt}, \texttt{()exp}, \texttt{x0 +- 1}) is strictly prohibited.\\
\quad 5. Pattern Matching: The generated equation should satisfy the following patterns: \texttt{\{suggest\_list\}}.\\

Expected Output Format (Output exactly 2 equations in JSON, NOTHING ELSE):\\
\{\\
\quad ``1": ``x0 + 1",\\
\quad ``2": ``x1\textasciicircum 2 / x0"\\
\}

\vspace{2mm}
\noindent\rule{\linewidth}{1pt}
\vspace{2mm}

\textbf{\large Task 2: Physics-Aware Generation} \vspace{0.1cm}\\
Context (Derived from Physics Agent):\\
\quad - Variable Descriptions (including physical units): \texttt{\{symbol\_descs\_with\_units\}}\\

Input Information:\\
\quad - Target Variable: \texttt{\{symbol\_y\}}\\
\quad - Available Variables: \texttt{\{variables\}} (Constants \texttt{x3}, \texttt{x4}, \texttt{x5} MUST be included in every equation).\\
\quad - Historical Reference: \texttt{\{fx\_list\}}\\

Execute the following steps strictly:\\
\quad 1. Variables: Must strictly use the \texttt{\{dim\}} variables provided in \texttt{\{variables\}}. Unlisted variables are PROHIBITED.\\
\quad 2. Operators: Select only from \texttt{\{operators\}}.\\
\quad 3. Dimensional Consistency: The final mathematical expression MUST maintain strict dimensional consistency with the target variable \texttt{\{symbol\_y\}} based on the provided semantic units.\\
\quad 4. Length constraint: Maximum 50 characters.\\

Expected Output Constraints:\\
\quad - Output ANY extra information or textual description is PROHIBITED!\\
\quad - Output ONLY ONE mathematically valid expression: \texttt{\{symbol\_y\}} = [Expression]
\end{tcolorbox}
\caption{Configuration and prompt templates for Agent E (Inner Skeleton Generation). The agent operates in two modes: a data-driven standard generation task and a physics-aware generation task constrained by dimensional consistency derived from the Physics Agent. When physical variable descriptions are available, the results from the Physics Agent, along with the variable meanings and descriptions, are integrated into the agent's context. Furthermore, when Strategy 1 is executed using only Agent E (the fixed baseline), the generation quantity is specifically configured to 10 equations per iteration, running for 5 iterations.}
\label{fig:agent_e_prompt}
\end{figure*}
\clearpage
\begin{figure}[htbp]
\centering
\begin{tcolorbox}

\textbf{\large Agent F: Operator Generation} \vspace{0.1cm}\\
\textcolor{blue!80!black}{\textbf{Role:}} Mathematical Pattern Recognition Expert\\
\textcolor{teal!80!black}{\textbf{Goal:}} Deduce the most probable mathematical operators based on data characteristics (e.g., trends, periodicity).\\
\textcolor{purple!80!black}{\textbf{Backstory:}} You are a professional data analyst focused solely on the numerical regularities of variable data. Your objective is to identify mathematical relationships by observing the ranges, growth rates, and volatility between the input variables ($x$) and the target variable ($y$).\\

\vspace{2mm}
\noindent\rule{\linewidth}{1pt}
\vspace{2mm}

\textbf{\large Task Description} \vspace{0.1cm}\\
Data Dimension: \texttt{\{dim\}}\\
Sample Size: \texttt{\{data\_num\}} rows\\

Candidate Operators List:\\
\quad \texttt{['/', '\textasciicircum', '\textasciicircum 2', '\textasciicircum 3', 'sqrt', 'sin', 'cos', 'tan', 'log', 'exp']}\\

Judgment Rules:\\
\quad - Periodicity: If $y$ exhibits periodic behaviour relative to certain $x$, consider \texttt{'sin'} and \texttt{'cos'}.\\
\quad - Explosive Growth: If $y$ grows extremely fast relative to certain $x$, consider \texttt{'\textasciicircum 2'} or \texttt{'\textasciicircum 3'} (use \texttt{'exp'} cautiously).\\
\quad - Diminishing Returns: If the growth of $y$ slows down (flattens) relative to certain $x$, consider \texttt{'sqrt'} or \texttt{'log'}.\\
\quad - Inverse Relationship: If $y$ decreases as $x$ increases, prioritize \texttt{'/'}.\\

Data Overview:\\
\texttt{\{data\}}\\

Based on the numerical patterns in the data above, select the two most probable operators that fit the relationship with $y$.\\

Expected Output Constraints:\\
\quad - Strictly output a Python list containing exactly 2 strings representing the chosen operators.\\
\quad - Do NOT output any explanations or additional text.\\

Expected Output Format:\\
\texttt{['operator1', 'operator2']}
\end{tcolorbox}
\caption{Configuration and prompt template for Agent F (Operator Generation). This atomic agent performs data-driven operator selection by analyzing statistical features such as trends, periodicity, and growth rates directly from the dataset, providing data-grounded operator subsets for subsequent structural exploration.}
\label{fig:agent_f_prompt}
\end{figure}
\clearpage
\textbf{ICSR:} In-Context Symbolic Regression (ICSR) \cite{ICSR} is an interactive framework that utilizes the reasoning capabilities of LLMs to iteratively propose functional structures in-context, while an external optimizer fits the numerical coefficients. We choose Qwen2.5-7B \cite{qwen2025qwen25technicalreport} as the backbone LLM, with parameters configured as temperature = 1, top\_p = 0.95, top\_k = 100, and max\_length = 1024. We run the algorithm using the code available at {\color{blue}https://github.com/merlerm/In-Context-Symbolic-Regression}. The experimental configuration involved sampling 10 initial seed functions and executing 40 optimization iterations. A strict acceptance threshold of 0.99999 was applied, and coefficient fitting was conducted using 5 distinct initialization methods, with other parameters following default settings.

\textbf{LLM-SR:} The LLM-SR \cite{LLM-SR} is a prompt-based approach that treats symbolic regression as a natural language reasoning task, steering language models to generate structural skeletons of mathematical equations. We choose Qwen2.5-7B \cite{qwen2025qwen25technicalreport} as the backbone LLM, with parameters (temperature = 1, top\_p = 1, top\_k = 50, and max\_length = 1024) configured following their default open-source LLM calling setup. We run the model using the code available at {\color{blue}https://github.com/deep-symbolic-mathematics/LLM-SR}. For this method, we set the batch size to generate 4 equation programs per prompt and set $\text{max\_sample\_num}$ = 1000, with remaining hyperparameters kept at default values.

\textbf{LASR:} Library Augmented Symbolic Regression (LASR) \cite{LASR} enhances the evolutionary process of PySR by leveraging LLM to guide the search via a concept library. We choose Qwen2.5-7B \cite{qwen2025qwen25technicalreport} as the backbone LLM. The implementation can be accessed at {\color{blue}https://github.com/trishullab/LibraryAugmentedSymbolicRegression.jl}. To maintain a fair comparison, its genetic hyperparameters mirror PySR (10 populations, population size of 33, and identical operator set), with search iterations restricted to 25. For the LLM augmentation settings, we assigned $\text{llm\_mutate}$ = 0.005, $\text{llm\_crossover}$ = 0.005, $\text{llm\_gen\_random}$ = 0.005, and configured the algorithm to select the Top-K = 20 concepts from the library. We increased the maximum iterations to $100$ for the bursty behaviour discovery scenario. The operator pool for the bursty behaviour discovery scenario, it was set to $[ +, \ast, -, /, \wedge, sqrt, exp, log]$.

\textbf{PhyE2E:} The PhyE2E \cite{PhyE2E} is a method specifically designed for discovering physical formulas, which decomposes the symbolic regression problem via second-order neural network derivatives and combines Transformer outputs with Monte Carlo Tree Search (MCTS) and genetic programming. The official code is available at {\color{blue}https://github.com/Jie0618/PhysicsRegression}. For this experiment, the MCTS enhancement module was explicitly enabled to refine the generated expressions, while other hyperparameters were left at default.

\textbf{PSE:} Parallel Symbolic Enumeration (PSE) \cite{PSE} utilizes highly parallelized enumeration to systematically navigate the search space, distilling generalized mathematical formulas efficiently. We employed the code available at {\color{blue}https://github.com/intell-sci-comput/PSE}. Its operator set was configured to ${[ +, \ast, -, /, \wedge, sqrt, sin, cos, tan, exp, log]}$, and the rest of the execution relied entirely on default configurations. The operator pool for the bursty behaviour discovery scenario, it was set to $[ +, \ast, -, /, \wedge, sqrt, exp, log]$.

\textbf{Operon:} Operon \cite{Operon} is a highly optimized, C++ driven genetic programming framework. The code can be downloaded from {\color{blue}https://github.com/heal-research/operon}. We ran this baseline according to its default hyperparameter configuration and standard functional set.

\textbf{uDSR:} Unified Deep Symbolic Regression (uDSR) \cite{uDSR} leverages deep reinforcement learning to optimize mathematical expression discovery. We utilize the official implementation available at {\color{blue}https://github.com/dso-org/deep-symbolic-optimization}, and the experiments were conducted completely in accordance with its default parameter settings.

\textbf{TPSR:} Transformer-based Planning for Symbolic Regression (TPSR) \cite{TPSR} augments a transformer backbone with MCTS to optimize exploration strategies. The source code is provided at {\color{blue}https://github.com/deep-symbolic-mathematics/TPSR}. For our comparative analysis, we adopted all of its default configurations.

\textbf{PhySO:} Physical Symbolic Optimizer (PhySO) \cite{PhySO} is a physics-aware reinforcement learning optimizer built around dimensional analysis. We use the framework available at {\color{blue}https://github.com/WassimTenachi/PhySO}, which was executed using its default configuration settings to output physically consistent equations.
\subsection{Evaluation Metrics}\label{sectionA2}
Next, we introduce the definitions of the evaluation metrics used in this paper:

\begin{itemize}
    \item \textbf{Accuracy under Error Tolerance (Accuracy$_\tau$)}: This metric quantifies the fraction of test instances for which the relative prediction error remains below a predefined threshold $\tau$. It evaluates the localized precision of the model and is mathematically defined as:
   
    \[Accuracy_\tau  = \frac{1}{N} \sum_{i=1}^N \mathbf{1}\left(\left|\frac{f(x_i)-y_i}{y_i}\right| \leq \tau\right)
    \]
    where $\mathbf{1}(\cdot)$ denotes the indicator function, $f(x_i)$ represents the predicted output, $y_i$ is the actual target value, and $N$ stands for the total number of samples in the test set.

    \item \textbf{Normalized Mean Squared Error (NMSE)}: NMSE assesses the overall predictive accuracy by measuring the ratio between the total squared prediction error and the variance of the target variable. The formula is given by:
    \[
    NMSE = \frac{\sum_{i=1}^N (f(x_i)-y_i)^2}{\sum_{i=1}^N (y_i-\bar{y})^2}
    \]
    where $\bar{y}$ indicates the mean of the ground truth values.

    \item \textbf{Recovery Rate}: This metric calculates the percentage of runs where the model finds an equation that is mathematically equal to the target one. To verify this equivalence, we use tools like SymPy, rounding all constants to two decimal places before comparing. An output receives a score of $1$ (successful recovery) if it shares the exact same structural form as the true equation; otherwise, it gets a $0$.

    \item \textbf{Complexity}: This metric reflects how simple the generated equation is. The complexity score of a formula $f$ is simply the total count of its operators, variables, and constants. A high complexity usually indicates that the model is more likely to overfit the training data.
\end{itemize}



\subsection{Mathematical Foundations of Dimensional Decomposition} \label{sec:math_foundations_dim}

Dimensional decomposition combines physical prior principles with linear algebra tools. First, to formulate dimensional constraints algebraically, every physical variable must be mapped to a unified basis of fundamental physical dimensions.

\begin{definition}[Dimensional Representation \cite{bridgman1922dimensional}]
\label{def:definition1}
The dimension $[X]$ of any physical variable $X$ can be uniquely represented as a product of powers of fundamental dimensions, formulated as $[X] = \prod_{l=1}^{7} \mathcal{B}_l^{e_l}$.
\end{definition}

Based on this power-law representation, the Buckingham $\Pi$ theorem guarantees that any physically valid relationship can be equivalently reformulated into a reduced set of dimensionless quantities.

\begin{theorem}[Buckingham $\Pi$ Theorem \cite{buckingham1914physically}]
\label{def:theorem1}
If a physical process involves $n$ physical variables, and the rank of their dimensional matrix is $r$, then this physical law can necessarily be equivalently rewritten as a relationship among $k = n - r$ independent dimensionless parameters, commonly referred to as $\Pi$ groups.
\end{theorem}

When determining the exponent vector $\boldsymbol{\alpha}$ such that a combination of inputs matches a target variable's dimension, the consistency condition translates into a linear system $\mathbf{A}\boldsymbol{\alpha} = \mathbf{b}$. The existence of a physically valid combination is governed by the consistency criterion for linear systems.

\begin{theorem}[Rouché-Capelli Theorem \cite{meyer2023matrix}]
\label{def:theorem2}
A system of linear equations $\mathbf{A}\boldsymbol{\alpha} = \mathbf{b}$ has at least one solution if and only if the rank of its coefficient matrix $\mathbf{A}$ is equal to the rank of its augmented matrix $[\mathbf{A}|\mathbf{b}]$, formulated as $\text{rank}(\mathbf{A}) = \text{rank}([\mathbf{A}|\mathbf{b}])$.
\end{theorem}

Provided the linear system is consistent, its general solution comprises a particular solution (which recovers the target dimension) and the null space of $\mathbf{A}$ (which generates dimensionless combinations). The dimension of this exploratory null space is directly characterized by the fundamental theorem of linear maps.

\begin{theorem}[Rank-Nullity Theorem \cite{strang2012linear}]
\label{def:theorem3}
For any matrix $\mathbf{A} \in \mathbb{R}^{m \times n}$, the sum of the dimension of its column space (rank) and the dimension of its null space (nullity) is equal to the number of its columns $n$, expressed as $\text{rank}(\mathbf{A}) + \text{dim}(\text{Null}(\mathbf{A})) = n$.
\end{theorem}
According to Definition \ref{def:definition1} and Theorem \ref{def:theorem1}, physical laws can be equivalently expressed as relationships among dimensionless parameters; meanwhile, Theorem \ref{def:theorem2} and Theorem \ref{def:theorem3} are utilized to assess the solvability of the linear system and to determine the dimensions of the solution space for the particular basis term and the dimensionless terms, respectively.
\subsection{Algorithm Pseudocode}
Algorithms \ref{alg:HUME}-\ref{alg:mutate} outlines the overarching pseudocode of our proposed framework.

\begin{algorithm}[htbp]
\caption{HUME Multi-agent-driven Equation Searcher}
\label{alg:HUME}
\begin{algorithmic}[1]
\Require Dataset $\mathcal{D} = \{(\mathbf{x}^{(i)}, y^{(i)})\}_{i=1}^{N}$, Variable Semantics $\mathcal{S}$, Max Iterations $T_{\max}$, Strategies $K$, Stagnation Threshold $N_{stuck}$
\Ensure The best candidate symbolic equation $y^*$

\State \textbf{Initialize:} Global elite library $\mathcal{G} \leftarrow \emptyset$, Search state $\mathcal{S}^{(0)} \leftarrow \emptyset$, Stuck counters $\{c_1, \dots, c_K\} \leftarrow \{0, \dots, 0\}$

\vspace{0.1cm}
\State \textit{\% Stage 1: Optional Physics-aware Dimensional Decomposition}
\If{Semantics $\mathcal{S}$ is available}
    \State Infer units $\mathcal{U}$ and standardize to base units $\mathcal{B}$ via LLM
    \State Construct dimensional matrix $\mathbf{A}$ and target vector $\mathbf{b}$
    \If{$\text{rank}(\mathbf{A}) == \text{rank}([\mathbf{A}|\mathbf{b}])$}
        \State Compute particular solution $T_1$ and null space basis $T_2, \dots, T_{k+1}$
        \State ${T}^{(0)} \leftarrow \{T_1, T_2, \dots, T_{k+1}\}$ \Comment{Physically constrained inner skeletons}
    \Else
        \State ${T}^{(0)} \leftarrow \{x_1, x_2, \dots, x_n\}$ \Comment{Fallback to original variables}
    \EndIf
\Else
    \State ${T}^{(0)} \leftarrow \{x_1, x_2, \dots, x_n\}$
\EndIf

\vspace{0.1cm}
\State \textit{\% Stage 2: Initial Strategy Generation}
\State $\Pi = \{\pi_1, \dots, \pi_N\} \leftarrow \Phi_{meta}(\mathcal{S}^{(0)})$ \Comment{Meta-Agent initializes strategies}

\vspace{0.1cm}
\State \textit{\% Stage 3 \& 4: Dual-layer Skeleton Optimization \& Dynamic Strategy Orchestration}
\For{$t = 1 \to T_{\max}$}
    \For{each strategy $\pi_i \in \Pi$}
        \State Execute atomic agents in workflow $\pi_i$ to generate outer-skeleton candidates $F_i^{LLM}$
        \State Execute atomic agents in workflow $\pi_i$ to generate inner-skeleton candidates $T_i^{LLM}$
        
        \State $F_i \leftarrow F_i^{LLM} \cup \mathcal{M}(F_i^{LLM},\pi_i)$ 
        \State $T_i \leftarrow T_i^{LLM} \cup \mathcal{M}(T_i^{LLM},\pi_i)$
        
        \State $\Omega_i = F_i \otimes T_{i,1} \otimes \dots \otimes T_{i,M}$ \Comment{Construct candidate space }
        \For{each candidate equation $\hat{y} \in \Omega_i$}
            \State $\theta^* \leftarrow \arg\min_\theta L(y, \hat{y}(\theta))$ \Comment{Minimize NMSE}
            \State $s = {fitness}(\hat{y}_{\theta^*})$ \Comment{Evaluate NMSE \& complexity penalty}
            \State $\mathcal{P}_i \leftarrow \mathcal{P}_i \cup \{(F_i, T_i, \hat{y}, s)\}$
        \EndFor
        
        \State Extract local elites $\mathcal{E}_i^{(t)} \leftarrow \operatorname{TopK}(\mathcal{P}_i, k)$
        
        \State \textit{\% Update stagnation counter}
        \If{best fitness in $\mathcal{E}_i^{(t)} \ge$ best fitness in $\mathcal{E}_i^{(t-1)}$}
            \State $c_i \leftarrow c_i + 1$
        \Else
            \State $c_i \leftarrow 0$
        \EndIf
        
        \State \textit{\% Stage 4: Asynchronous Collaboration \& Meta-Agent Regeneration}
        \If{$0 < c_i < N_{stuck}$}
            \State Sample structural knowledge $\mathcal{R}_i$ from $\mathcal{G}$ \Comment{Retrieve elite skeletons}
            \State $\mathcal{P}_i \leftarrow \mathcal{P}_i \cup \mathcal{R}_i$ \Comment{Knowledge injection to alleviate mild stagnation}
        \ElsIf{$c_i \ge N_{stuck}$}
            \State $\pi_i \leftarrow \Phi_{meta}(\mathcal{S}^{(t)})$ \Comment{Meta-Agent regenerates the search workflow}
            \State $c_i \leftarrow 0$ \Comment{Reset stagnation counter}
        \EndIf
    \EndFor
    
    \State $\mathcal{G} \leftarrow \mathcal{G} \cup \bigcup_{i=1}^K \mathcal{E}_i^{(t)}$ \Comment{Asynchronous upload to global library}
    \State Update global search state $\mathcal{S}^{(t+1)}$ \Comment{Update diversity and stagnation metrics}
\EndFor

\State \Return $\arg\min_{\hat{y} \in \mathcal{G}} {fitness}(\hat{y})$
\end{algorithmic}
\end{algorithm}
\begin{algorithm}[ht]
\caption{Structural Mutation Function: $\mathcal{M}(E, \pi_i)$}
\label{alg:mutate}
\begin{algorithmic}[1]
\Require Expression $E$, Strategy configuration $\pi_i = (\mathcal{V}_{\pi_i}, \mathcal{O}_{\pi_i})$ providing its variable and operator pools
\Ensure Mutated valid expression $E'$

\State Define available mutation operations $\mathcal{M}$ and their respective roles:
\Statex \hspace{0.5cm} $\bullet$ $\text{OperatorReplacement}$: Substitute an existing operator with another to change local logic.
\Statex \hspace{0.5cm} $\bullet$ $\text{Append}$: Attach a new root node to expand the expression globally.
\Statex \hspace{0.5cm} $\bullet$ $\text{Insert}$: Insert a new intermediate node for local structural expansion.
\Statex \hspace{0.5cm} $\bullet$ $\text{Delete}$: Remove a subtree and promote its child to shrink the expression.
\Statex \hspace{0.5cm} $\bullet$ $\text{Regenerate}$: Replace a specific node with a newly generated random leaf.
\Statex \hspace{0.5cm} $\bullet$ $\text{WrapTranscendental}$: Wrap the entire expression or a denominator using $\mathcal{O}_{\pi_i}$.

\State Initialize selection weights $\mathbf{W}$ for $\mathcal{M}$ 

\State \textit{\% Prevent unbounded equation bloat based on predefined thresholds}
\State Normalize $\mathbf{W}$ to obtain probability distribution $\mathbf{P}$

\For{$attempt = 1 \to 15$}
    \State Sample mutation type $m \sim \mathcal{M}$ based on distribution $\mathbf{P}$
    
    \State $E' \leftarrow$ Execute the selected mutation operator $m$ on $E$

    \If{$\text{IsValid}(E')$ \textbf{and} $E' \neq E$}
        \State \Return $E'$ \Comment{Successful mutation}
    \EndIf
\EndFor

\State \Return $E$ \Comment{Return original expression if all attempts fail}
\end{algorithmic}
\end{algorithm}

\section{Equation Discovery Benchmarks}\label{sectionB}
To systematically evaluate the performance of the proposed method in terms of accuracy and equation complexity, we conducted extensive experiments across a total of six benchmark datasets. These include the Lsr-transform\cite{shojaee2025llm}, Nguyen\cite{uy2011semantically}, Nguyen-c\cite{mcdermott2012genetic}, Constant\cite{li2022transformer}, Keijzer\cite{keijzer2003improving} and R\cite{10.1145/2463372.2463483}. We detail the specific experimental configurations and properties of each benchmark below.
\subsection{Lsr-transform Benchmark}\label{sectionB1}

To evaluate whether LLM-based methods can discover equations in less common mathematical forms without relying on the memorization of familiar expressions, we utilize the Lsr-transform benchmark dataset. This dataset is systematically constructed by applying symbolic transformations to the 100 physics equations from the standard Feynman benchmark (Udrescu \& Tegmark, 2020).

The transformation pipeline primarily selects an input feature as the new target variable by swapping their functional roles, and analytically solves the equation for the new target using the Python SymPy library to derive a transformed expression. To facilitate direct evaluation, this pipeline explicitly generates fixed data points, which are subsequently filtered to strictly comply with valid mathematical domains (e.g., removing values leading to negative radicands or zero denominators). Furthermore, GPT-4o is leveraged to regenerate natural language specifications detailing variable scientific meanings and contexts, while the expression complexity is strictly constrained to match the distribution of the original Feynman dataset. Ultimately, this process yields 111 transformed equations, each paired with concrete, ready-to-use training and testing datasets derived from the original 100 Feynman tasks. The detailed equation names, ground-truth expressions, and corresponding training and testing split sizes for all equations in the Lsr-transform dataset are presented in Tables~\ref{tab:lsr_transform_1}, \ref{tab:lsr_transform_2}, and~\ref{tab:lsr_transform_3}.

\begin{table*}[htbp]
\centering
\caption{Information of the Lsr-transform benchmark dataset.}
\label{tab:lsr_transform_1}
\begin{tabular}{lp{8cm}cc}
\toprule
\textbf{Name} & \centering \textbf{Expression} & \textbf{Training Points} & \textbf{Testing Points} \\
\midrule
II.6.15b\_1\_0 & \texttt{8*pi*Ef*epsilon*r**3/(3*sin(2*theta))} & 80000 & 20000 \\
II.6.15a\_1\_0 & \texttt{4*pi*Ef*epsilon*r**5/(3*z*sqrt(x**2 + y**2))} & 80000 & 20000 \\
II.36.38\_1\_0 & \texttt{M*alpha/(c**2*epsilon) + T*f*kb/mom} & 80000 & 20000 \\
II.15.5\_0\_0 & \texttt{-E\_n/(Ef*cos(theta))} & 80000 & 20000 \\
I.48.2\_1\_0 & \texttt{-c*sqrt(1 - c**4*m**2/E\_n**2)} & 59071 & 14767 \\
II.35.21\_2\_1 & \texttt{T*kb*log(sqrt(-(M + mom*n\_rho)/(M - mom*n\_rho)))/mom} & 30585 & 7646 \\
II.35.18\_0\_0 & \texttt{n*exp(B*mom/(T*kb)) + n*exp(-B*mom/(T*kb))} & 80000 & 20000 \\
III.15.14\_1\_0 & \texttt{h**2/(8*pi**2*d**2*m)} & 80000 & 20000 \\
II.6.15a\_2\_0 & \texttt{2**(3/5)*3**(1/5)*(p\_d*z*sqrt(x**2 + y**2)/(Ef*epsilon))**(1/5)/(2*pi**(1/5))} & 80000 & 20000 \\
II.13.23\_1\_0 & \texttt{-c*sqrt(1 - rho\_c\_0**2/rho\_c**2)} & 47719 & 11929 \\
I.24.6\_3\_1 & \texttt{2*sqrt(E\_n/(m*(omega**2 + omega\_0**2)))} & 80000 & 20000 \\
I.32.5\_1\_1 & \texttt{sqrt(6)*sqrt(pi)*sqrt(Pwr*c**3*epsilon)/q} & 80000 & 20000 \\
I.32.5\_0\_1 & \texttt{sqrt(6)*sqrt(pi)*sqrt(Pwr*c**3*epsilon)/a} & 80000 & 20000 \\
III.9.52\_0\_0 & \texttt{h*prob*t*(omega - omega\_0)**2/(4*pi*Ef*(1 - cos(t*(omega - omega\_0))))} & 80000 & 20000 \\
III.19.51\_1\_0 & \texttt{-2**(3/4)*(-E\_n*epsilon**2*h**2*n**2/m)**(1/4)} & 80000 & 20000 \\
II.27.18\_1\_0 & \texttt{-sqrt(E\_den/epsilon)} & 80000 & 20000 \\
II.37.1\_0\_0 & \texttt{E\_n/(B*(chi + 1))} & 80000 & 20000 \\
I.43.43\_0\_0 & \texttt{1 + kb*v/(A*kappa)} & 80000 & 20000 \\
I.24.6\_1\_1 & \texttt{sqrt(4*E\_n/m - omega\_0**2*x**2)/x} & 72373 & 18093 \\
II.24.17\_0\_1 & \texttt{c*sqrt(d**2*k**2 + pi**2)/d} & 80000 & 20000 \\
II.36.38\_7\_0 & \texttt{c**2*epsilon*(H*mom - T*f*kb)/(alpha*mom)} & 80000 & 20000 \\
II.11.3\_3\_1 & \texttt{sqrt(Ef*q/(m*x) + omega**2)} & 80000 & 20000 \\
II.15.4\_1\_0 & \texttt{-E\_n/(mom*cos(theta))} & 80000 & 20000 \\
III.10.19\_1\_1 & \texttt{sqrt(-By**2 - Bz**2 + E\_n**2/mom**2)} & 59013 & 14753 \\
II.36.38\_5\_0 & \texttt{M*alpha*mom/(c**2*(H*mom - T*f*kb))} & 80000 & 20000 \\
I.12.4\_2\_0 & \texttt{-sqrt(q1/(Ef*epsilon))/(2*sqrt(pi))} & 80000 & 20000 \\
I.24.6\_2\_1 & \texttt{sqrt(4*E\_n/m - omega**2*x**2)/x} & 72373 & 18093 \\
I.43.43\_3\_0 & \texttt{A*kappa*(gamma - 1)/kb} & 80000 & 20000 \\
III.15.12\_0\_0 & \texttt{-E\_n/(2*cos(d*k) - 2)} & 80000 & 20000 \\
II.37.1\_2\_0 & \texttt{-1 + E\_n/(B*mom)} & 80000 & 20000 \\
II.34.29a\_2\_0 & \texttt{h*q/(4*pi*mom)} & 80000 & 20000 \\
II.21.32\_2\_0 & \texttt{c*q/(4*pi*Volt*epsilon*(c - v))} & 80000 & 20000 \\
II.24.17\_2\_1 & \texttt{pi*c*sqrt(-1/((c*k - omega)*(c*k + omega)))} & 35030 & 8757 \\
II.34.2\_1\_0 & \texttt{2*mom/(q*r)} & 80000 & 20000 \\
I.11.19\_2\_0 & \texttt{(-A + x1*y1 - x2*y2)/y3} & 80000 & 20000 \\

\bottomrule
\end{tabular}
\end{table*}

\FloatBarrier
\begin{table*}[h]
\centering
\caption{Information of the Lsr-transform benchmark dataset (Continued).}
\label{tab:lsr_transform_2}
\begin{tabular}{lp{8cm}cc}
\toprule
\textbf{Name} & \centering \textbf{Expression} & \textbf{Training Points} & \textbf{Testing Points} \\
\midrule

III.12.43\_0\_0 & \texttt{2*pi*L/h} & 80000 & 20000 \\
II.11.28\_0\_0 & \texttt{3*(theta - 1)/(alpha*(theta - 4))} & 80000 & 20000 \\
II.11.3\_4\_1 & \texttt{sqrt(-Ef*q/(m*x) + omega\_0**2)} & 70108 & 17527 \\
I.12.2\_3\_0 & \texttt{-sqrt(q1*q2/(F*epsilon))/(2*sqrt(pi))} & 80000 & 20000 \\
II.6.15a\_5\_0 & \texttt{4*pi*Ef*epsilon*r**5/(3*p\_d*sqrt(x**2 + y**2))} & 80000 & 20000 \\
III.15.27\_1\_0 & \texttt{2*pi*alpha/(d*k)} & 80000 & 20000 \\
I.15.1\_1\_0 & \texttt{-c*p*sqrt(1/(c**2*m\_0**2 + p**2))} & 80000 & 20000 \\
III.13.18\_1\_1 & \texttt{sqrt(h*v/(E\_n*k))/(2*sqrt(pi))} & 80000 & 20000 \\
II.35.18\_3\_1 & \texttt{T*kb*log((n\_0 + sqrt(-4*n**2 + n\_0**2))/(2*n))/B} & 54904 & 13725 \\
II.36.38\_3\_0 & \texttt{mom*(H*c**2*epsilon - M*alpha)/(c**2*epsilon*f*kb)} & 80000 & 20000 \\
I.13.12\_3\_0 & \texttt{G*m1*m2*r1/(G*m1*m2 + U*r1)} & 80000 & 20000 \\
I.32.17\_5\_3 & \texttt{sqrt(3)*sqrt(2*sqrt(3)*sqrt(pi)*Ef*omega**2\newline *r* sqrt(Pwr*c*epsilon)/Pwr + 3*omega**2)/3} & 80000 & 20000 \\
I.29.16\_1\_0 & \texttt{x1*cos(theta1 - theta2) - sqrt(x**2 + x1**2*cos(theta1 - theta2)**2 - x1**2)} & 64888 & 16221 \\
III.17.37\_1\_0 & \texttt{(-beta + f)/(beta*cos(theta))} & 80000 & 20000 \\
II.6.15a\_4\_1 & \texttt{sqrt(16*pi**2*Ef**2*epsilon**2*r**10/\newline(p\_d**2*z**2) - 9*x**2)/3} & 77219 & 19304 \\
I.11.19\_4\_0 & \texttt{(-A + x1*y1 - x3*y3)/x2} & 80000 & 20000 \\
II.35.18\_2\_1 & \texttt{B*mom/(kb*log((n\_0 + sqrt(-4*n**2 + n\_0**2))/(2*n)))} & 54904 & 13725 \\
II.11.20\_1\_1 & \texttt{sqrt(3)*sqrt(Pol*T*kb/(Ef*n\_rho))} & 80000 & 20000 \\
II.11.17\_5\_0 & \texttt{T*kb*(n - n\_0)/(n\_0*p\_d*cos(theta))} & 80000 & 20000 \\
I.44.4\_4\_0 & \texttt{V1*exp(E\_n/(T*kb*n))} & 80000 & 20000 \\
II.34.29b\_3\_0 & \texttt{E\_n*h/(2*pi*B*Jz*g\_)} & 80000 & 20000 \\
II.27.16\_2\_0 & \texttt{-sqrt(flux/(c*epsilon))} & 80000 & 20000 \\
II.34.29b\_0\_0 & \texttt{E\_n*h/(2*pi*B*Jz*mom)} & 80000 & 20000 \\
I.11.19\_0\_0 & \texttt{(A + x2*y2 + x3*y3)/y1} & 80000 & 20000 \\
III.10.19\_2\_1 & \texttt{sqrt(-Bx**2 - Bz**2 + E\_n**2/mom**2)} & 59013 & 14753 \\
II.8.31\_1\_0 & \texttt{-sqrt(2)*sqrt(E\_den/epsilon)} & 80000 & 20000 \\
II.11.17\_4\_0 & \texttt{T*kb*(n - n\_0)/(Ef*n\_0*cos(theta))} & 80000 & 20000 \\
II.36.38\_4\_0 & \texttt{c**2*epsilon*(H*mom - T*f*kb)/(M*mom)} & 80000 & 20000 \\
II.6.15b\_3\_0 & \texttt{6**(1/3)*(p\_d*sin(theta)*cos(theta)/\newline(Ef*epsilon))**(1/3)/(2*pi**(1/3))} & 44348 & 11087 \\
II.34.29b\_4\_0 & \texttt{E\_n*h/(2*pi*Jz*g\_*mom)} & 80000 & 20000 \\
III.21.20\_2\_0 & \texttt{-j*m/(q*rho\_c\_0)} & 80000 & 20000 \\
II.35.18\_4\_1 & \texttt{T*kb*log((n\_0 + sqrt(-4*n**2 + n\_0**2))/(2*n))/mom} & 54904 & 13725 \\
I.30.3\_0\_0 & \texttt{2*Int*sin(theta/2)**2/(1 - cos(n*theta))} & 80000 & 20000 \\
I.10.7\_1\_0 & \texttt{-c*sqrt(1 - m\_0**2/m**2)} & 50038 & 12509 \\
II.11.27\_1\_0 & \texttt{3*Pol/(n*(3*Ef*epsilon + Pol))} & 80000 & 20000 \\
I.44.4\_2\_0 & \texttt{E\_n/(kb*n*log(V2/V1))} & 80000 & 20000 \\
I.34.1\_2\_0 & \texttt{omega*(c - v)/c} & 80000 & 20000 \\
I.37.4\_0\_1 & \texttt{2*I2*cos(delta)**2 + I2 + Int + 2*sqrt(I2*(I2*cos(delta)**2 + I2 + Int))*cos(delta)} & 80000 & 20000 \\
I.11.19\_3\_0 & \texttt{(A + x2*y2 + x3*y3)/x1} & 80000 & 20000 \\
II.11.27\_3\_0 & \texttt{-Pol/(3*epsilon) + Pol/(alpha*epsilon*n)} & 80000 & 20000 \\
III.21.20\_3\_0 & \texttt{-A\_vec*q*rho\_c\_0/j} & 80000 & 20000 \\
III.13.18\_0\_0 & \texttt{h*v/(4*pi*d**2*k)} & 80000 & 20000 \\
I.27.6\_2\_0 & \texttt{d2/foc - d2/d1} & 80000 & 20000 \\

\bottomrule
\end{tabular}
\end{table*}
\FloatBarrier
\begin{table}[htbp]
\centering
\caption{Information of the Lsr-transform benchmark dataset (Continued).}
\label{tab:lsr_transform_3}
\begin{tabular}{lp{8cm}cc}
\toprule
\textbf{Name} & \centering \textbf{Expression} & \textbf{Training Points} & \textbf{Testing Points} \\
\midrule
III.4.33\_3\_0 & \texttt{h*omega/(2*pi*kb*log(1 + h*omega/(2*pi*E\_n)))} & 80000 & 20000 \\
I.32.17\_4\_3 & \texttt{sqrt(2*sqrt(3)*sqrt(pi)*Ef*omega\_0**2*r*} \newline \texttt{sqrt(Pwr*c*epsilon)/(4*pi*Ef**2*c*epsilon*r**2} \newline \texttt{- 3*Pwr) - 3*Pwr*omega\_0**2/} \newline \texttt{(4*pi*Ef**2*c*epsilon*r**2 - 3*Pwr))} & 80000 & 20000 \\

I.32.17\_2\_0 & \texttt{sqrt(3)*sqrt(Pwr/(c*epsilon))*(-omega**2 + omega\_0**2)/(2*sqrt(pi)*omega**2*r)} & 80000 & 20000 \\
II.11.27\_0\_0 & \texttt{3*Pol/(alpha*(3*Ef*epsilon + Pol))} & 80000 & 20000 \\

I.37.4\_1\_1 & \texttt{2*I1*cos(delta)**2 + I1 - Int + 2*sqrt(I1*(I1*cos(delta)**2 + I1 - Int))*cos(delta)} & 25006 & 6251 \\
III.10.19\_3\_1 & \texttt{sqrt(-Bx**2 - By**2 + E\_n**2/mom**2)} & 59013 & 14753 \\
II.13.34\_1\_0 & \texttt{-c*j*sqrt(1/(c**2*rho\_c\_0**2 + j**2))} & 80000 & 20000 \\
I.29.16\_0\_0 & \texttt{x2*cos(theta1 - theta2) - sqrt(x**2 + x2**2*cos(theta1 - theta2)**2 - x2**2)} & 64888 & 16221 \\
II.24.17\_1\_1 & \texttt{d*omega*sqrt(1/(d**2*k**2 + pi**2))} & 80000 & 20000 \\
II.6.15a\_3\_1 & \texttt{sqrt(16*pi**2*Ef**2*epsilon**2*r**10/\newline(p\_d**2*z**2) - 9*y**2)/3} & 77219 & 19304 \\
I.11.19\_1\_0 & \texttt{(-A + x1*y1 - x3*y3)/y2} & 80000 & 20000 \\
II.37.1\_1\_0 & \texttt{E\_n/(mom*(chi + 1))} & 80000 & 20000 \\
II.36.38\_0\_0 & \texttt{T*c**2*epsilon*f*kb/(H*c**2*epsilon - M*alpha)} & 80000 & 20000 \\
III.9.52\_1\_0 & \texttt{h*prob*t*(omega - omega\_0)**2/(4*pi*p\_d*(1 - cos(t*(omega - omega\_0))))} & 80000 & 20000 \\
II.11.3\_2\_0 & \texttt{-Ef*q/(x*(omega**2 - omega\_0**2))} & 80000 & 20000 \\
I.34.14\_2\_0 & \texttt{c*omega*sqrt(1 - v**2/c**2)/(c + v)} & 80000 & 20000 \\
II.21.32\_3\_0 & \texttt{c - c*q/(4*pi*Volt*epsilon*r)} & 80000 & 20000 \\
I.11.19\_5\_0 & \texttt{(-A + x1*y1 - x2*y2)/x3} & 80000 & 20000 \\
III.15.27\_2\_0 & \texttt{2*pi*alpha/(k*n)} & 80000 & 20000 \\
II.34.29b\_2\_0 & \texttt{E\_n*h/(2*pi*B*g\_*mom)} & 80000 & 20000 \\
II.3.24\_1\_0 & \texttt{-sqrt(Pwr/flux)/(2*sqrt(pi))} & 80000 & 20000 \\
II.11.17\_2\_0 & \texttt{Ef*n\_0*p\_d*cos(theta)/(kb*(n - n\_0))} & 80000 & 20000 \\
I.50.26\_3\_0 & \texttt{(x/cos(omega*t) - x1)/(x1*cos(omega*t))} & 80000 & 20000 \\
I.32.17\_3\_0 & \texttt{sqrt(3)*sqrt(Pwr/(c*epsilon))*(-omega**2 + omega\_0**2)/(2*sqrt(pi)*Ef*omega**2)} & 80000 & 20000 \\
III.19.51\_3\_0 & \texttt{-sqrt(2)*q**2*sqrt(-m/E\_n)/(4*epsilon*h)} & 80000 & 20000 \\
I.40.1\_4\_0 & \texttt{T*kb*log(n\_0/n)/(m*x)} & 80000 & 20000 \\
I.15.3t\_0\_0 & \texttt{c**2*(t - t1*sqrt((c**2 - u**2)/c**2))/u} & 80000 & 20000 \\
II.15.5\_1\_0 & \texttt{-E\_n/(p\_d*cos(theta))} & 80000 & 20000 \\
I.50.26\_0\_0 & \texttt{x/(alpha*cos(omega*t)**2 + cos(omega*t))} & 80000 & 20000 \\
III.17.37\_0\_0 & \texttt{f/(alpha*cos(theta) + 1)} & 80000 & 20000 \\
II.11.17\_0\_0 & \texttt{T*kb*n/(Ef*p\_d*cos(theta) + T*kb)} & 80000 & 20000 \\
I.24.6\_0\_0 & \texttt{4*E\_n/(x**2*(omega**2 + omega\_0**2))} & 80000 & 20000 \\
II.11.3\_0\_0 & \texttt{m*x*(-omega**2 + omega\_0**2)/Ef} & 80000 & 20000 \\
\bottomrule
\end{tabular}
\end{table}


\subsection{Nguyen, Nguyen-c, Constant, Keijzer and R Benchmarks}\label{sectionB2}

The Nguyen benchmark encompasses a variety of fundamental mathematical forms composed of standard algebraic operations, higher-order polynomials, trigonometric functions, logarithms, and square roots. Its variant, Nguyen-c, incorporates non-zero mathematical constants into the target expressions. The Constant problem set is a modified version of certain Nguyen equations that assigns different specific numerical values to the coefficients; furthermore, the test sampling domains for some of these equations differ from those in Nguyen-c to evaluate the out-of-domain generalization ability of the methods. The Keijzer benchmark contains highly non-linear and complex equations, introducing intricate combinations of exponentials, logarithms, and various transcendental functions. Finally, the R benchmark is strictly composed of single-variable rational functions (ratios of higher-order polynomials).
For detailed information regarding these benchmark configurations, please refer to Table \ref{tab:benchmark_settings}.

\begin{table*}[htbp]
\centering
\caption{Nguyen, Nguyen-c, Constant, Keijzer, and R Benchmark Problems. This table outlines the ground-truth expressions and data sampling configurations for these benchmarks. $U$ denotes uniform sampling over the interval. The three parameters $(a,b,c)$ represent the lower bound, upper bound, and the number of sampling points within the interval, respectively. The operator set used across these benchmarks is $[ +, \ast, -, /, \wedge, sqrt, sin, cos, exp, log]$.}
\label{tab:benchmark_settings}
\begin{tabular}{lccc}
\toprule
\textbf{Name} & \textbf{Expression} & \textbf{Training Dataset} & \textbf{Testing Dataset} \\
\midrule
Nguyen-1 & $x_1^3 + x_1^2 + x_1$ & $U(-1, 1, 20)$ & $U(-1, 1, 200)$ \\
Nguyen-2 & $x_1^4 + x_1^3 + x_1^2 + x_1$ & $U(-1, 1, 20)$ & $U(-1, 1, 200)$ \\
Nguyen-3 & $x_1^5 + x_1^4 + x_1^3 + x_1^2 + x$ & $U(-1, 1, 20)$ & $U(-1, 1, 200)$ \\
Nguyen-4 & $x_1^6 + x_1^5 + x_1^4 + x_1^3 + x_1^2 + x_1$ & $U(-1, 1, 20)$ & $U(-1, 1, 200)$ \\
Nguyen-5 & $\sin(x_1^2) \cdot \cos(x_1) - 1$ & $U(-1, 1, 20)$ & $U(-1, 1, 200)$ \\
Nguyen-6 & $\sin(x_1) + \sin(x_1 + x_1^2)$ & $U(-1, 1, 20)$ & $U(-1, 1, 200)$ \\
Nguyen-7 & $\log(x_1 + 1) + \log(x_1^2 + 1)$ & $U(0, 2, 20)$ & $U(0, 2, 200)$ \\
Nguyen-8 & $\sqrt{x_1}$ & $U(0, 4, 20)$ & $U(0, 4, 200)$ \\
Nguyen-9 & $\sin(x_1) + \sin(x_2^2)$ & $U(-1, 1, 100)$ & $U(-1, 1, 500)$ \\
Nguyen-10 & $2 \cdot \sin(x_1) \cdot \cos(x_2)$ & $U(-1, 1, 100)$ & $U(-1, 1, 500)$ \\
Nguyen-11 & $x_1^{x_2}$ & $U(0, 1, 100)$ & $U(0, 1, 500)$ \\
Nguyen-12 & $x_1^4 - x_1^3 + \frac{1}{2} \cdot x_2^2 - x_2$ & $U(-1, 1, 100)$ & $U(-1, 1, 500)$ \\
\midrule
Nguyen-1c & \centering $3.39x_1^3 + 2.12x_1^2 + 1.78x_1$ & $U(-1, 1, 20)$ & $U(-1, 1, 200)$ \\
Nguyen-2c & \centering $0.48x_1^4 + 3.39x_1^3 + 2.12x_1^2 + 1.78x_1$ & $U(-1, 1, 20)$ & $U(-1, 1, 200)$ \\
Nguyen-5c & \centering $\sin(x_1^2)  \cdot \cos(x_1) - 0.75$ & $U(-1, 1, 20)$ & $U(-1, 1, 200)$ \\
Nguyen-8c & \centering $\sqrt{1.23x_1}$ & $U(0, 4, 20)$ & $U(0, 4, 200)$ \\
Nguyen-9c & \centering $\sin(1.5x_1) + \sin(0.5x_2^2)$ & $U(0, 1, 20)$ & $U(0, 1, 200)$ \\
Nguyen-10c & \centering $\sin(1.5x_1)  \cdot \cos(0.5x_2)$ & $U(0, 1, 20)$ & $U(0, 1, 200)$ \\
\midrule
Constant-1 & $3.39x_1^3 + 2.12x_1^2 + 1.78x_1$ & $U(-1, 1, 20)$ & $U(-2, 2, 200)$ \\
Constant-2 & $\sin(x_1^2) \cdot \cos(x_1) - 0.75$ & $U(-1, 1, 20)$ & $U(-2, 2, 200)$ \\
Constant-3 & $\sin(1.5x_1) \cdot \cos(0.5x_2)$ & $U(-1, 1, 100)$ & $U(-1, 1, 500)$ \\
Constant-4 & $2.7x_1^{x_2}$ & $U(0, 1, 100)$ & $U(0, 1, 500)$ \\
Constant-5 & $\sqrt{1.23x_1}$ & $U(0, 2, 20)$ & $U(0, 2, 200)$ \\
Constant-6 & $x_1^{0.426}$ & $U(0, 4, 20)$ & $U(0, 4, 200)$ \\
Constant-7 & $2 \sin(1.3x_1) + \cos(x_2)$ & $U(-1, 1, 100)$ & $U(-1, 1, 500)$ \\
Constant-8 & $\ln(x_1 + 1.4) + \ln(x_1^2 + 1.3)$ & $U(0, 2, 20)$ & $U(0, 2, 200)$ \\
\midrule
Keijzer-1 & \centering $0.3x_1 \cdot \sin(2\pi x_1)$ & $U(-1, 1, 100)$ & $U(-1, 1, 10000)$ \\
Keijzer-2 & \centering $2.0x_1 \cdot \sin(0.5\pi x_1)$ & $U(-1, 1, 100)$ & $U(-1, 1, 10000)$ \\
Keijzer-3 & \centering $0.92x_1 \cdot \sin(2.41\pi x_1)$ & $U(-1, 1, 100)$ & $U(-1, 1, 10000)$ \\
Keijzer-4 & \begin{tabular}{@{}c@{}}$x_1^3 \cdot \exp(-x_1) \cdot \cos(x_1)\sin(x_1) \cdot$ \\ $(\sin^2(x_1)\cos(x_1) - 1)$\end{tabular} & $U(0, 10, 200)$ & $U(0.05, 10.05, 200)$ \\
Keijzer-5 & \centering $3 + 2.13 \cdot \ln(|x_1|)$ & $U(-1, 1, 20)$ & $U(-1, 1, 100)$ \\
Keijzer-6 & $(x \cdot (x_1 + 1))/2$ & $U(-1, 1, 50)$ & $U(-1, 1, 100)$ \\
Keijzer-7 & $\ln(x_1)$ & $U(1, 100, 100)$ & $U(1, 100, 1000)$ \\
Keijzer-8 & $\sqrt{x_1}$ & $U(0, 100, 100)$ & $U(0, 100, 1000)$ \\
Keijzer-9 & $\ln(x_1 + \sqrt{x_1^2 + 1})$ & $U(0, 100, 100)$ & $U(0, 100, 1000)$ \\
Keijzer-10 & $x_1^{x_2}$ & $U(0, 1, 100)$ & $U(0, 1, 1000)$ \\
Keijzer-11 & $x_1 \cdot x_2 + \sin((x_1 - 1) \cdot (x_2 - 1))$ & $U(-3, 3, 100)$ & $U(-3, 3, 1000)$ \\
Keijzer-12 & $x_1^4 - x_1^3 + \frac{(x_2^2)}{2} - x_2$ & $U(-3, 3, 20)$ & $U(-3, 3, 1000)$ \\
Keijzer-13 & $6 \cdot \sin(x_1) \cdot \cos(x_2)$ & $U(-3, 3, 20)$ & $U(-3, 3, 1000)$ \\
Keijzer-14 & $8 / (2 + x_1^2 + x_2^2)$ & $U(-3, 3, 20)$ & $U(-3, 3, 1000)$ \\
Keijzer-15 & $\frac{x_1^3}{5} + \frac{x_2^3}{2} - x_2 - x_1$ & $U(-3, 3, 20)$ & $U(-3, 3, 1000)$ \\
\midrule
R-1 & $(x_1 + 1)^3 / (x_1^2 - x_1 + 1)$ & $U(-1, 1, 20)$ & $U(-1, 1, 100)$ \\
R-2 & $(x_1^5 - 3 \cdot x_1^3 + 1) / (x_1^2 + 1)$ & $U(-1, 1, 20)$ & $U(-1, 1, 100)$ \\
R-3 & $(x_1^6 + x_1^5) / (x_1^4 + x_1^3 + x_1^2 + x_1 + 1)$ & $U(-1, 1, 20)$ & $U(-1, 1, 100)$ \\
\bottomrule
\end{tabular}
\end{table*}

\subsection{Result}
\begin{figure*}[htbp]
    \centering
        \includegraphics[width=0.99\linewidth]{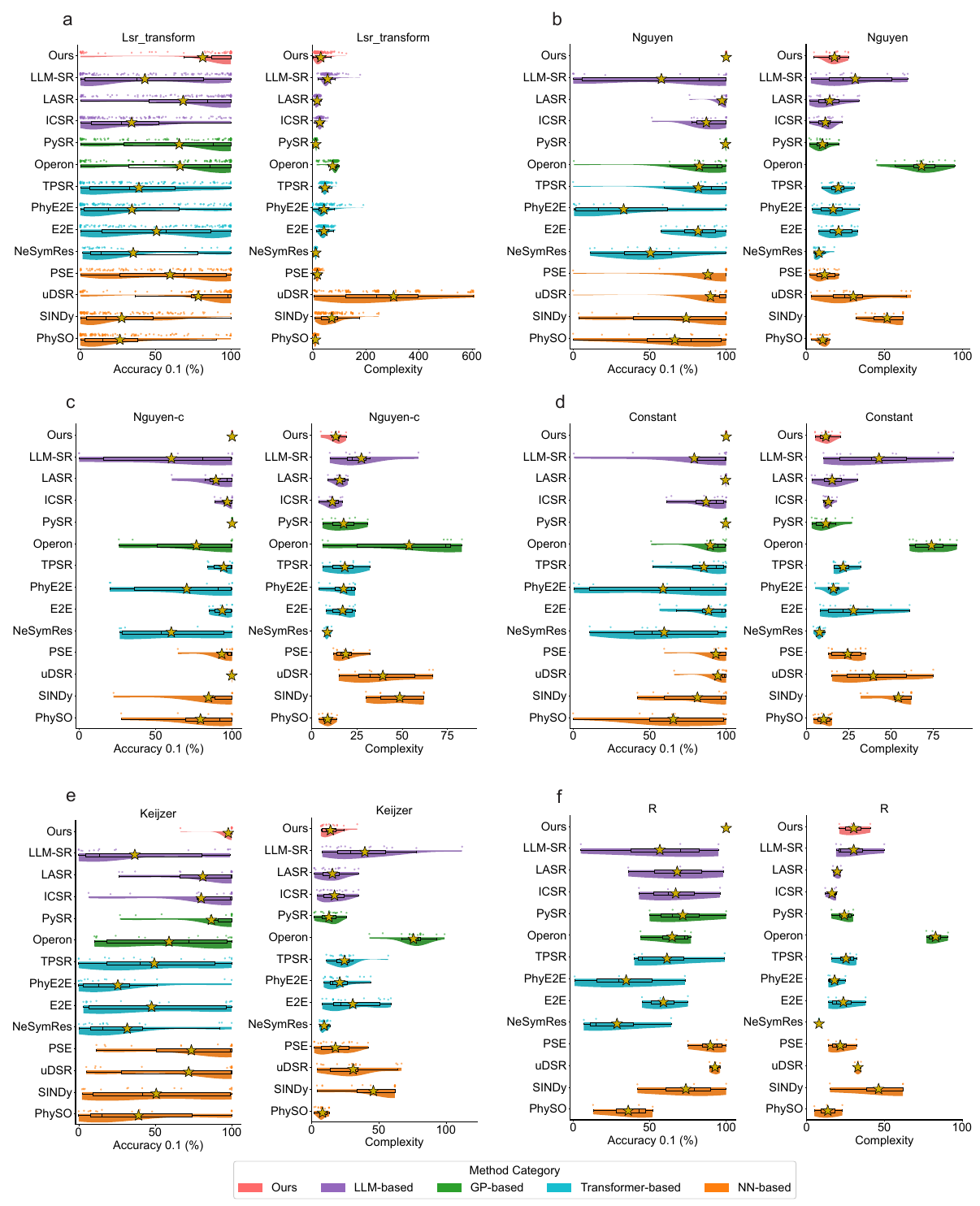}
        
   \caption{Comprehensive performance evaluation of our method against 13 baseline methods across six symbolic regression benchmark datasets. The evaluated datasets include (a) the structurally challenging Lsr-transform dataset, alongside five classical standard benchmarks: (b) Nguyen, (c) Nguyen-c, (d) Constant, (e) Keijzer, and (f) R. For each subfigure, the left panel displays the distribution of Accuracy 0.1 (\%) (measuring precise data-fitting capability, where higher is better), and the right panel illustrates the formula Complexity (measuring structural parsimony, where lower is better). The experimental results are visualized using a combined half-violin and box plot, often referred to as a Raincloud plot, to capture both the underlying data distribution and summary statistics simultaneously. Specifically, the shaded upper half-violin area illustrates the probability density distribution of the metric across all equations in the respective dataset. Embedded within it, the box plot represents the interquartile range (IQR) spanning from the 25th to the 75th percentile, with the internal vertical line marking the median, and the whiskers extending to show the rest of the distribution bounded by outliers. Below the violin, individual equation results are displayed as jittered scatter points to reveal the raw data variance and extreme outliers. Additionally, a prominent yellow pentagram is used to denote the mean value of the performance distribution for each method. Finally, all evaluated methods are color-coded according to their architectural categories: our Multi-Agent framework is shown in red, LLM-based models in purple, GP-based models in green, Transformer-based models in cyan, and NN-based models in orange.}
    \label{fig:fig2-appdenix}
\end{figure*}
Fig \ref{fig:fig2-appdenix} presents a comprehensive performance comparison between our method and 13 baseline methods across six SR benchmark datasets. The following tables present the detailed evaluation results in terms of Accuracy under error tolerance 0.1 (Tables ~\ref{tab:acc_lsr}, \ref{tab:nguyen_acc}, ~\ref{tab:nguyenc_acc}, ~\ref{tab:constant_acc}, \ref{tab:keijzer_acc} and ~\ref{tab:r_acc}) and complexity (Tables ~\ref{tab:lsr_complex}, \ref{tab:nguyen_complex}, ~\ref{tab:nguyenc_complex}, ~\ref{tab:constant_complex}, \ref{tab:keijzer_complex} and ~\ref{tab:r_complex}) on six SR benchmark datasets.

These tables provide a comprehensive overview of the performance distribution for the evaluated models. Specifically, the \textbf{Method} column identifies the exact name of the algorithmic approach or model participating in the comparison, while the \textbf{Count} column indicates the total number of test samples evaluated for each benchmark, ensuring the fairness and statistical validity of the experiment. Regarding overall performance metrics, the \textbf{Mean} column represents the arithmetic average of the accuracy scores achieved across all tested samples, reflecting the general performance level; simultaneously, the \textbf{Std} (Standard Deviation) column measures the dispersion of these scores relative to the mean, revealing the stability of the method across different test cases. Furthermore, the table delineates the results distribution using quartiles: the \textbf{Q1} column displays the first quartile (25th percentile) value, establishing the performance baseline in less successful scenarios; the \textbf{Median} column shows the exact middle value (50th percentile) of the sorted scores, representing the most typical performance unskewed by extreme outliers; the \textbf{Q3} column indicates the third quartile (75th percentile) value, demonstrating the expected excellent performance in simpler scenarios; and the \textbf{IQR} column calculates the interquartile range to illustrate the concentration and consistency of the core 50\% of the data. Finally, the \textbf{Lower Whisker} and \textbf{Upper Whisker} columns denote the lowest guaranteed minimum and highest maximum expected performance boundaries, respectively, after mathematically excluding extreme outliers.
\begin{table*}[htbp]
    \centering
    \caption{Performance distribution of 0.1 threshold accuracy for expressions learned by symbolic regression methods on the Lsr-transform benchmark dataset.}
    \scalebox{0.88}{
    \label{tab:acc_lsr}
    \begin{tabular}{lcccccccccc}
        \hline
        \textbf{Method} & \textbf{Count} & \textbf{Mean} & \textbf{Std} & \textbf{Q1} & \textbf{Median} & \textbf{Q3} & \textbf{IQR} & \textbf{Lower Whisker} & \textbf{Upper Whisker} \\
        \hline
        Ours & 111 & 81.33 & 34.77 & 87.28 & 100.00 & 100.00 & 12.72 & 68.75 & 100.00 \\
        LLM-SR & 111 & 42.87 & 38.61 & 2.93 & 37.34 & 81.78 & 78.85 & 0.00 & 100.00 \\
        LASR & 111 & 68.31 & 35.36 & 45.35 & 84.31 & 100.00 & 54.65 & 0.00 & 100.00 \\
        ICSR & 111 & 34.07 & 30.67 & 7.46 & 27.29 & 52.26 & 44.80 & 0.00 & 100.00 \\
        PySR & 111 & 65.67 & 38.18 & 28.60 & 88.11 & 100.00 & 71.40 & 0.00 & 100.00 \\
        Operon & 111 & 66.26 & 39.23 & 32.07 & 86.43 & 99.91 & 67.84 & 0.00 & 100.00 \\
        TPSR & 111 & 38.90 & 32.79 & 5.89 & 32.55 & 62.62 & 56.73 & 0.00 & 100.00 \\
        PhyE2E & 111 & 34.26 & 35.64 & 2.58 & 18.76 & 65.77 & 63.19 & 0.00 & 100.00 \\
        E2E & 111 & 50.66 & 36.99 & 14.06 & 56.78 & 86.51 & 72.45 & 0.00 & 100.00 \\
        NeSymRes & 34 & 35.13 & 38.74 & 6.86 & 13.54 & 78.12 & 71.25 & 1.51 & 100.00 \\
        PSE & 111 & 59.57 & 35.69 & 26.31 & 68.89 & 96.77 & 70.46 & 0.00 & 100.00 \\
        uDSR & 111 & 78.35 & 35.10 & 73.59 & 97.83 & 100.00 & 26.41 & 36.53 & 100.00 \\
        SINDy & 111 & 27.51 & 26.31 & 3.92 & 17.20 & 48.03 & 44.11 & 0.00 & 99.95 \\
        PhySO & 111 & 26.29 & 29.49 & 2.69 & 14.73 & 37.79 & 35.10 & 0.00 & 90.37 \\
        \hline
    \end{tabular}
    }
\begin{tablenotes}
\footnotesize
\item Note: Since NeSymRes can only handle symbolic regression tasks with dimensions less than or equal to $3$, while the Lsr-transform dataset contains scenarios with up to $8$ variables, the evaluated sample count (Count = 34) for NeSymRes reflects only the subset of tasks with dimensions $\le 3$.
\end{tablenotes}
\end{table*}

\begin{table*}[htbp]
    \centering
    \caption{Performance distribution of complexity for expressions learned by symbolic regression methods on the Lsr-transform benchmark dataset. }
    \scalebox{0.88}{
    \label{tab:lsr_complex}
    \begin{tabular}{lcccccccccc}
        \hline
        \textbf{Method} & \textbf{Count} & \textbf{Mean} & \textbf{Std} & \textbf{Q1} & \textbf{Median} & \textbf{Q3} & \textbf{IQR} & \textbf{Lower Whisker} & \textbf{Upper Whisker} \\
        \hline
        Ours & 111 & 30.66 & 22.90 & 15.50 & 26.00 & 38.00 & 22.50 & 1.00 & 70.00 \\
        LLM-SR & 111 & 56.40 & 22.48 & 45.00 & 51.00 & 61.00 & 16.00 & 21.00 & 84.00 \\
        LASR & 111 & 16.90 & 6.84 & 11.50 & 16.00 & 22.00 & 10.50 & 1.00 & 32.00 \\
        ICSR & 111 & 26.99 & 9.27 & 21.00 & 27.00 & 32.00 & 11.00 & 5.00 & 43.00 \\
        PySR & 111 & 11.90 & 2.90 & 10.00 & 13.00 & 14.00 & 4.00 & 5.00 & 19.00 \\
        Operon & 111 & 75.63 & 20.68 & 76.00 & 81.00 & 89.00 & 13.00 & 59.00 & 99.00 \\
        TPSR & 111 & 46.50 & 11.52 & 39.00 & 45.00 & 53.00 & 14.00 & 23.00 & 71.00 \\
        PhyE2E & 111 & 42.62 & 33.13 & 24.50 & 35.00 & 50.50 & 26.00 & 0.00 & 82.00 \\
        E2E & 111 & 42.66 & 16.58 & 31.50 & 41.00 & 51.00 & 19.50 & 13.00 & 79.00 \\
        NeSymRes & 34 & 11.76 & 3.01 & 10.00 & 12.00 & 14.00 & 4.00 & 7.00 & 17.00 \\
        PSE & 111 & 17.71 & 6.98 & 13.00 & 17.00 & 21.00 & 8.00 & 1.00 & 31.00 \\
        uDSR & 111 & 304.98 & 281.62 & 125.00 & 242.00 & 397.50 & 272.50 & 5.00 & 605.00 \\
        SINDy & 111 & 72.32 & 51.55 & 31.00 & 65.00 & 93.00 & 62.00 & 9.00 & 175.00 \\
        PhySO & 111 & 10.59 & 4.58 & 7.00 & 10.00 & 13.00 & 6.00 & 1.00 & 21.00 \\
        \hline
    \end{tabular}

    }
        \begin{tablenotes}
\footnotesize
\item Note: Since PhyE2E failed to learn valid expressions on certain data, its corresponding expression complexity is recorded as $0$ in those instances. Consequently, the Lower Whisker for this method in the statistical distribution is shown as $0$.
\end{tablenotes}
\end{table*}

\begin{table*}[htbp]
    \centering
    \caption{Accuracy at 0.1 threshold performance distribution of symbolic regression methods on Nguyen benchmark problem set.}
    \scalebox{0.88}{
    \label{tab:nguyen_acc}
    \begin{tabular}{lcccccccccc}
        \hline
        \textbf{Method} & \textbf{Count} & \textbf{Mean} & \textbf{Std} & \textbf{Q1} & \textbf{Median} & \textbf{Q3} & \textbf{IQR} & \textbf{Lower Whisker} & \textbf{Upper Whisker} \\
        \hline
        Ours & 12 & 100.00 & 0.00 & 100.00 & 100.00 & 100.00 & 0.00 & 100.00 & 100.00 \\
        LLM-SR & 12 & 57.68 & 46.85 & 5.68 & 82.60 & 99.63 & 93.95 & 0.00 & 100.00 \\
        LASR & 12 & 97.25 & 7.03 & 99.62 & 100.00 & 100.00 & 0.38 & 100.00 & 100.00 \\
        ICSR & 12 & 87.05 & 14.07 & 80.65 & 89.00 & 100.00 & 19.35 & 77.40 & 100.00 \\
        PySR & 12 & 99.57 & 1.17 & 100.00 & 100.00 & 100.00 & 0.00 & 100.00 & 100.00 \\
        Operon & 12 & 82.44 & 28.06 & 81.03 & 94.00 & 97.25 & 16.23 & 63.00 & 100.00 \\
        TPSR & 12 & 81.81 & 28.57 & 81.45 & 90.35 & 99.55 & 18.10 & 59.50 & 100.00 \\
        PhyE2E & 12 & 33.01 & 38.93 & 1.75 & 16.75 & 61.83 & 60.08 & 0.50 & 100.00 \\
        E2E & 12 & 81.63 & 14.51 & 72.75 & 84.40 & 92.83 & 20.08 & 57.50 & 100.00 \\
        NeSymRes & 12 & 50.60 & 27.93 & 33.20 & 49.75 & 64.50 & 31.30 & 11.00 & 100.00 \\
        PSE & 12 & 88.03 & 30.43 & 100.00 & 100.00 & 100.00 & 0.00 & 100.00 & 100.00 \\
        uDSR & 12 & 89.75 & 28.50 & 95.40 & 100.00 & 100.00 & 4.60 & 88.60 & 100.00 \\
        SINDy & 12 & 73.88 & 39.54 & 39.05 & 100.00 & 100.00 & 60.95 & 3.60 & 100.00 \\
        PhySO & 12 & 66.42 & 33.57 & 48.50 & 77.25 & 96.63 & 48.13 & 0.00 & 100.00 \\
        \hline
    \end{tabular}
    }
\end{table*}

\begin{table*}[htbp]
    \centering
    \caption{Performance distribution of complexity for expressions learned by symbolic regression methods on the Nguyen benchmark problem set.}
    \scalebox{0.88}{
    \label{tab:nguyen_complex}
    \begin{tabular}{lcccccccccc}
        \hline
        \textbf{Method} & \textbf{Count} & \textbf{Mean} & \textbf{Std} & \textbf{Q1} & \textbf{Median} & \textbf{Q3} & \textbf{IQR} & \textbf{Lower Whisker} & \textbf{Upper Whisker} \\
        \hline
        Ours & 12 & 18.17 & 6.45 & 14.50 & 19.00 & 21.25 & 6.75 & 5.00 & 27.00 \\
        LLM-SR & 12 & 31.42 & 22.90 & 14.50 & 23.50 & 54.50 & 40.00 & 3.00 & 65.00 \\
        LASR & 12 & 15.08 & 10.84 & 7.75 & 12.00 & 21.00 & 13.25 & 2.00 & 34.00 \\
        ICSR & 12 & 12.33 & 5.85 & 7.75 & 14.00 & 15.25 & 7.50 & 2.00 & 23.00 \\
        PySR & 12 & 10.50 & 6.08 & 7.00 & 9.00 & 13.50 & 6.50 & 2.00 & 21.00 \\
        Operon & 12 & 73.83 & 13.89 & 69.00 & 74.00 & 82.00 & 13.00 & 57.00 & 95.00 \\
        TPSR & 12 & 20.58 & 6.23 & 16.00 & 20.50 & 24.00 & 8.00 & 10.00 & 31.00 \\
        PhyE2E & 12 & 17.25 & 9.46 & 9.25 & 18.00 & 22.75 & 13.50 & 4.00 & 34.00 \\
        E2E & 12 & 20.75 & 8.48 & 15.25 & 20.00 & 29.00 & 13.75 & 8.00 & 33.00 \\
        NeSymRes & 12 & 8.25 & 3.82 & 5.75 & 7.50 & 8.75 & 3.00 & 5.00 & 12.00 \\
        PSE & 12 & 11.83 & 6.41 & 7.00 & 10.00 & 18.25 & 11.25 & 2.00 & 21.00 \\
        uDSR & 12 & 30.17 & 21.80 & 17.25 & 24.50 & 36.25 & 19.00 & 3.00 & 64.00 \\
        SINDy & 12 & 51.83 & 10.80 & 43.50 & 53.00 & 62.00 & 18.50 & 32.00 & 62.00 \\
        PhySO & 12 & 10.58 & 3.37 & 9.00 & 11.50 & 13.00 & 4.00 & 3.00 & 15.00 \\
        \hline
    \end{tabular}
    }
\end{table*}

\begin{table*}[htbp]
    \centering
    \caption{Accuracy at 0.1 threshold performance distribution of symbolic regression methods on Nguyen-c benchmark problem set.}
    \scalebox{0.88}{
    \label{tab:nguyenc_acc}
    \begin{tabular}{lcccccccccc}
        \hline
        \textbf{Method} & \textbf{Count} & \textbf{Mean} & \textbf{Std} & \textbf{Q1} & \textbf{Median} & \textbf{Q3} & \textbf{IQR} & \textbf{Lower Whisker} & \textbf{Upper Whisker} \\
        \hline
        Ours & 6 & 100.00 & 0.00 & 100.00 & 100.00 & 100.00 & 0.00 & 100.00 & 100.00 \\
        LLM-SR & 6 & 60.33 & 48.63 & 16.12 & 81.00 & 99.38 & 83.25 & 0.00 & 100.00 \\
        LASR & 6 & 89.42 & 15.73 & 85.25 & 96.75 & 100.00 & 14.75 & 82.50 & 100.00 \\
        ICSR & 6 & 96.83 & 5.07 & 94.38 & 100.00 & 100.00 & 5.62 & 88.50 & 100.00 \\
        PySR & 6 & 100.00 & 0.00 & 100.00 & 100.00 & 100.00 & 0.00 & 100.00 & 100.00 \\
        Operon & 6 & 76.67 & 35.87 & 51.12 & 99.50 & 99.88 & 48.75 & 26.00 & 100.00 \\
        TPSR & 6 & 94.50 & 7.96 & 88.00 & 99.25 & 100.00 & 12.00 & 84.00 & 100.00 \\
        PhyE2E & 6 & 70.33 & 39.28 & 36.25 & 90.75 & 99.50 & 63.25 & 20.00 & 100.00 \\
        E2E & 6 & 93.58 & 6.37 & 88.75 & 94.50 & 99.12 & 10.38 & 85.00 & 100.00 \\
        NeSymRes & 6 & 60.25 & 36.29 & 28.12 & 53.75 & 94.38 & 66.25 & 26.50 & 100.00 \\
        PSE & 6 & 93.25 & 14.15 & 97.00 & 99.25 & 100.00 & 3.00 & 96.50 & 100.00 \\
        uDSR & 6 & 99.75 & 0.61 & 100.00 & 100.00 & 100.00 & 0.00 & 100.00 & 100.00 \\
        SINDy & 6 & 84.58 & 31.00 & 88.75 & 100.00 & 100.00 & 11.25 & 85.00 & 100.00 \\
        PhySO & 6 & 79.33 & 28.96 & 69.50 & 92.00 & 99.88 & 30.38 & 27.50 & 100.00 \\
        \hline
    \end{tabular}
    }
\end{table*}
\begin{table*}[htbp]
    \centering
    \caption{Performance distribution of complexity for expressions learned by symbolic regression methods on the Nguyen-c benchmark problem set.}
    \scalebox{0.88}{
    \label{tab:nguyenc_complex}
    \begin{tabular}{lcccccccccc}
        \hline
        \textbf{Method} & \textbf{Count} & \textbf{Mean} & \textbf{Std} & \textbf{Q1} & \textbf{Median} & \textbf{Q3} & \textbf{IQR} & \textbf{Lower Whisker} & \textbf{Upper Whisker} \\
        \hline
        Ours & 6 & 13.33 & 4.80 & 12.00 & 15.00 & 15.00 & 3.00 & 11.00 & 19.00 \\
        LLM-SR & 6 & 27.50 & 17.00 & 19.50 & 22.50 & 30.00 & 10.50 & 10.00 & 32.00 \\
        LASR & 6 & 15.50 & 3.94 & 14.25 & 15.50 & 18.25 & 4.00 & 9.00 & 20.00 \\
        ICSR & 6 & 11.50 & 4.68 & 10.25 & 11.00 & 14.75 & 4.50 & 4.00 & 17.00 \\
        PySR & 6 & 17.67 & 9.29 & 11.50 & 17.00 & 23.25 & 11.75 & 6.00 & 31.00 \\
        Operon & 6 & 53.83 & 36.06 & 25.00 & 74.00 & 76.50 & 51.50 & 6.00 & 83.00 \\
        TPSR & 6 & 18.33 & 9.56 & 11.50 & 19.50 & 23.00 & 11.50 & 6.00 & 32.00 \\
        PhyE2E & 6 & 17.67 & 8.55 & 12.75 & 22.00 & 23.75 & 11.00 & 4.00 & 24.00 \\
        E2E & 6 & 17.17 & 6.79 & 11.75 & 19.00 & 22.50 & 10.75 & 8.00 & 24.00 \\
        NeSymRes & 6 & 8.67 & 1.37 & 8.00 & 8.50 & 9.00 & 1.00 & 7.00 & 9.00 \\
        PSE & 6 & 18.83 & 7.55 & 14.00 & 16.00 & 21.75 & 7.75 & 12.00 & 32.00 \\
        uDSR & 6 & 39.33 & 21.66 & 26.00 & 32.50 & 57.00 & 31.00 & 15.00 & 67.00 \\
        SINDy & 6 & 48.67 & 14.90 & 38.00 & 50.00 & 62.00 & 24.00 & 30.00 & 62.00 \\
        PhySO & 6 & 8.83 & 3.54 & 6.75 & 9.00 & 10.50 & 3.75 & 4.00 & 14.00 \\
        \hline
    \end{tabular}
    }
\end{table*}

\begin{table*}[htbp]
    \centering
    \caption{Accuracy at 0.1 threshold performance distribution of symbolic regression methods on Constant benchmark problem set.}
    \scalebox{0.88}{
    \label{tab:constant_acc}
    \begin{tabular}{lcccccccccc}
        \hline
        \textbf{Method} & \textbf{Count} & \textbf{Mean} & \textbf{Std} & \textbf{Q1} & \textbf{Median} & \textbf{Q3} & \textbf{IQR} & \textbf{Lower Whisker} & \textbf{Upper Whisker} \\
        \hline
        Ours & 8 & 100.00 & 0.00 & 100.00 & 100.00 & 100.00 & 0.00 & 100.00 & 100.00 \\
        LLM-SR & 8 & 79.14 & 38.10 & 81.45 & 99.10 & 99.85 & 18.40 & 95.60 & 100.00 \\
        LASR & 8 & 99.58 & 1.20 & 100.00 & 100.00 & 100.00 & 0.00 & 100.00 & 100.00 \\
        ICSR & 8 & 86.91 & 15.73 & 80.25 & 93.50 & 98.13 & 17.88 & 61.00 & 100.00 \\
        PySR & 8 & 99.66 & 0.63 & 99.70 & 100.00 & 100.00 & 0.30 & 100.00 & 100.00 \\
        Operon & 8 & 89.61 & 16.32 & 89.68 & 94.75 & 99.13 & 9.45 & 87.50 & 100.00 \\
        TPSR & 8 & 85.44 & 18.04 & 78.15 & 93.50 & 98.38 & 20.22 & 52.00 & 100.00 \\
        PhyE2E & 8 & 58.75 & 45.72 & 10.85 & 76.50 & 99.63 & 88.78 & 0.50 & 100.00 \\
        E2E & 8 & 88.51 & 16.90 & 84.55 & 97.40 & 99.50 & 14.95 & 67.60 & 100.00 \\
        NeSymRes & 8 & 59.46 & 34.48 & 40.03 & 51.35 & 94.38 & 54.35 & 10.80 & 100.00 \\
        PSE & 8 & 93.28 & 13.96 & 94.30 & 99.75 & 100.00 & 5.70 & 92.20 & 100.00 \\
        uDSR & 8 & 94.51 & 11.63 & 96.98 & 98.60 & 100.00 & 3.02 & 95.40 & 100.00 \\
        SINDy & 8 & 81.23 & 24.72 & 59.60 & 96.95 & 99.63 & 40.03 & 42.00 & 100.00 \\
        PhySO & 8 & 65.40 & 34.47 & 49.73 & 65.55 & 98.20 & 48.47 & 0.00 & 100.00 \\
        \hline
    \end{tabular}
    }
\end{table*}

\begin{table*}[htbp]
    \centering
    \caption{Performance distribution of complexity for expressions learned by symbolic regression methods on the Constant problem set.}
    \scalebox{0.88}{
    \label{tab:constant_complex}
    \begin{tabular}{lcccccccccc}
        \hline
        \textbf{Method} & \textbf{Count} & \textbf{Mean} & \textbf{Std} & \textbf{Q1} & \textbf{Median} & \textbf{Q3} & \textbf{IQR} & \textbf{Lower Whisker} & \textbf{Upper Whisker} \\
        \hline
        Ours & 8 & 11.38 & 5.07 & 8.00 & 12.00 & 13.50 & 5.50 & 5.00 & 20.00 \\
        LLM-SR & 8 & 42.88 & 28.93 & 19.50 & 38.50 & 59.25 & 39.75 & 10.00 & 87.00 \\
        LASR & 8 & 15.12 & 8.89 & 10.25 & 14.50 & 20.50 & 10.25 & 3.00 & 30.00 \\
        ICSR & 8 & 12.88 & 2.59 & 11.00 & 12.50 & 13.50 & 2.50 & 10.00 & 15.00 \\
        PySR & 8 & 11.38 & 7.76 & 5.75 & 10.50 & 13.25 & 7.50 & 3.00 & 17.00 \\
        Operon & 8 & 74.00 & 10.53 & 64.50 & 75.00 & 80.50 & 16.00 & 61.00 & 89.00 \\
        TPSR & 8 & 21.62 & 6.70 & 16.00 & 19.50 & 25.00 & 9.00 & 16.00 & 32.00 \\
        PhyE2E & 8 & 15.88 & 5.69 & 14.50 & 16.00 & 18.25 & 3.75 & 13.00 & 19.00 \\
        E2E & 8 & 27.75 & 19.57 & 13.00 & 21.50 & 39.50 & 26.50 & 8.00 & 61.00 \\
        NeSymRes & 8 & 7.62 & 2.20 & 6.75 & 7.50 & 8.50 & 1.75 & 6.00 & 11.00 \\
        PSE & 8 & 24.38 & 8.91 & 15.00 & 26.50 & 32.00 & 17.00 & 13.00 & 35.00 \\
        uDSR & 8 & 39.50 & 22.38 & 24.00 & 31.00 & 59.00 & 35.00 & 15.00 & 75.00 \\
        SINDy & 8 & 54.38 & 12.74 & 51.75 & 62.00 & 62.00 & 10.25 & 57.00 & 62.00 \\
        PhySO & 8 & 10.12 & 4.42 & 6.50 & 11.00 & 14.00 & 7.50 & 4.00 & 15.00 \\
        \hline
    \end{tabular}
    }
\end{table*}

\begin{table*}[htbp]
    \centering
    \caption{Accuracy at 0.1 threshold performance distribution of symbolic regression methods on Keijzer benchmark problem set.}
    \scalebox{0.88}{
    \label{tab:keijzer_acc}
    \begin{tabular}{lcccccccccc}
        \hline
        \textbf{Method} & \textbf{Count} & \textbf{Mean} & \textbf{Std} & \textbf{Q1} & \textbf{Median} & \textbf{Q3} & \textbf{IQR} & \textbf{Lower Whisker} & \textbf{Upper Whisker} \\
        \hline
        Ours & 15 & 97.77 & 8.65 & 100.00 & 100.00 & 100.00 & 0.00 & 100.00 & 100.00 \\
        LLM-SR & 15 & 36.71 & 40.89 & 4.75 & 13.50 & 80.41 & 75.66 & 0.00 & 99.00 \\
        LASR & 15 & 81.18 & 28.66 & 66.35 & 99.73 & 100.00 & 33.65 & 26.40 & 100.00 \\
        ICSR & 15 & 80.08 & 32.25 & 77.85 & 99.20 & 100.00 & 22.16 & 77.29 & 100.00 \\
        PySR & 15 & 86.73 & 25.24 & 91.25 & 100.00 & 100.00 & 8.75 & 86.20 & 100.00 \\
        Operon & 15 & 59.05 & 38.11 & 18.06 & 72.04 & 97.10 & 79.04 & 10.30 & 100.00 \\
        TPSR & 15 & 49.43 & 38.06 & 18.55 & 40.30 & 88.85 & 70.30 & 0.00 & 100.00 \\
        PhyE2E & 15 & 25.61 & 32.81 & 3.00 & 13.00 & 33.35 & 30.35 & 0.00 & 51.24 \\
        E2E & 15 & 47.68 & 41.08 & 6.70 & 46.70 & 96.47 & 89.76 & 3.10 & 100.00 \\
        NeSymRes & 15 & 31.74 & 34.99 & 7.89 & 16.00 & 41.70 & 33.82 & 0.20 & 91.90 \\
        PSE & 15 & 73.66 & 35.51 & 50.73 & 99.30 & 100.00 & 49.27 & 11.60 & 100.00 \\
        uDSR & 15 & 71.89 & 41.27 & 27.80 & 99.70 & 100.00 & 72.20 & 5.00 & 100.00 \\
        SINDy & 15 & 50.69 & 40.95 & 9.35 & 41.50 & 98.92 & 89.57 & 2.20 & 100.00 \\
        PhySO & 15 & 39.12 & 40.39 & 7.72 & 15.20 & 74.00 & 66.28 & 0.00 & 100.00 \\
        \hline
    \end{tabular}
    }
\end{table*}

\begin{table*}[htbp]
    \centering
    \caption{Performance distribution of complexity for expressions learned by symbolic regression methods on the Keijzer benchmark problem set.}
    \scalebox{0.88}{
    \label{tab:keijzer_complex}
    \begin{tabular}{lcccccccccc}
        \hline
        \textbf{Method} & \textbf{Count} & \textbf{Mean} & \textbf{Std} & \textbf{Q1} & \textbf{Median} & \textbf{Q3} & \textbf{IQR} & \textbf{Lower Whisker} & \textbf{Upper Whisker} \\
        \hline
        Ours & 15 & 14.07 & 7.62 & 8.00 & 11.00 & 18.00 & 10.00 & 7.00 & 24.00 \\
        LLM-SR & 15 & 39.67 & 28.73 & 19.50 & 29.00 & 55.00 & 35.50 & 8.00 & 78.00 \\
        LASR & 15 & 15.53 & 10.27 & 8.50 & 15.00 & 20.50 & 12.00 & 2.00 & 35.00 \\
        ICSR & 15 & 17.07 & 9.55 & 9.00 & 15.00 & 24.00 & 15.00 & 4.00 & 35.00 \\
        PySR & 15 & 12.93 & 7.47 & 7.50 & 14.00 & 18.00 & 10.50 & 2.00 & 26.00 \\
        Operon & 15 & 75.80 & 13.87 & 73.00 & 79.00 & 81.00 & 8.00 & 67.00 & 93.00 \\
        TPSR & 15 & 24.47 & 10.78 & 18.50 & 23.00 & 28.00 & 9.50 & 11.00 & 31.00 \\
        PhyE2E & 15 & 21.00 & 11.10 & 14.00 & 16.00 & 26.50 & 12.50 & 9.00 & 44.00 \\
        E2E & 15 & 30.67 & 18.67 & 16.00 & 22.00 & 50.50 & 34.50 & 8.00 & 59.00 \\
        NeSymRes & 15 & 9.40 & 2.44 & 8.00 & 9.00 & 11.50 & 3.50 & 6.00 & 14.00 \\
        PSE & 15 & 17.80 & 12.81 & 7.00 & 15.00 & 28.00 & 21.00 & 2.00 & 42.00 \\
        uDSR & 15 & 30.93 & 20.55 & 14.00 & 31.00 & 34.50 & 20.50 & 4.00 & 64.00 \\
        SINDy & 15 & 46.00 & 22.80 & 34.00 & 62.00 & 62.00 & 28.00 & 4.00 & 62.00 \\
        PhySO & 15 & 8.13 & 3.64 & 6.00 & 8.00 & 11.50 & 5.50 & 2.00 & 13.00 \\
        \hline
    \end{tabular}
    }
\end{table*}

\begin{table*}[htbp]
    \centering
    \caption{Accuracy at 0.1 threshold performance distribution of symbolic regression methods on R benchmark problem set.}
    \scalebox{0.88}{
    \label{tab:r_acc}
    \begin{tabular}{lcccccccccc}
        \hline
        \textbf{Method} & \textbf{Count} & \textbf{Mean} & \textbf{Std} & \textbf{Q1} & \textbf{Median} & \textbf{Q3} & \textbf{IQR} & \textbf{Lower Whisker} & \textbf{Upper Whisker} \\
        \hline
        Ours & 3 & 100.00 & 0.00 & 100.00 & 100.00 & 100.00 & 0.00 & 100.00 & 100.00 \\
        LLM-SR & 3 & 56.67 & 46.46 & 37.50 & 70.00 & 82.50 & 45.00 & 5.00 & 95.00 \\
        LASR & 3 & 68.00 & 31.05 & 53.00 & 70.00 & 84.00 & 31.00 & 36.00 & 98.00 \\
        ICSR & 3 & 67.00 & 26.85 & 52.50 & 62.00 & 79.00 & 26.50 & 43.00 & 96.00 \\
        PySR & 3 & 71.67 & 25.66 & 57.50 & 65.00 & 82.50 & 25.00 & 50.00 & 100.00 \\
        Operon & 3 & 64.67 & 18.01 & 58.50 & 73.00 & 75.00 & 16.50 & 44.00 & 77.00 \\
        TPSR & 3 & 61.33 & 32.72 & 42.50 & 45.00 & 72.00 & 29.50 & 40.00 & 99.00 \\
        PhyE2E & 3 & 34.67 & 36.23 & 15.50 & 30.00 & 51.50 & 36.00 & 1.00 & 73.00 \\
        E2E & 3 & 59.00 & 15.10 & 51.00 & 57.00 & 66.00 & 15.00 & 45.00 & 75.00 \\
        NeSymRes & 3 & 28.67 & 30.86 & 11.00 & 15.00 & 39.50 & 28.50 & 7.00 & 64.00 \\
        PSE & 3 & 89.67 & 13.05 & 84.50 & 94.00 & 97.00 & 12.50 & 75.00 & 100.00 \\
        uDSR & 3 & 92.67 & 3.51 & 91.00 & 93.00 & 94.50 & 3.50 & 89.00 & 96.00 \\
        SINDy & 3 & 73.67 & 29.37 & 60.50 & 79.00 & 89.50 & 29.00 & 42.00 & 100.00 \\
        PhySO & 3 & 36.00 & 20.42 & 28.00 & 43.00 & 47.50 & 19.50 & 13.00 & 52.00 \\
        \hline
    \end{tabular}
    }
\end{table*}
\clearpage
\begin{table*}[htbp]
    \centering
    \caption{Performance distribution of complexity for expressions learned by symbolic regression methods on the R benchmark problem set.}
    \scalebox{0.88}{
    \label{tab:r_complex}
    \begin{tabular}{lcccccccccc}
        \hline
        \textbf{Method} & \textbf{Count} & \textbf{Mean} & \textbf{Std} & \textbf{Q1} & \textbf{Median} & \textbf{Q3} & \textbf{IQR} & \textbf{Lower Whisker} & \textbf{Upper Whisker} \\
        \hline
        Ours & 3 & 30.33 & 10.07 & 25.00 & 29.00 & 35.00 & 10.00 & 21.00 & 41.00 \\
        LLM-SR & 3 & 30.33 & 17.10 & 20.50 & 22.00 & 36.00 & 15.50 & 19.00 & 50.00 \\
        LASR & 3 & 19.67 & 2.52 & 18.50 & 20.00 & 21.00 & 2.50 & 17.00 & 22.00 \\
        ICSR & 3 & 16.33 & 3.79 & 15.00 & 18.00 & 18.50 & 3.50 & 12.00 & 19.00 \\
        PySR & 3 & 24.33 & 7.37 & 21.50 & 27.00 & 28.50 & 7.00 & 16.00 & 30.00 \\
        Operon & 3 & 83.00 & 7.21 & 79.00 & 81.00 & 86.00 & 7.00 & 77.00 & 91.00 \\
        TPSR & 3 & 25.33 & 8.33 & 22.00 & 28.00 & 30.00 & 8.00 & 16.00 & 32.00 \\
        PhyE2E & 3 & 18.00 & 6.08 & 14.50 & 15.00 & 20.00 & 5.50 & 14.00 & 25.00 \\
        E2E & 3 & 23.67 & 12.66 & 16.50 & 19.00 & 28.50 & 12.00 & 14.00 & 38.00 \\
        NeSymRes & 3 & 8.00 & 0.00 & 8.00 & 8.00 & 8.00 & 0.00 & 8.00 & 8.00 \\
        PSE & 3 & 21.67 & 9.29 & 16.50 & 19.00 & 25.50 & 9.00 & 14.00 & 32.00 \\
        uDSR & 3 & 33.00 & 2.00 & 32.00 & 33.00 & 34.00 & 2.00 & 31.00 & 35.00 \\
        SINDy & 3 & 46.33 & 27.14 & 38.50 & 62.00 & 62.00 & 23.50 & 15.00 & 62.00 \\
        PhySO & 3 & 13.67 & 9.02 & 9.00 & 13.00 & 18.00 & 9.00 & 5.00 & 23.00 \\
        \hline
    \end{tabular}
    }
\end{table*}
\section{Experimental Setup and Results for Noise and Ablation Studies}\label{sectionH}
The performance of our proposed multi-agent SR framework depends on several key factors, including the selection of agent strategies such as whether strategies are dynamically assembled based on the data noise level, the search state or fixed strategies are used, the number of strategies and the underlying LLM backbone utilized.

\subsection{Noise Robustness Analysis}
To comprehensively evaluate the stability of the models under varying noise environments, we introduced data noise at levels of 0.1\%, 1.0\%, and 10.0\% across two distinct sets of benchmark suites: a partial lsr-transform dataset which includes physical units, and the complete Nguyen, Nguyen-c, Constant, Keijzer, and R datasets which represent pure mathematical structures. We then compared the Accuracy 0.1 performance against various baseline models. 

For the noise generation, we employ an additive Gaussian noise model. The noisy target data, denoted as $y_{noisy}$, is generated from the clean target data, $y_{clean}$, according to the following formula: $
y_{noisy} = y_{clean} + \text{noise\_level} \times \text{std}(y_{clean}) \times \mathcal{N}(0, 1)
$ 
Here, $\mathcal{N}(0, 1)$ denotes a standard normal distribution, and $\text{std}(y_{clean})$ represents the standard deviation of the clean target variable. The noise levels (\text{noise\_level}) are set to 0.1\%, 1\%, and 10\%. This noise generation method is referenced from the  PSE~\cite{PSE}.

For the noise experiments utilizing Lsr\_transform, our evaluation encompasses I.24.6\_1\_1, I.32.5\_1\_1, I.32.5\_0\_1, I.24.6\_2\_1, III.19.51\_3\_0, II.21.32\_3\_0, I.48.2\_1\_0, II.11.3\_0\_0, II.6.15b\_1\_0, and II.15.5\_1\_0. In addition to these specific instances, the evaluation also covers the complete sets of the Nguyen, Nguyen-c, Constant, Keijzer, and R benchmarks. The specific mathematical expressions for these datasets are detailed in Tables~\ref{tab:lsr_transform_1}, \ref{tab:lsr_transform_2}, \ref{tab:lsr_transform_3} and \ref{tab:benchmark_settings}.

\subsubsection{Performance on Partial Lsr-transform Benchmark Dataset}


Figs. \ref{fig:fig2} c, d, and e present the test results on a subset of the Lsr-transform dataset containing variables with physical meanings. At noise levels of 0.1\% and 1.0\%, our proposed framework demonstrates exceptionally high accuracy with extremely tight variance, maintaining a median strictly close to 100\%. Even when the noise level is aggressively increased to 10.0\% (Fig. \ref{fig:fig2}e), our model retains excellent robustness, significantly outperforming baselines such as LLM-SR, LASR, Operon, and E2E. We attribute this stability of the model in noisy environments primarily to two key designs within the framework: On the one hand, directly integrating the physical meanings of variables into the agent's contextual descriptions provides effective physical information guidance for the agent to generate expressions. On the other hand, the inner-skeleton candidates produced by Physics-aware Dimensional Decomposition serve as physical law constraints throughout the search process. Through the synergy of these two mechanisms, even in the face of severe data perturbations, the agent can generate and assemble structurally sound candidate subterms via the two-layer skeleton based on physical consistency rules, thereby reducing the interference of pure numerical noise on the structural search of the expression.
\subsubsection{Performance on General Benchmark Datasets}
Figs. \ref{fig:fig2}f, g, and h illustrate the model's performance on the complete Nguyen, Nguyen-c, Constant, Keijzer, and R benchmark suites. At the 0.1\% and 1.0\% noise levels, our method maintains a leading median accuracy, performing on par with advanced baselines like PySR and LASR. This indicates that even without the guidance of physical information, our framework inherently possesses a robust degree of noise resistance in pure mathematical tasks. However, under the highly challenging 10.0\% noise condition (Fig. \ref{fig:fig2}h), all evaluated models experience varying degrees of performance degradation and increased prediction variance. As for our model, although it maintains a median accuracy of over 90\%, it is also affected to a certain extent: the lower bound of accuracy for some test cases exhibits a noticeable drop, accompanied by multiple outliers. This objectively reflects that in pure mathematical search spaces lacking explicit physical constraints, when high-level noise severely disrupts the underlying data patterns, our model's attempts to fit these highly noisy data points will lead to a certain degree of performance degradation. Despite these limitations, the overall performance of our method in noisy environments remains significantly superior to most baseline models.

The detailed performance distributions of the evaluated SR methods under 0.1\%, 1\%, and 10\% noise levels are presented in Tables~\ref{tab:lsr_noise_0.1_acc}, \ref{tab:lsr_noise_1_acc}, and~\ref{tab:lsr_noise_10_acc} for the Lsr-transform benchmark, and in Tables~\ref{tab:standard_noise_0.1_acc}, \ref{tab:standard_noise_1_acc}, and~\ref{tab:standard_noise_10_acc} for the general benchmarks (Nguyen, Nguyen-c, Constant, Keijzer, and R).
\subsection{Model Ablation Study}
The tests were conducted on a comprehensive benchmark suite that encompasses the complete Nguyen-c scenario, alongside partial Constant, Keijzer, R, and Lsr-transform scenarios. The datasets chosen for the ablation studies include Nguyen1-c, Nguyen2-c, Nguyen5-c, Nguyen8-c, Nguyen9-c, Nguyen10-c, Keijzer-11, Constant-4, R-1, R-2, and I.24.6\_1\_1. Furthermore, in the ablation experiments evaluating the LLM base model, the specific scenario utilized is I.29.16\_1\_0.

\subsubsection{Strategy Quantity And Dynamic Combination Ablation} First, we investigate the impact of the number of collaborative search strategies on model performance. In this experiment, we establish a baseline using a single Inner-Skeleton Generation strategy: the outer-skeleton is fixed as $T_1$, and the agent directly outputs the complete mathematical expression. This strategy is equivalent to the traditional LLM-based direct equation generation paradigm. Building upon this baseline, we incrementally introduced 1, 2, and 3 Dynamic strategies generated by meta-agents, thereby constructing search strategy combinations with varying search diversity. As illustrated in Fig. \ref{fig:fig2}i, with the increase in the number of collaborative search strategies, the overall model performance exhibits a continuous optimization trend (i.e., the symbolic recovery rate and accuracy steadily increase, while the average number of iterations significantly decreases). When employing the Only Dynamic strategy, the symbolic recovery rate is a mere 9.09\%. This indicates that while the dynamic search mechanism can iteratively optimize candidate expressions, the search process is prone to falling into local optima due to a lack of sufficient structural diversity. On the other hand, using solely the inner-skeleton generation agent increases the recovery rate to 36.36\%, yet the overall search capability remains limited. Integrating the foundational inner-skeleton generation strategy with an increasing number of Dynamic agents substantially enhances both the symbolic recovery rate and search efficiency. Notably, the combination of one inner-skeleton generation agent and three Dynamic agents achieves a 100.00\% recovery rate and 100.00\% accuracy within an average of only 24.0 iterations. This demonstrates that increasing the number of independent search strategies not only significantly boosts performance but also fully leverages the knowledge-sharing role of the global elite pool. Multiple search populations collaboratively explore different regions of the symbolic search space, while elite individuals are continuously propagated across populations via asynchronous knowledge transfer, effectively mitigating search stagnation and accelerating convergence toward optimal solutions.

\subsubsection{Fixed Search Strategy Ablation}  Furthermore, we analyzed the contributions of different Atomic Agents within the entire search framework. We conducted an analysis of the fixed search strategy by evaluating varying combinations of the designed atomic agents (Fig. \ref{fig:fig2}j). In this section of the experiment, the total number of strategies is uniformly set to 2. Referring to the framework's architecture, the atomic agents consist of History Summarization (Agent A), Subterm Decomposition (Agent B), Operator-Variable Decomposition (Agent C), Outer-Skeleton Generation (Agent D), Inner-Skeleton Generation (Agent E), and Operator Generation (Agent F).

A horizontal comparison reveals that generating the outer-skeleton (i.e., Configuration D, utilizing 2 strategies) achieves a recovery rate of 36.36\%, matching the performance of using a single (1) inner-skeleton generation strategy shown in Fig. \ref{fig:fig2}i. Regarding the iteration count, generating the outer-skeleton (41.0 iterations) requires slightly fewer attempts than the single inner-skeleton strategy (51.0 iterations). This result indicates that simply increasing the quantity of a one-sided generation strategy (such as generating only the outer-skeleton) can accelerate the search process to some extent through concurrency, but it fails to effectively raise the upper bound of the model's exploratory capabilities. Moreover, when we combine Operator-Variable Decomposition with Inner-Skeleton Generation (Configuration CE), the performance actually experiences a significant drop, with the recovery rate falling to 18.18\%. This is likely because the isolated decomposition of operator variables, lacking the constraint of a complete outer structure, leads to fragmented exploration of the search space (for example, essential operators might have been incorrectly decomposed or removed). This further demonstrates that localized strategies can be counterproductive if not rationally paired. In contrast, the complete ABCDE configuration achieves an optimal balance, yielding a 45.45\% recovery rate and the lowest average iterations (28.0) among the tested groups. Removing the History Summarization agent (Configuration BCDE) degrades performance, dropping the recovery rate to 27.27\% and increasing the average iterations to 43.0, which highlights the critical role of textual historical context in guiding equation exploration. Additionally, the inclusion of the Operator Generation agent (Configuration FBCDE) provides no additional improvement to the recovery rate (remaining at 45.45\%) but increases the computational cost to an average of 36.0 iterations, suggesting that over-segmenting generative tasks can introduce unnecessary search overhead. Overall, structural decomposition reduces the complexity of expression generation, operator generation enhances the diversity of candidate expressions, and history summarization continuously accumulates and transfers search experience. These functions operate synergistically, collectively elevating the model's search efficiency and symbolic recovery capabilities.

\subsubsection{LLM Backbone Ablation} Moreover, we investigate the extent to which different LLM backbones influence the convergence speed and fitness trajectory of the model. The results in Fig. \ref{fig:fig2}k display the iterative trajectories of fitness values over 100 iterations for various models on the I.29.16\_1\_0 from the Lsr-transform dataset, ranging from closed-source to smaller open-source models. Advanced models such as ChatGPT-5, Gemini-2.5pro, and DeepSeek-V3 exhibit rapid convergence, successfully navigating to the lowest fitness values within the first 30 iterations. However, smaller models also demonstrate highly competitive performance. Specifically, 7B parameter open-source LLMs such as Qwen2.5-7b and DeepSeek-R1-7b maintain viable and competitive search trajectories. This high efficiency is largely attributed to the core role of the agents and the multi-agent collaboration mechanism within the architecture. Moreover, to optimize execution for models with smaller parameters, we streamlined the prompt structures by naturally integrating target units directly into the agent's context and memory descriptions, rather than simply listing them as isolated elements. This confirms that the framework possesses strong generalizability, maintaining high operational efficacy across a diverse spectrum of LLM capabilities and parameter scales.

\begin{figure*}[t]
    \centering
        \includegraphics[width=0.6\linewidth]{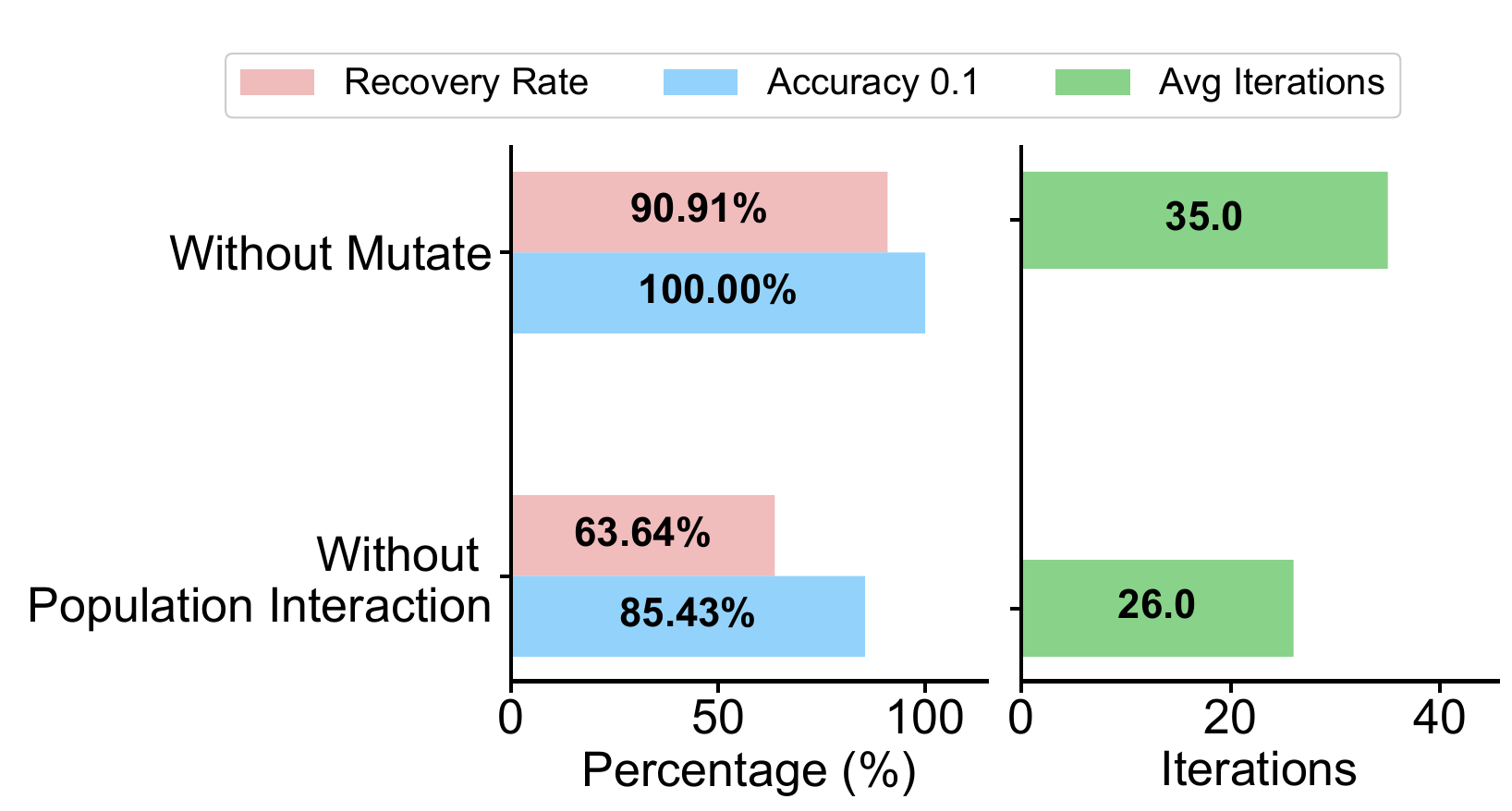}
   \caption{{\color{black} 
\textbf{}  Ablation study of components in the HUME framework. Performance metrics including Recovery Rate, Accuracy 0.1 (left panel), and Average Iterations (right panel) are evaluated by removing the mutation mechanism (``Without Mutate'') and the cross-population information sharing mechanism (``Without Population Interaction'') from the baseline four strategies. 
}
}
    \label{fig:fig11}
\end{figure*}
\subsubsection{Mutation and Population Interaction Ablation}
To assess the individual contributions of the mutation and cross-population interaction mechanisms within the HUME framework, we conducted an ablation study as depicted in Fig.~\ref{fig:fig11}. Specifically, the framework was evaluated with four strategies configured under the ``1 E Agent + 3 Dynamic'' setting (detailed in Fig.~\ref{fig:fig7}a).

When the mutation mechanism is removed (i.e., relying solely on the equation skeletons generated by the agents), the prediction accuracy of the model remains at 100.00\%, the exact recovery rate reaches 90.91\%, and the average number of convergence iterations is 35.0. This demonstrates that relying exclusively on the inner and outer equation skeletons generated by the agents can already achieve excellent baseline performance. The mutation mechanism primarily serves an auxiliary function, enhancing population diversity by adding variables or operators, which in turn improves model efficacy; simultaneously, this mechanism increases the number of candidate equations evaluated within a single iteration, thereby effectively reducing the total number of iterations required for convergence and optimizing search efficiency. Furthermore, when the population interaction mechanism is removed, local populations evolve completely independently and no longer share information regarding elite individuals across domains via the global population. This leads to a substantial degradation in the overall performance of the framework. Under these conditions, the equation recovery rate drops to 63.64\%, the prediction accuracy falls to 85.43\%, and the average number of iterations increases to 26.0.

\begin{table*}[htbp]
    \centering
    \caption{Accuracy at 0.1 threshold performance distribution of SR methods on Lsr-transform benchmark with 0.1\% noise.}
    \scalebox{0.88}{
    \label{tab:lsr_noise_0.1_acc}
    \begin{tabular}{lcccccccccc}
        \hline
        \textbf{Method} & \textbf{Count} & \textbf{Mean} & \textbf{Std} & \textbf{Q1} & \textbf{Median} & \textbf{Q3} & \textbf{IQR} & \textbf{Lower Whisker} & \textbf{Upper Whisker} \\
        \hline
        Ours & 10 & 99.22 & 2.45 & 100.00 & 100.00 & 100.00 & 0.00 & 100.00 & 100.00 \\
        LLM-SR & 10 & 45.33 & 34.29 & 10.76 & 51.81 & 76.85 & 66.09 & 2.33 & 87.83 \\
        LASR & 10 & 61.11 & 26.73 & 55.06 & 69.34 & 80.91 & 25.85 & 51.17 & 84.77 \\
        PySR & 10 & 96.82 & 4.60 & 94.17 & 99.66 & 99.98 & 5.81 & 86.32 & 100.00 \\
        Operon & 10 & 65.48 & 37.39 & 47.57 & 77.24 & 91.14 & 43.57 & 1.18 & 99.94 \\
        E2E & 10 & 55.10 & 33.35 & 36.77 & 59.24 & 81.90 & 45.12 & 1.57 & 96.53 \\
        PhyE2E & 10 & 4.78 & 7.10 & 0.10 & 2.65 & 6.26 & 6.15 & 0.00 & 7.22 \\
        PSE & 10 & 54.93 & 31.46 & 36.18 & 62.70 & 73.84 & 37.67 & 3.46 & 97.09 \\
        uDSR & 10 & 84.63 & 23.07 & 79.03 & 96.12 & 96.94 & 17.90 & 70.47 & 100.00 \\
        \hline
    \end{tabular}
    }
\end{table*}

\begin{table*}[htbp]
    \centering
    \caption{Accuracy at 0.1 threshold performance distribution of SR methods on Lsr-transform benchmark with 1\% noise.}
    \scalebox{0.88}{
    \label{tab:lsr_noise_1_acc}
    \begin{tabular}{lcccccccccc}
        \hline
        \textbf{Method} & \textbf{Count} & \textbf{Mean} & \textbf{Std} & \textbf{Q1} & \textbf{Median} & \textbf{Q3} & \textbf{IQR} & \textbf{Lower Whisker} & \textbf{Upper Whisker} \\
        \hline
        Ours & 10 & 90.77 & 27.57 & 99.99 & 100.00 & 100.00 & 0.01 & 99.99 & 100.00 \\
        LLM-SR & 10 & 43.11 & 33.89 & 11.75 & 37.63 & 79.03 & 67.28 & 2.42 & 83.57 \\
        LASR & 10 & 67.07 & 32.83 & 67.76 & 83.75 & 85.55 & 17.79 & 65.25 & 91.02 \\
        PySR & 10 & 82.61 & 33.25 & 92.76 & 98.87 & 99.95 & 7.18 & 91.65 & 100.00 \\
        Operon & 10 & 66.47 & 39.09 & 40.29 & 87.25 & 94.96 & 54.67 & 2.10 & 99.80 \\
        E2E & 10 & 37.82 & 22.69 & 18.62 & 33.96 & 52.17 & 33.55 & 12.98 & 76.41 \\
        PhyE2E & 10 & 8.01 & 7.53 & 1.02 & 7.31 & 11.07 & 10.05 & 0.00 & 21.13 \\
        PSE & 10 & 49.93 & 23.73 & 38.33 & 55.95 & 66.27 & 27.95 & 9.58 & 82.58 \\
        uDSR & 10 & 80.91 & 26.35 & 80.27 & 93.24 & 96.44 & 16.17 & 78.20 & 99.66 \\
        \hline
    \end{tabular}
    }
\end{table*}

\begin{table*}[htbp]
    \centering
    \caption{Accuracy at 0.1 threshold performance distribution of SR methods on Lsr-transform benchmark with 10\% noise.}
    \scalebox{0.88}{
    \label{tab:lsr_noise_10_acc}
    \begin{tabular}{lcccccccccc}
        \hline
        \textbf{Method} & \textbf{Count} & \textbf{Mean} & \textbf{Std} & \textbf{Q1} & \textbf{Median} & \textbf{Q3} & \textbf{IQR} & \textbf{Lower Whisker} & \textbf{Upper Whisker} \\
        \hline
        Ours & 10 & 88.70 & 30.24 & 95.81 & 98.75 & 99.99 & 4.18 & 94.72 & 100.00 \\
        LLM-SR & 10 & 36.65 & 26.42 & 13.70 & 35.74 & 61.48 & 47.78 & 3.55 & 73.69 \\
        LASR & 10 & 59.83 & 34.96 & 31.59 & 72.89 & 86.01 & 54.43 & 2.98 & 98.80 \\
        PySR & 10 & 75.14 & 31.36 & 79.52 & 86.80 & 90.72 & 11.20 & 77.50 & 99.22 \\
        Operon & 10 & 53.97 & 33.04 & 30.45 & 64.81 & 80.11 & 49.66 & 1.69 & 92.36 \\
        E2E & 10 & 26.62 & 19.51 & 12.96 & 26.34 & 36.24 & 23.28 & 1.18 & 64.12 \\
        PhyE2E & 10 & 6.51 & 8.64 & 0.24 & 2.99 & 11.02 & 10.77 & 0.00 & 26.11 \\
        PSE & 10 & 43.84 & 32.16 & 12.22 & 47.68 & 73.69 & 61.47 & 1.70 & 85.02 \\
        uDSR & 10 & 73.56 & 36.68 & 47.80 & 94.42 & 96.92 & 49.12 & 6.05 & 99.37 \\
        \hline
    \end{tabular}
    }
\end{table*}

\begin{table*}[htbp]
    \centering
    \caption{Accuracy at 0.1 threshold performance distribution of SR methods on Nguyen, Nguyen-c, Constant, Keijzer, and R benchmarks with 0.1\% noise.}
    \scalebox{0.88}{
    \label{tab:standard_noise_0.1_acc}
    \begin{tabular}{lcccccccccc}
        \hline
        \textbf{Method} & \textbf{Count} & \textbf{Mean} & \textbf{Std} & \textbf{Q1} & \textbf{Median} & \textbf{Q3} & \textbf{IQR} & \textbf{Lower Whisker} & \textbf{Upper Whisker} \\
        \hline
        Ours & 44 & 97.51 & 7.68 & 99.72 & 100.00 & 100.00 & 0.28 & 99.32 & 100.00 \\
        LLM-SR & 44 & 88.41 & 24.33 & 94.85 & 99.20 & 100.00 & 5.15 & 91.00 & 100.00 \\
        LASR & 44 & 90.41 & 20.59 & 98.12 & 100.00 & 100.00 & 1.88 & 96.50 & 100.00 \\
        PySR & 44 & 92.65 & 16.82 & 98.50 & 100.00 & 100.00 & 1.50 & 97.00 & 100.00 \\
        Operon & 44 & 76.84 & 31.02 & 69.78 & 92.25 & 99.12 & 29.34 & 39.40 & 100.00 \\
        E2E & 44 & 72.39 & 31.69 & 53.72 & 87.00 & 97.52 & 43.80 & 3.00 & 100.00 \\
        PhyE2E & 44 & 50.35 & 35.15 & 18.45 & 48.25 & 84.92 & 66.47 & 0.00 & 100.00 \\
        PSE & 44 & 83.97 & 26.42 & 74.75 & 99.65 & 100.00 & 25.25 & 43.20 & 100.00 \\
        uDSR & 44 & 84.18 & 30.23 & 91.50 & 98.85 & 100.00 & 8.50 & 89.20 & 100.00 \\
        \hline
    \end{tabular}
    }
\end{table*}

\begin{table*}[htbp]
    \centering
    \caption{Accuracy at 0.1 threshold performance distribution of SR methods on Nguyen, Nguyen-c, Constant, Keijzer, and R benchmarks with 1\% noise.}
    \scalebox{0.88}{
    \label{tab:standard_noise_1_acc}
    \begin{tabular}{lcccccccccc}
        \hline
        \textbf{Method} & \textbf{Count} & \textbf{Mean} & \textbf{Std} & \textbf{Q1} & \textbf{Median} & \textbf{Q3} & \textbf{IQR} & \textbf{Lower Whisker} & \textbf{Upper Whisker} \\
        \hline
        Ours & 44 & 96.06 & 8.27 & 97.75 & 99.10 & 100.00 & 2.25 & 97.00 & 100.00 \\
        LLM-SR & 44 & 88.26 & 21.91 & 88.34 & 97.00 & 98.90 & 10.56 & 73.68 & 100.00 \\
        LASR & 44 & 87.55 & 22.47 & 89.75 & 99.75 & 100.00 & 10.25 & 77.50 & 100.00 \\
        PySR & 44 & 90.25 & 20.73 & 94.35 & 100.00 & 100.00 & 5.65 & 91.50 & 100.00 \\
        Operon & 44 & 76.77 & 30.97 & 69.78 & 92.25 & 99.12 & 29.34 & 39.40 & 100.00 \\
        E2E & 44 & 67.45 & 30.46 & 52.55 & 75.95 & 92.62 & 40.07 & 0.00 & 100.00 \\
        PhyE2E & 44 & 59.14 & 35.93 & 23.38 & 70.15 & 94.95 & 71.57 & 1.00 & 100.00 \\
        PSE & 44 & 86.07 & 25.11 & 74.62 & 99.15 & 100.00 & 25.38 & 40.62 & 100.00 \\
        uDSR & 44 & 83.32 & 29.07 & 88.12 & 98.00 & 99.52 & 11.40 & 73.00 & 100.00 \\
        \hline
    \end{tabular}
    }
\end{table*}

\begin{table*}[htbp]
    \centering
    \caption{Accuracy at 0.1 threshold performance distribution of SR methods on Nguyen, Nguyen-c, Constant, Keijzer, and R benchmarks with 10\% noise.}
    \scalebox{0.88}{
    \label{tab:standard_noise_10_acc}
    \begin{tabular}{lcccccccccc}
        \hline
        \textbf{Method} & \textbf{Count} & \textbf{Mean} & \textbf{Std} & \textbf{Q1} & \textbf{Median} & \textbf{Q3} & \textbf{IQR} & \textbf{Lower Whisker} & \textbf{Upper Whisker} \\
        \hline
        Ours & 44 & 83.70 & 19.85 & 75.90 & 92.10 & 100.00 & 24.10 & 41.00 & 100.00 \\
        LLM-SR & 44 & 70.42 & 26.80 & 44.54 & 79.15 & 92.82 & 48.28 & 16.10 & 100.00 \\
        LASR & 44 & 81.08 & 23.87 & 64.00 & 95.78 & 100.00 & 36.00 & 20.00 & 100.00 \\
        PySR & 44 & 79.56 & 23.09 & 62.50 & 85.75 & 100.00 & 37.50 & 29.40 & 100.00 \\
        Operon & 44 & 76.67 & 30.91 & 69.78 & 92.25 & 99.12 & 29.34 & 39.40 & 100.00 \\
        E2E & 44 & 42.32 & 28.48 & 18.38 & 35.10 & 63.85 & 45.47 & 0.00 & 100.00 \\
        PhyE2E & 44 & 50.57 & 36.00 & 15.12 & 59.75 & 78.88 & 63.75 & 0.00 & 100.00 \\
        PSE & 44 & 77.12 & 25.63 & 61.25 & 86.50 & 98.58 & 37.33 & 27.80 & 100.00 \\
        uDSR & 44 & 63.26 & 30.87 & 42.75 & 74.80 & 90.95 & 48.20 & 0.00 & 100.00 \\
        \hline
    \end{tabular}
    }
\end{table*}

\section{Model Iteration Analysis and Performance Limitations} \label{limitations}
This section aims to demonstrate the dynamic evolution process of our HUME during the search process, along with its performance boundaries.

\begin{figure}[ht]
    \centering
        \includegraphics[width=0.7\linewidth]{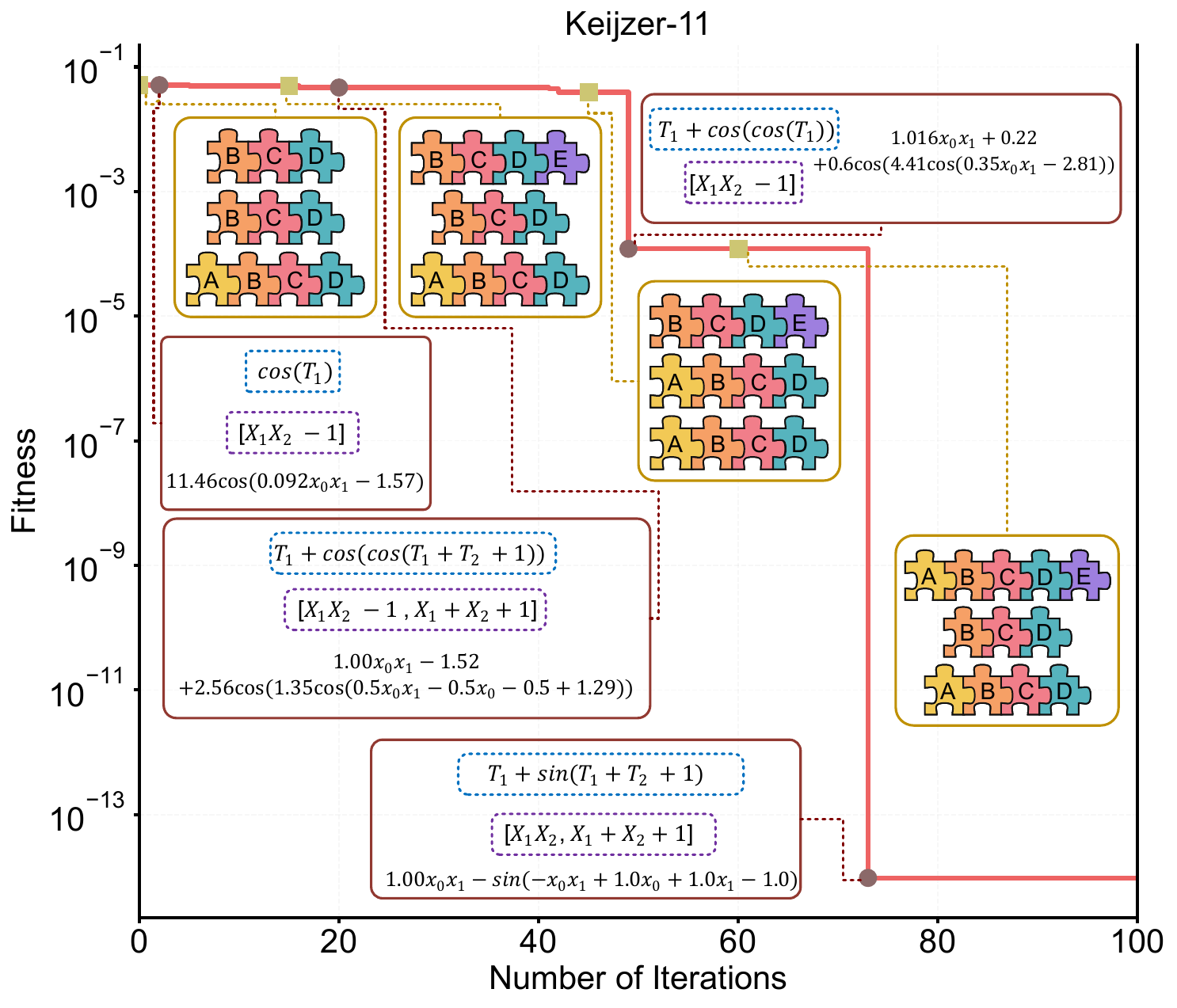}
   \caption{{\color{black} 
\textbf{}  The iterative evolutionary process of the model on the Keijzer-11 benchmark. The red solid line represents the downward trend of fitness over iterations. The solid boxes display the dynamic evolution of the inner and outer skeletons (dashed boxes), alongside the complete equations at different search stages. The combinatorial changes of the puzzle modules visually reflect the adaptive adjustment of the multi-agent collaborative strategy under varying search states.
}
}
    \label{fig:fig8}
\end{figure}

\begin{figure*}[t]
    \centering
        \includegraphics[width=0.7\linewidth]{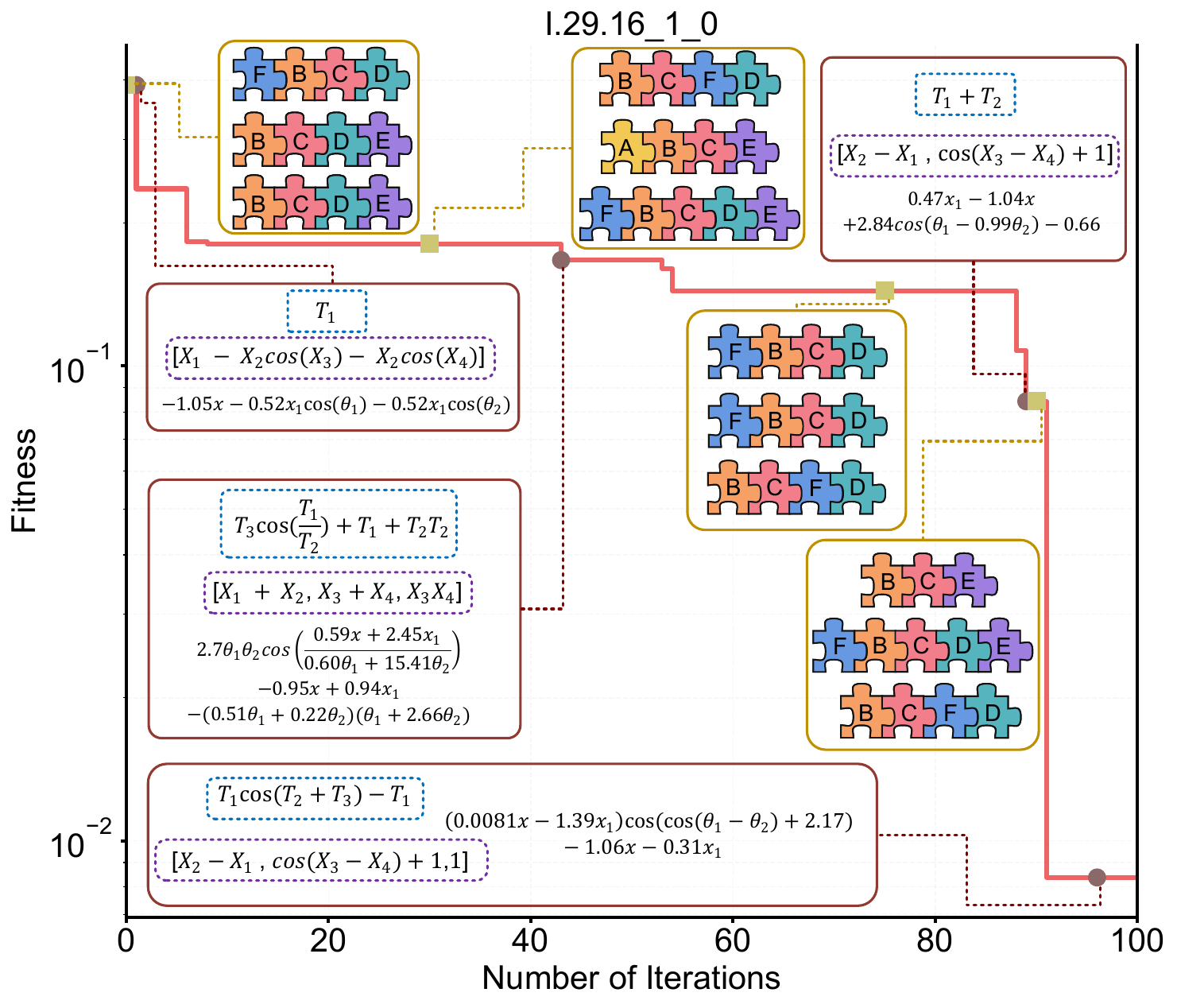}
   \caption{{\color{black}
\textbf{}  The iterative evolutionary process of the model on the I.29.16\_1\_0 benchmark. The red solid line represents the downward trend of fitness over iterations. The solid boxes display the dynamic evolution of the inner and outer skeletons (dashed boxes), alongside the complete equations at different search stages. The combinatorial changes of the puzzle modules visually reflect the adaptive adjustment of the multi-agent collaborative strategy under varying search states.
}
}
    \label{fig:fig9}
\end{figure*}

In the search trajectory of Keijzer-11 (Fig. \ref{fig:fig8}), the evolution of the expression clearly exhibits hierarchical and modular characteristics. During the initial phase (iterations 0 to 45), the model preliminarily constructs relatively simple expressions, such as $\cos(T_1)$. Throughout this period, the inner skeleton successfully captures fundamental correlations among some variables. However, due to the imperfect overall topological structure of the outer layer, it fails to fit the data well, causing the fitness to stagnate at the $10^{-1}$ magnitude for an extended period.When the system perceives obvious local stagnation in the search state, the multi-agent collaborative mechanism autonomously triggers a dynamic adjustment of the search strategy. Around the 50th iteration, the meta-agent introduces Agent A based on the current state to provide prior knowledge guidance. This completes the first structural breakthrough, successfully constructing a more complex new outer skeleton: $T_1 + \cos(\cos(T_1))$. This optimization of the outer skeleton enables the search to successfully escape the local optimum, resulting in a sudden, multi-order-of-magnitude drop in fitness. Subsequently, between the 50th and 70th iterations, the model further explores the combinatorial forms of the outer skeleton $T$ based on the existing foundation. Concurrently, the cosine operator in the outer skeleton is replaced by a sine operator, leading the model to discover the true expression.It can be observed that during the iterative process, the essential morphological changes of the inner skeleton remain relatively gradual and stable (starting around the 20th iteration), whereas the outer skeleton undergoes multiple successions. This phenomenon demonstrates the core advantage of combining the dual-skeleton design with a multi-agent strategy. The multi-agent system can dynamically alter its search strategy in real time based on the current search state. Rather than conducting a completely random search within a vast solution space, the algorithm first establishes a reasonably accurate inner skeleton and then proceeds to explore a more optimal outer skeleton. This approach achieves an intelligent structural evolution driven by the search strategy, rather than a blind search.
When processing physical equations with relatively complex nonlinear features, the current framework exhibits certain limitations. Taking the benchmark I.29.16\_1\_0 as an example, its true equation is $x_1\cos(\theta_1 - \theta_2) - \sqrt{x^2 + x_1^2\cos(\theta_1 - \theta_2)^2 - x_1^2}$. The structure of this equation is relatively complex, consisting of a subtractive outer skeleton, and one of its terms contains a radical nesting of a polynomial and a squared trigonometric function. This coupling of multi-layer heterogeneous operators increases the search difficulty, ultimately leading to the model's failure to discover the true equation.Observing the search trajectory in Fig. \ref{fig:fig9} reveals that during the middle stage of the iteration (around round 45), the model successfully captured the core angular feature $\cos(\theta_1 - \theta_2)$ through the exploration of the inner skeleton. However, during the subsequent evolution towards the complete equation structure, the system failed to successfully construct the correct outer skeleton containing the square root ($\sqrt{\dots}$).At this point, the search process was influenced by the characteristics of trigonometric functions. Because trigonometric functions possess high flexibility in fitting nonlinear residuals, when the model failed to generate the correct radical outer structure, the system tended to continue adding trigonometric operators into the outer skeleton to further reduce the fitness error. This led to the generation of structures such as $T_3\cos(\frac{T_1}{T_2})$ in the middle to late stages of the iteration (around rounds 80 to 100), and ultimately converged to deeply nested expressions like $\cos(\cos(\theta_1 - \theta_2) + \dots)$. This case demonstrates that although the generation of inner and outer skeletons improves the ability to search for complex equations, when there is nesting of polynomials, radicals, and trigonometric or transcendental functions within the target equation, the search space for the outer structure expands significantly. In such cases, the model tends to produce excessive nesting of transcendental function operators (e.g., double cosines) to substitute for the true algebraic structure, failing to restore the final physical equation.

\section{Driver Behaviour Scenarios}\label{sectionC}
This section summarizes the data utilized for the car-following scenarios, details the constant optimization methods applied during the search process, and introduces the relevant car-following baseline models along with their parameters.

\subsection{NGSIM Dataset Introduction}\label{sectionC1}
We use the open-access trajectory dataset from the Next Generation SIMulation (NGSIM) program \cite{fhwa_ngsim}. Specifically, we use data collected on a 640-meter segment of U.S. Highway 101 (Hollywood Freeway) in Los Angeles, California, between 7:50 AM and 8:35 AM on June 15, 2005. The raw dataset includes 6,101 vehicles monitored with trajectories sampled at 10 Hz. After filtering out erroneous records and screening based on vehicle spacing, headway, and following time, we obtain 108 valid car-following vehicle pairs, each lasting at least 35 seconds. Unlike previous standard benchmarks, the ground-truth formula for the car-following problem is unknown; instead, we rely entirely on real-world empirical data to construct interpretable analytic models with excellent fitting performance.

\subsection{Car-Following Models Coefficient Optimization}\label{sectionC2}
During the optimization of constants within the symbolic regression of car-following behaviour, we utilize two distinct evaluation strategies to ensure accuracy and structural stability.

For single-vehicle trajectory evaluation, based on temporal coupling relationships and the predicted acceleration, we employ a Symplectic Euler integration method to iteratively solve for the positions and speeds along the entire trajectory. To evaluate the models, we utilize a fitting score ($r_{fit}$) \cite{guo2025sr} that is adjusted to the arithmetic mean of the position and speed fitting scores. This metric evaluates the root sum of squared errors normalized by the respective standard deviations ($\sigma_x$ and $\sigma_v$) and is formulated as:

$$r_{fit} = \frac{1}{2} \left[ \frac{1}{1 + \frac{1}{\sigma_x} \sqrt{\sum_{k=1}^N (x(k) - \hat{x}(k))^2}} + \frac{1}{1 + \frac{1}{\sigma_v} \sqrt{\sum_{k=1}^N (v(k) - \hat{v}(k))^2}} \right]$$

To integrate this into a loss-minimization framework, the final loss is directly calculated as the inverse of the fitting score ($1/r_{fit}$).

For continuous platoon flow trajectory evaluation, based on temporal coupling relationships and the obtained acceleration, we employ the Symplectic Euler integration method to iteratively solve for the positions along the entire trajectory. To ensure structural stability across multiple varied trajectories, a global Normalized Mean Square Error (NMSE) evaluation is concurrently employed. For each individual trajectory, the NMSE is computed as the mean squared error of the simulated position divided by the variance of the ground-truth position ($\sigma_x^2$), which can be mathematically expressed as:

$$NMSE = \frac{\frac{1}{N}\sum_{k=1}^N (x(k) - \hat{x}(k))^2}{\sigma_x^2}$$

The overall global fitness score is determined by averaging the NMSE values across all valid vehicle pairs. 

\subsection{Results from Driver Behaviour Data}\label{sectionC3}
Table \ref{tab:car_following_models} provides a comprehensive summary of the car-following models evaluated in this study, including classical models (i.e., IDM \cite{treiber2000congested} and GHR \cite{gazis1961nonlinear}), baseline SR methods (i.e., PySR and SR-LLM \cite{guo2025sr}), and our proposed approach. For each method, the table details its specific mathematical expression and provides a thorough explanation of the corresponding internal components. To enhance readability and explicitly distinguish the model structures, the dynamic input variables are highlighted in blue, while the constants and behavioural parameters that require calibration during the optimization process are marked in red. Table \ref{tab:learned_equations} presents the explicitly car-following models across different data scenarios, including the global multi-vehicle scenario (all 108 car-following pairs), a specific single vehicle pair (pair 210-240), and the continuous platoon flow scenario (a platoon of 15 vehicles). 
To prevent the algorithm from converging to local optima, we configured the optimizer with 10 hot starts (involving multiple random perturbations of the initial parameters). Furthermore, the maximum execution time for the optimization algorithm was strictly bounded to 30 minutes, thereby striking a balance between search efficiency and parameter precision.

Table \ref{tab:nmse_pos_distribution} and Table \ref{tab:nmse_vel_distribution} respectively present the statistical performance of each model in terms of position and velocity NMSEs on 108 independent car-following pairs. Table \ref{tab:nmse_pos_platoon} and Table \ref{tab:nmse_vel_platoon} detail the position and velocity NMSE distributions under the continuous vehicle platoon scenario (consisting of 15 vehicles, forming 14 continuous car-following pairs).
\begin{table}[htbp]
\centering
\caption{Summary of Car-Following Models and Parameters}
\label{tab:car_following_models}
\renewcommand{\arraystretch}{1.8} 
\begin{tabular}{@{} c c >{\centering\arraybackslash}m{7.5cm} @{}}
\toprule
\textbf{Method} & \textbf{Expression} & \textbf{Explanation} \\
\midrule

\textbf{IDM} & 
$\begin{gathered}
a_n(t) = \textcolor{red}{a_{max}} \left[ 1 - \left(\frac{\textcolor{blue}{v}}{\textcolor{red}{v_0}}\right)^{\textcolor{red}{\delta}} - \left(\frac{s^*(\textcolor{blue}{v}, \textcolor{blue}{\Delta v})}{\textcolor{blue}{s}}\right)^2 \right] \\
\text{where} \quad s^*(\textcolor{blue}{v}, \textcolor{blue}{\Delta v}) = \textcolor{red}{s_0} + \textcolor{blue}{v}\textcolor{red}{T} + \frac{\textcolor{blue}{v}\textcolor{blue}{\Delta v}}{2\sqrt{\textcolor{red}{\alpha}\textcolor{red}{b}}} \\
\textcolor{blue}{v} = \textcolor{black}{v_n(t)}, \quad \textcolor{blue}{\Delta v} = \textcolor{black}{v_n(t)} - \textcolor{black}{v_{n-1}(t)} \\
\textcolor{blue}{s} = \textcolor{black}{x_{n-1}(t)} - \textcolor{black}{x_n(t)} - \textcolor{black}{l_n}
\end{gathered}$ & 
In this model, $\textcolor{blue}{v}$ and $\textcolor{red}{v_0}$ represent the current velocity and the desired velocity of the following vehicle, respectively. The term $\textcolor{blue}{\Delta v}$ denotes the relative velocity between the ego vehicle and the leading vehicle, while $\textcolor{blue}{s}$ indicates the current net bumper-to-bumper distance based on the absolute positions ($\textcolor{blue}{x_n}$, $\textcolor{blue}{x_{n-1}}$). For the parameters, $\textcolor{red}{s_0}$ is the minimum net distance in congested traffic, $\textcolor{red}{a_{max}}$ and $\textcolor{red}{b}$ represent the maximum acceleration and comfortable deceleration, $\textcolor{red}{T}$ is the desired safety time gap, and $\textcolor{red}{\delta}$ is the free acceleration exponent. The parameter $\textcolor{red}{l_n}$ denotes the physical length of the following vehicle. \\
\midrule

\textbf{GHR} & 
$\displaystyle a_n(t) = \textcolor{red}{c} \textcolor{black}{v}_n(t)^{\textcolor{red}{m}} \frac{\textcolor{blue}{\Delta v}_{n-1, n}(t - \textcolor{red}{\tau})}{\textcolor{blue}{\Delta x}_{n-1, n}^{\textcolor{red}{l}}(t - \textcolor{red}{\tau})}$& 
Here, $\textcolor{blue}{v_n(t)}$ is the current velocity of the following vehicle, $\textcolor{blue}{\Delta v_{n-1, n}}$ represents the relative velocity, and $\textcolor{blue}{\Delta x_{n-1, n}}$ indicates the relative distance between the two vehicles. The parameter $\textcolor{red}{c}$ is a behavioural constant that scales the overall acceleration, and $\textcolor{red}{\tau}$ represents the driver's reaction delay time. To unify the variable representation, we write it as $\textcolor{red}{c} \textcolor{blue}{v} \frac{\textcolor{blue}{\Delta v}^{\textcolor{red}{m}}}{\textcolor{blue}{s}^{\textcolor{red}{l}}}$. \\

\midrule

\textbf{PySR} & 
$\displaystyle a_n(t) = \textcolor{red}{c} \frac{\textcolor{blue}{\Delta v}}{\textcolor{red}{T}}$ & 
In this generated expression, $\textcolor{blue}{\Delta v}$ denotes the input relative velocity between the vehicles. The parameters to be calibrated include a dimensionless coefficient $\textcolor{red}{c}$ and the desired safety time gap $\textcolor{red}{T}$. \\
\midrule

\textbf{SR-LLM} & 
$\displaystyle a_n(t) = \textcolor{red}{a_{max}} \left( \left(\textcolor{red}{c} - \frac{\textcolor{blue}{v}}{\textcolor{red}{v_0}}\right)^2 - 1 \right)$ & 
For this model, $\textcolor{blue}{v}$ indicates the current velocity of the following vehicle. The calibration parameters include the maximum acceleration $\textcolor{red}{a_{max}}$, the desired velocity $\textcolor{red}{v_0}$, and a specific structural constant $\textcolor{red}{c}$. \\
\midrule

\textbf{Ours} & 
$\displaystyle a_n(t) = \textcolor{red}{a_{max}} \left(1 - \frac{\textcolor{blue}{v}}{\textcolor{red}{v_0}}\right) - \frac{\textcolor{blue}{v} \cdot \textcolor{blue}{\Delta v}}{\textcolor{red}{v_0} \cdot \textcolor{red}{\tau}} - \textcolor{red}{v_0} \left(\frac{\textcolor{red}{b} \cdot \textcolor{red}{T}}{\textcolor{blue}{s}}\right)$ & 
In our proposed model, $\textcolor{blue}{v}$ and $\textcolor{blue}{\Delta v}$ denote the current velocity and relative velocity respectively, while $\textcolor{blue}{s}$ represents the current net distance. The parameters to optimize include the maximum acceleration $\textcolor{red}{a_{max}}$, the desired velocity $\textcolor{red}{v_0}$, a reaction time $\textcolor{red}{\tau}$, the deceleration parameter $\textcolor{red}{b}$, and the desired safety time gap $\textcolor{red}{T}$. \\

\bottomrule
\end{tabular}
\begin{tablenotes}
\footnotesize
\item Note: For simplicity, and following references \cite{gazis1961nonlinear,treiber2000congested,guo2025sr}, we set the constants as $m = 1$, $l = 1$, and $\delta = 4$. We used a simplified version of the GHR model, denoted as $c v \frac{\Delta v}{s}$.
\end{tablenotes}
\end{table}

\begin{table*}[htbp]
\centering
\caption{Different Car-Following Models and their specific expressions in various scenarios}

\scalebox{0.8}{
\label{tab:learned_equations}
    \renewcommand{\arraystretch}{2}
    \begin{tabular}{@{} c c c c @{}}
    \toprule
    \textbf{Method} & \textbf{ Vehicle Pairs (108 Pairs)} & \textbf{Single Pair (241-240)} & \textbf{Platoon (15 vehicles)} \\
    \midrule
    
    \textbf{IDM} & 
    \begin{tabular}{@{}c@{}}
    $8.91\times 10^{-7} v^4 + 0.324$ \\ 
    $- 3.948 \frac{(0.090 v \Delta v + 0.088 v + 1)^2}{s^2}$
    \end{tabular} & 
    \begin{tabular}{@{}c@{}}
    $1.59 \times 10^{-5} v^4 + 0.283$ \\ 
    $- 152.816 \frac{(0.003 v \Delta v + 0.135 v - 1)^2}{s^2}$
    \end{tabular} & 
    \begin{tabular}{@{}c@{}}
    $6.65 \times 10^{-8} v^4 + 0.718$ \\ 
    $- 0.007 \frac{(0.866 v \Delta v + 0.314 v + 1)^2}{s^2}$
    \end{tabular} \\
    \midrule
    
    \textbf{GHR} & 
    $-0.408 \frac{v \Delta v}{s}$ & 
    $-1.761 \frac{v \Delta v}{s}$ & 
    $-0.012 \frac{v \Delta v}{s}$ \\
    \midrule
    
    \textbf{PySR} & 
    $-0.548 \Delta v$ & 
    $-2.170 \Delta v$ & 
    $-1.352 \Delta v$ \\
    \midrule
    
    \textbf{SR-LLM} & 
    $23.306 (1 - 3.70 \times 10^{-4} v)^2 - 23.092$ & 
    $4.613 (1 - 0.118 v)^2 - 0.894$ & 
    $8.670 (1 - 0.012 v)^2 - 7.630$ \\
    \midrule
    
    \textbf{Ours} & 
    $-0.048 v \Delta v - 0.019 v + 0.715 - \frac{3.627}{s}$ & 
    $-0.095 v \Delta v - 0.060 v + 2.008 - \frac{8.965}{s}$ & 
    $-0.102 v \Delta v - 0.252 v + 3.544 - \frac{17.707}{s}$ \\
    
    \bottomrule
    
    \end{tabular}
    }

\end{table*}

\begin{table*}[htbp]
    \centering
    \caption{Performance distribution of position NMSE on 108 car-following pairs.}
    \scalebox{0.88}{
    \label{tab:nmse_pos_distribution}
    \begin{tabular}{lccccccccc} 
        \hline
        \textbf{Method} & \textbf{Count} & \textbf{Mean} & \textbf{Std} & \textbf{Q1} & \textbf{Median} & \textbf{Q3} & \textbf{IQR} & \textbf{Lower Whisker} & \textbf{Upper Whisker} \\
        \hline
        Ours & 108 & 0.0041 & 0.0263 & 0.0002 & 0.0004 & 0.0010 & 0.0008 & $3.87 \times 10^{-5}$ & 0.0021 \\
        PySR & 108 & 0.0039 & 0.0195 & 0.0005 & 0.0009 & 0.0022 & 0.0017 & $8.37 \times 10^{-5}$ & 0.0044 \\
        SR-LLM & 108 & 0.3692 & 0.8500 & 0.0208 & 0.0704 & 0.2644 & 0.2435 & 0.0016 & 0.5662 \\
        IDM & 108 & 0.0221 & 0.0877 & 0.0009 & 0.0026 & 0.0120 & 0.0111 & 0.0002 & 0.0270 \\
        GHR & 108 & 0.0075 & 0.0255 & 0.0006 & 0.0016 & 0.0041 & 0.0035 & $4.73 \times 10^{-5}$ & 0.0081 \\
        \hline
    \end{tabular}
    }
\end{table*}

\begin{table*}[htbp]
    \centering
    \caption{Performance distribution of speed NMSE on 108 car-following pairs.}
    \scalebox{0.88}{
    \label{tab:nmse_vel_distribution}
    \begin{tabular}{lccccccccc}
        \hline
        \textbf{Method} & \textbf{Count} & \textbf{Mean} & \textbf{Std} & \textbf{Q1} & \textbf{Median} & \textbf{Q3} & \textbf{IQR} & \textbf{Lower Whisker} & \textbf{Upper Whisker} \\
        \hline
        Ours & 108 &  0.1864 & 0.1266 & 0.0985 & 0.1573 & 0.2387 & 0.1401 & 0.0313 & 0.4398 \\
        PySR & 108 & 0.1640 & 0.1016 & 0.0867 & 0.1327 & 0.2201 & 0.1333 & 0.0342 & 0.4097 \\
        SR-LLM & 108 & 2.2478 & 2.1059 & 1.0798 & 1.5204 & 2.2900 & 1.2102 & 0.5518 & 4.0054 \\
        IDM & 108 & 0.5746 & 0.4508 & 0.2817 & 0.4535 & 0.7334 & 0.4517 & 0.0827 & 1.2744 \\
        GHR & 108 & 0.2226 & 0.1323 & 0.1169 & 0.1972 & 0.2926 & 0.1757 & 0.0256 & 0.5377 \\
        \hline
    \end{tabular}
    }
\end{table*}

\begin{table*}[htbp]
    \centering
    \caption{Performance distribution of position NMSE on the continuous vehicle platoon.}
    \label{tab:nmse_pos_platoon}
    \scalebox{0.88}{
    \begin{tabular}{lcccccccccc}
        \hline
        \textbf{Method} & \textbf{Count} & \textbf{Mean} & \textbf{Std} & \textbf{Q1} & \textbf{Median} & \textbf{Q3} & \textbf{IQR} & \textbf{Lower Whisker} & \textbf{Upper Whisker} \\
        \hline
        Ours & 14 & 0.0011 & 0.0006 & 0.0007 & 0.0011 & 0.0014 & 0.0007 & 0.0002 & 0.0018 \\
        PySR & 14 & 0.0022 & 0.0014 & 0.0012 & 0.0016 & 0.0031 & 0.0019 & 0.0004 & 0.0051 \\
        SR-LLM & 14 & 0.0214 & 0.0095 & 0.0135 & 0.0183 & 0.0279 & 0.0145 & 0.0101 & 0.0402 \\
        IDM & 14 & 0.0050 & 0.0018 & 0.0035 & 0.0054 & 0.0067 & 0.0031 & 0.0022 & 0.0075 \\
        GHR & 14 & 1.0947 & 0.9525 & 0.2127 & 1.0818 & 1.8901 & 1.6773 & 0.0124 & 2.8915 \\
        \hline
    \end{tabular}
    }

    \begin{tablenotes}
\footnotesize
\item \textbf{Note:} The evaluated continuous platoon consists of 15 vehicles, which inherently forms 14 corresponding car-following pairs. Thus, the evaluation count is 14. The same applies to the Table \ref{tab:nmse_vel_platoon} below.
\end{tablenotes}
\end{table*}

\begin{table*}[htbp]
    \centering
    \caption{Performance distribution of speed NMSE on the continuous vehicle platoon.}
    \label{tab:nmse_vel_platoon}
    \scalebox{0.88}{
    \begin{tabular}{lcccccccccc}
        \hline
        \textbf{Method} & \textbf{Count}\tnote{*} & \textbf{Mean} & \textbf{Std} & \textbf{Q1} & \textbf{Median} & \textbf{Q3} & \textbf{IQR} & \textbf{Lower Whisker} & \textbf{Upper Whisker} \\
        \hline
        Ours & 14 & 0.0921 & 0.0521 & 0.0546 & 0.0810 & 0.1203 & 0.0658 & 0.0238 & 0.1987 \\
        PySR & 14 & 0.1433 & 0.1087 & 0.0639 & 0.1091 & 0.1627 & 0.0988 & 0.0393 & 0.2953 \\
        SR-LLM & 14 & 0.9850 & 0.0565 & 0.9454 & 0.9966 & 1.0293 & 0.0839 & 0.8913 & 1.0691 \\
        IDM & 14 & 0.3114 & 0.1553 & 0.2017 & 0.2498 & 0.4382 & 0.2365 & 0.0853 & 0.5973 \\
        GHR & 14 & 1.7359 & 0.7208 & 1.1308 & 1.5955 & 2.4358 & 1.3050 & 0.6311 & 2.7488 \\
        \hline
    \end{tabular}
    }
\end{table*}
\section{Pedestrian Dynamics Scenarios}\label{sectionC4}
\subsection{Pedestrian Dataset Introduction}\label{sectionD1}
We utilize the open-access pedestrian trajectory dataset from the single-file experiments \cite{paetzke2023influence}. Specifically, we use the data extracted from the file \texttt{single\_file\_gender\_1\_9.txt}. This dataset captures the continuous movement of 20 pedestrians walking in a closed ring-shaped configuration, with an alternating gender composition (male and female). Similar to the vehicular car-following problem, the exact ground-truth governing formula for pedestrian dynamics remains unknown. Additionally, the method for constructing variables in this scenario is identical to that used in traffic dynamics.

\subsection{Pedestrian Models Coefficient Optimization}\label{sectionD2}
To evaluate the continuous pedestrian platoon flow trajectories, we apply the same coefficient optimization method as in the continuous traffic flow scenario. Based on the temporal coupling relationships between adjacent leader-follower pedestrian pairs and the obtained acceleration, we employ the Symplectic Euler integration method to iteratively solve for the spatial positions across the entire trajectory. To ensure structural stability during multi-pedestrian continuous simulation, a global NMSE is utilized as the evaluation metric. For each individual trajectory, the NMSE is computed as the mean squared error of the simulated position divided by the variance of the ground-truth position ($\sigma_x^2$), which is mathematically expressed as:

$$NMSE = \frac{\frac{1}{N}\sum_{k=1}^N (x(k) - \hat{x}(k))^2}{\sigma_x^2}$$

The overall global fitness score is determined by averaging the NMSE values across all pedestrians in the platoon.

\subsection{Results on Pedestrian Dynamics Scenarios}\label{sectionD3}
Table \ref{tab:pedestrian_equations} presents the specific analytical expressions of the evaluated models (including the classical IDM and GHR, the baseline SR methods PySR and SR-LLM, and our proposed approach) recalibrated for the pedestrian dynamics scenario. Table \ref{tab:nmse_pos_pedestrian} and Table \ref{tab:nmse_vel_pedestrian} quantitatively summarize the performance distributions of these models on the continuous pedestrian platoon in terms of position NMSE and speed NMSE, respectively. 
Consistent with the vehicular scenario optimization settings, to prevent the algorithm from converging to local optima, we configured the optimizer with 10 hot starts (involving multiple random perturbations of the initial parameters). Furthermore, the maximum execution time for the optimization algorithm was strictly bounded to 30 minutes.

\begin{table*}[htbp]
\centering
\caption{Specific equation expressions in the pedestrian dynamics scenario}
\scalebox{1}{
\label{tab:pedestrian_equations}
    \renewcommand{\arraystretch}{2}
    \begin{tabular}{@{} c c @{}}
    \toprule
    \textbf{Method} & \textbf{Pedestrian Platoon (20 pedestrians)} \\
    \midrule
    
    \textbf{IDM} & 
    \begin{tabular}{@{}c@{}}
    $3.66 \times 10^{-4} v^4 + 0.270$ \\ 
    $- 0.028 \frac{(0.140 v \Delta v + 0.199 v + 1)^2}{s^2}$
    \end{tabular} \\
    \midrule
    
    \textbf{GHR} & 
    $0.631 \frac{v \Delta v}{s}$ \\
    \midrule
    
    \textbf{PySR} & 
    $-4.769 \Delta v$ \\
    \midrule
    
    \textbf{SR-LLM} & 
    $9.203 (1 - 0.018 v)^2 - 9.050$ \\
    \midrule
    
    \textbf{Ours} & 
    $-1.685 v \Delta v - 0.529 v + 0.510 - \frac{0.150}{s}$ \\
    
    \bottomrule
    
    \end{tabular}
    }
\end{table*}

\begin{table*}[htbp]
    \centering
    \caption{Performance distribution of position NMSE on the continuous pedestrian platoon.}
    \label{tab:nmse_pos_pedestrian}
    \scalebox{0.7}{
    \begin{tabular}{lcccccccccc}
        \hline
        \textbf{Method} & \textbf{Count}\tnote{*} & \textbf{Mean} & \textbf{Std} & \textbf{Q1} & \textbf{Median} & \textbf{Q3} & \textbf{IQR} & \textbf{Lower Whisker} & \textbf{Upper Whisker} \\
        \hline
        Ours & 20 & $1.49 \times 10^{-4}$ & $8.73 \times 10^{-5}$ & $9.17 \times 10^{-5}$ & $1.41 \times 10^{-4}$ & $1.83 \times 10^{-4}$ & $9.14 \times 10^{-5}$ & $5.47 \times 10^{-5}$ & $2.26 \times 10^{-4}$ \\
        PySR & 20 & $4.55 \times 10^{-4}$ & $8.44 \times 10^{-4}$ & $1.60 \times 10^{-4}$ & $2.23 \times 10^{-4}$ & $3.75 \times 10^{-4}$ & $2.15 \times 10^{-4}$ & $5.74 \times 10^{-5}$ & $5.97 \times 10^{-4}$ \\
        SR-LLM & 20 & 0.0075 & 0.0035 & 0.0053 & 0.0067 & 0.0093 & 0.0040 & 0.0034 & 0.0115 \\
        IDM & 20 & $4.07 \times 10^{-4}$ & $1.79 \times 10^{-4}$ & $3.00 \times 10^{-4}$ & $3.73 \times 10^{-4}$ & $4.72 \times 10^{-4}$ & $1.72 \times 10^{-4}$ & $2.06 \times 10^{-4}$ & $6.09 \times 10^{-4}$ \\
        GHR & 20 & 3.3897 & 1.1625 & 3.7176 & 3.7629 & 3.8170 & 0.0994 & 3.5713 & 3.9584 \\
        \hline
    \end{tabular}
    }
 \begin{tablenotes}
\footnotesize
\item \textbf{Note:} The evaluated continuous pedestrian platoon consists of 20 individuals walking in a closed ring. Because the sequence forms a continuous loop (the last pedestrian follows the first), it inherently forms 20 corresponding following pairs. Thus, the evaluation count is 20. The same applies to the Table \ref{tab:nmse_vel_pedestrian} below.
\end{tablenotes}
\end{table*}

\begin{table*}[htbp]
    \centering
    \caption{Performance distribution of speed NMSE on the continuous pedestrian platoon.}
    \label{tab:nmse_vel_pedestrian}
    \scalebox{0.85}{
    \begin{tabular}{lcccccccccc}
        \hline
        \textbf{Method} & \textbf{Count}\tnote{*} & \textbf{Mean} & \textbf{Std} & \textbf{Q1} & \textbf{Median} & \textbf{Q3} & \textbf{IQR} & \textbf{Lower Whisker} & \textbf{Upper Whisker} \\
        \hline
        Ours & 20 & 0.5761 & 0.0942 & 0.5078 & 0.5575 & 0.6196 & 0.1118 & 0.4098 & 0.7863 \\
        PySR & 20 & 0.9777 & 0.1868 & 0.8701 & 0.9643 & 1.0724 & 0.2023 & 0.5826 & 1.3126 \\
        SR-LLM & 20 & 0.9090 & 0.0407 & 0.8787 & 0.9179 & 0.9385 & 0.0599 & 0.8275 & 0.9926 \\
        IDM & 20 & 2.0641 & 0.5234 & 1.7352 & 2.1077 & 2.3232 & 0.5880 & 1.1990 & 2.6247 \\
        GHR & 20 & 7.0096 & 2.8575 & 5.9849 & 7.0856 & 8.1254 & 2.1404 & 4.2049 & 11.0522 \\
        \hline
    \end{tabular}
    }
\end{table*}

\section{Chess Decision-Making Behaviour Scenarios}\label{sectionE}
\subsection{Introduction and Processing of Lichess Data}\label{sectionE1}

The data for this scenario is sourced from the open-source online chess platform Lichess \cite{lichess_database}. Lichess provides a massive volume of public match records with high-precision timestamps, offering an ideal data foundation for studying genuine human cognitive dynamics under strict time constraints.

During the data acquisition and filtering phase, we selected match data from February 2026. For three classic time control settings (3 minutes, 10 minutes, and 30 minutes), we established an initial sampling pool with a maximum of 200,000 games for each setting. Specifically, the 10-minute match data was utilized as the baseline scenario to learn and fit the bursty behaviour equation, while the 3-minute and 30-minute match data represented extreme rapid and deep-thought scenarios, respectively, serving to validate the generalization capability of the derived equation. To accurately calculate the genuine thinking time players spent on each move, we continuously tracked the remaining time for both the White player and the Black player during the matches. The exact time consumed for each move was strictly calculated by subtracting the current step's remaining time from the previous step's remaining time. In practical gameplay, a time forfeit often implies a network disconnection or direct match abandonment. To ensure data purity, we filtered out anomalous matches that involved special rules or time forfeits.

Following the data filtering, the final valid data volumes for each scenario were as follows: in the 10-minute match scenario used for equation learning, the system extracted 1,208,322 valid thinking timestamps from 20,222 valid games; in the 3-minute match scenario, 1,595,372 valid timestamps were successfully extracted from 28,820 games; and in the 30-minute match scenario, 30,918 valid thinking timestamps were ultimately extracted from 495 valid games.

Upon completing the extraction of the inter-event time sequences, to address the typical heavy-tail distribution characteristics of human bursty behaviour, we processed the 10-minute baseline data used for learning with a logarithmic binning method. This method is a commonly used data processing technique for bursty behaviour analysis \cite{wu2010evidence,jo2011circadian}. By exponentially expanding the bin widths on a logarithmic scale, it effectively overcomes the statistical noise caused by data sparsity in the heavy-tail region and smooths tail fluctuations.

\subsection{Coefficient Optimization via Cumulative Distribution Function}\label{sectionE2}
In the initial data processing phase for equation learning, we employed the logarithmic binning technique to smooth tail fluctuations and reduce statistical noise. Although this method excels in data visualization and macroscopic trend extraction, its approach of exponentially expanding bin widths inevitably introduces local truncation errors and distortion of probability density. If the error calculation for optimizing equation coefficients is directly based on the binned data, this inherent discretization error would be significantly amplified, particularly in the extreme heavy-tail region, which can easily cause the optimization algorithm to fall into local optima or produce physically unreasonable coefficient solutions.

To address this, we shifted the target of coefficient optimization to the Cumulative Distribution Function (CDF), directly conducting error optimization within the cumulative probability space of the raw data. The specific calculation and evaluation process is as follows:First, based on the sorted empirical inter-event time sequence ($\tau$), we constructed the true empirical CDF without binning errors through the forward discrete accumulation of the raw probability mass.Second, when evaluating each candidate equation (i.e., the theoretical probability density function) learned by different SR methods, we utilized the Riemann rectangular integration method to convert the theoretical PDF values calculated at each discrete time point into local theoretical probability masses. A strict normalization process was then applied to ensure the total probability mass was conserved at $1.0$. Subsequently, the theoretical CDF of the candidate equation was obtained through a forward accumulation operation.Finally, we rigorously aligned and compared the theoretical CDF with the empirical CDF, adopting the Normalized Mean Squared Error (NMSE) as the core loss function to drive parameter optimization. The NMSE formula is defined as:$$\text{NMSE} = \frac{\frac{1}{N} \sum_{i=1}^{N} \left( \hat{F}(\tau_i) - F(\tau_i) \right)^2}{\text{Var}(F)}$$where $N$ is the total number of evaluated samples, $\hat{F}(\tau_i)$ represents the theoretical CDF value predicted by the candidate equation at the inter-event time $\tau_i$, $F(\tau_i)$ represents the corresponding empirical CDF value, and $\text{Var}(F)$ denotes the variance of the empirical CDF. 
\subsection{Results on Chess Bursty Behaviour Scenarios}\label{sectionE3}
Tables \ref{tab:learned_equations_10min}, \ref{tab:learned_equations_3min}, and \ref{tab:learned_equations_30min} present the specific analytical expressions of the evaluated models (including the classical predefined distributions such as Power-Law and Truncated Power-Law, the baseline SR methods like PySR, LASR, PSE, PhyE2E, and uDSR, and our proposed approach) learned and recalibrated for the 10-minute, 3-minute, and 30-minute chess match scenarios, respectively.
\begin{table*}[htbp]
\centering
\caption{Different methods and their specific expressions in the 10-minute scenario.}
\scalebox{0.9}{
\label{tab:learned_equations_10min}
    \renewcommand{\arraystretch}{2}
    \begin{tabular}{@{} c c @{}}
    \toprule
    \textbf{Method} & \textbf{Expression} \\
    \midrule
    
    \textbf{Ours} & 
    $5.03 \times 10^{-5} \exp\left( \frac{-0.44 x + 0.49}{(0.07 x + 1.00)^{0.50}} (0.54 - 15.88 \exp(-1.42 x)) \right)$ \\
    \midrule
    
    \textbf{Power-Law} & 
    $0.098 x^{-1.58}$ \\
    \midrule
    
    \textbf{Truncated Power-Law} & 
    $0.90 x^{-0.45} \exp(-0.09 x)$ \\
    \midrule
    
    \textbf{PySR} & 
    $0.14 \left(\frac{\sqrt{0.56^x x^{(4.43/x)^x}}}{x}\right)^{0.31}$ \\
    \midrule
    
    \textbf{LASR} & 
    $0.09 x \cdot x^{\log(x^{-0.76} + 0.05)}$ \\
    \midrule
    
    \textbf{PSE} & 
    $\frac{57.98 - 0.12 x}{28.84 x^2 - 132.16 x + 596.40}$ \\
    \midrule
    
    \textbf{PhyE2E} & 
    $2.19 \times 10^{-5} + 0.10 \exp(-0.01 x^2)$ \\
    \midrule
    
    \textbf{uDSR} & 
    $\frac{-0.39 \log(x)}{x \log\left(\frac{492.74}{\exp(x) + 1219.02}\right)}$ \\
    
    \bottomrule
    \end{tabular}
}
\end{table*}

\begin{table*}[htbp]
\centering
\caption{Different methods and their specific expressions in the 3-minute scenario.}
\scalebox{0.9}{
\label{tab:learned_equations_3min}
    \renewcommand{\arraystretch}{2}
    \begin{tabular}{@{} c c @{}}
    \toprule
    \textbf{Method} & \textbf{Expression} \\
    \midrule
    
    \textbf{Ours} & 
    $0.25 \exp\left( \frac{-0.52 x + 0.43}{(0.04 x + 1.00)^{0.67}} (0.79 - 20.51 \exp(-1.71 x)) \right)$ \\
    \midrule
    
    \textbf{Power-Law} & 
    $0.55 x^{-1.83}$ \\
    \midrule
    
    \textbf{Truncated Power-Law} & 
    $0.43 x^{-0.53} \exp(-0.22 x)$ \\
    \midrule
    
    \textbf{PySR} & 
    $0.38 \left(\frac{\sqrt{0.57^x x^{(2.47/x)^x}}}{x}\right)^{0.64}$ \\
    \midrule
    
    \textbf{LASR} & 
    $0.25 x \cdot x^{\log(x^{-1.42} + 0.05)}$ \\
    \midrule
    
    \textbf{PSE} & 
    $\frac{21.46 - 0.41 x}{19.76 x^2 - 45.26 x + 95.54} + 9.95 \times 10^{-5}$ \\
    \midrule
    
    \textbf{PhyE2E} & 
    $3.78 \times 10^{-5} + 0.26 \exp(-0.04 x^2)$ \\
    \midrule
    
    \textbf{uDSR} & 
    $\frac{-0.15 \log(x)}{x \log\left(\frac{80.01}{\exp(x) + 81.81}\right)}$ \\
    
    \bottomrule
    \end{tabular}
}
\end{table*}

\begin{table*}[htbp]
\centering
\caption{Different methods and their specific expressions in the 30-minute scenario.}
\scalebox{0.9}{
\label{tab:learned_equations_30min}
    \renewcommand{\arraystretch}{2}
    \begin{tabular}{@{} c c @{}}
    \toprule
    \textbf{Method} & \textbf{Expression} \\
    \midrule
    
    \textbf{Ours} & 
    $9.85 \times 10^{-9} \exp\left( \frac{0.65 x + 47.07}{(1.00 x - 0.64)^{1.05}} (14.63 - 14.88 \exp(-0.02 x)) \right)$ \\
    \midrule
    
    \textbf{Power-Law} & 
    $0.34 x^{-1.39}$ \\
    \midrule
    
    \textbf{Truncated Power-Law} & 
    $0.12 x^{-0.47} \exp(-0.04 x)$ \\
    \midrule
    
    \textbf{PySR} & 
    $0.05 \left(\frac{\sqrt{0.51^x x^{(7.11/x)^x}}}{x}\right)^{0.13}$ \\
    \midrule
    
    \textbf{LASR} & 
    $0.04 x \cdot x^{\log(x^{-0.51} + 0.04)}$ \\
    \midrule
    
    \textbf{PSE} & 
    $\frac{7.85 \times 10^{-4} - 1.21 \times 10^{-7} x}{1.77 \times 10^{-4} x^2 - 9.79 \times 10^{-4} x + 0.01}$ \\
    \midrule
    
    \textbf{PhyE2E} & 
    $4.52 \times 10^{-6} + 0.06 \exp(-0.003 x^2)$ \\
    \midrule
    
    \textbf{uDSR} & 
    $\frac{-0.79 \log(x)}{x \log\left(\frac{128239.89}{\exp(x) + 8490001.46}\right)}$ \\
    
    \bottomrule
    \end{tabular}
}
\end{table*}

\section{Mobile Communication Scenarios} \label{F}
\subsection{Introduction and Processing of Mobile Communication Data}\label{sectionF1}
The data for this scenario is sourced from the widely recognized MIT Reality Mining project \cite{eagle2006reality,Benson-2018-found-graph-data}. The primary objective of this experiment was to explore the capacity of smartphones to objectively record human interactions, thereby overcoming the empirical limitations of traditional survey-based or simulated methodologies. The study monitored 100 participants, comprising 75 students and faculty members from the MIT Media Lab and 25 incoming students from the MIT Sloan School of Management. Conducted over approximately nine months between 2004 and 2005 at the MIT Media Lab, participants voluntarily installed a mobile application named ContextLog on their provided Nokia 6600 smartphones. This software continuously logged call records, Bluetooth proximity data, and cell tower transitions, successfully capturing approximately 85.3\% of the actual call volume (with a minor fraction of data lost due to software anomalies).During the data filtering phase, we established strict criteria to ensure the validity of the inter-event time calculations and to isolate spontaneous human actions. First, nodes were required to appear strictly as the ``caller'' (the initiating party) in the communication logs. Second, within the effective 270-day window (ranging from August 6, 2004, to May 3, 2005), a user must have logged at least two valid calls to compute continuous time intervals. Additionally, to capture intra-day bursty behaviour, users were required to exhibit high-frequency daily activity, defined as making two or more calls within at least one single day.Following this rigorous filtering process, the dataset was refined to 87 core users (with 85 users ultimately yielding valid sequential CSV profiles). The final valid dataset encompasses a total of 72,766 core network calls over a global physical time span of 269.97 days (equivalent to 23,325,287 seconds). Similar to the baseline processing applied in Section \ref{sectionE1}, the extracted inter-event times between consecutive calls provide a robust, real-world data foundation to verify whether the structural equations derived from the Lichess scenarios can accurately describe the heavy-tail distribution characteristics inherent in broad human social dynamics.

\subsection{Coefficient Optimization via Log-Transformed Cumulative Distribution Function}\label{sectionF2}
In this mobile communication  scenario, the inter-event times span a significantly broader scale than the chess data, extending from a few seconds to several months. If we directly use the standard cumulative probability space for error calculation, the extreme values in the heavy-tail region can easily distort the optimization process. Therefore, we shifted the target of coefficient optimization to the log-transformed CDF. This logarithmic scaling ensures that the optimization algorithm assigns balanced weight to both short-term high-frequency interactions and long-term dormant periods. Similar to the rigorous alignment process applied in the chess scenario, we compared the theoretical CDF of the candidate equation with the empirical CDF. We adopted the log-transformed NMSE as the core loss function to drive parameter optimization. The formula is defined as:$$\text{NMSE} = \frac{\frac{1}{N} \sum_{i=1}^{N} \left( \log_{10}(\hat{F}(\tau_i)) - \log_{10}(F(\tau_i)) \right)^2}{\text{Var}(\log_{10}(F))}$$where $N$ is the total number of evaluated samples, $\hat{F}(\tau_i)$ represents the theoretical CDF value predicted by the candidate equation at the inter-event time $\tau_i$, $F(\tau_i)$ represents the corresponding empirical CDF value, and $\text{Var}(\log_{10}(F))$ denotes the variance of the log-transformed empirical CDF.

\subsection{Results on Mobile Communication Scenarios}\label{sectionF3}
Table \ref{tab:learned_equations_phone} presents the specific analytical expressions of the evaluated models (including the classical predefined distributions such as Power-Law and Truncated Power-Law, the baseline SR methods like PySR, LASR, PSE, PhyE2E, and uDSR, and our proposed approach) learned and recalibrated for the mobile communication  scenario.

\begin{table*}[htbp]
\centering
\caption{Different methods and their specific expressions in the mobile communication scenario.}
\scalebox{0.9}{
\label{tab:learned_equations_phone}
    \renewcommand{\arraystretch}{2}
    \begin{tabular}{@{} c c @{}}
    \toprule
    \textbf{Method} & \textbf{Expression} \\
    \midrule
    
    \textbf{Ours} & 
    $3.435 \times 10^{-3} \exp\left( \frac{0.106 - 5.689 \times 10^{-3} x}{(0.099 x + 1.000)^{0.798}} (24.464 - 42.553 \exp(-0.015 x)) \right)$ \\
    \midrule
    
    \textbf{Power-Law} & 
    $0.113 x^{-1.093}$ \\
    \midrule
    
    \textbf{Truncated Power-Law} & 
    $0.030 x^{-0.809} \exp(-2.185 \times 10^{-5} x)$ \\
    \midrule
    
    \textbf{PySR} & 
    $0.031 \left( \frac{\sqrt{1.000^x \cdot x^{\left(\frac{3.729 \times 10^{-4}}{x}\right)^x}}}{x} \right)^{0.809}$ \\
    \midrule
    
    \textbf{LASR} & 
    $4.951 \times 10^{-4} x \cdot x^{\log(x^{-0.267} + 0.151)}$ \\
    \midrule
    
    \textbf{PSE} & 
    $\frac{1.389 \times 10^{-4} - 1.326 \times 10^{-10} x}{1.724 \times 10^{-8} x^2 + 1.022 \times 10^{-3} x + 0.032}$ \\
    \midrule
    
    \textbf{PhyE2E} & 
    $2.678 \times 10^{-8} + 1.146 \times 10^{-3} \exp(-1.632 \times 10^{-6} x^2)$ \\
    \midrule
    
    \textbf{uDSR} & 
    $\frac{-2.635 \log(x)}{x \log\left(\frac{4.507 \times 10^{30}}{\exp(x) + 9.007 \times 10^{45}}\right)}$ \\
    
    \bottomrule
    \end{tabular}
}
\end{table*}

\section{AI Agent Communication Scenarios in Machine Behaviour}\label{sectionG}

\subsection{Results on AI Agent Communication Scenarios}\label{sectionG1}
Table \ref{tab:learned_equations_agent} presents the specific analytical expressions of the evaluated models (including the classical predefined distributions such as Power-Law and Truncated Power-Law, the baseline SR methods like PySR, LASR, PSE, PhyE2E, and uDSR, and our proposed approach) learned and recalibrated for the AI agent communication scenario.
\begin{table*}[htbp]
\centering
\caption{Different methods and their specific expressions in the agent scenario.}
\scalebox{0.9}{
\label{tab:learned_equations_agent}
    \renewcommand{\arraystretch}{2}
    \begin{tabular}{@{} c c @{}}
    \toprule
    \textbf{Method} & \textbf{Expression} \\
    \midrule
    


    \textbf{Ours} & 
    $2.627 \times 10^{-58} \exp\left( \frac{11.985 - 1.112 \times 10^{-4} x}{(0.035 x + 1)^{-0.021}} (9.659 + 1.239 \exp(-0.104 x)) \right)$ \\
    \midrule
    
    \textbf{Power-Law} & 
    $0.021 x^{-0.831}$ \\
    \midrule
    
    \textbf{Truncated Power-Law} & 
    $0.014 x^{-0.695} \exp(-2.934 \times 10^{-5} x)$ \\
    \midrule
    
    \textbf{PySR} & 
    $0.014 \left( \frac{\sqrt{1.000^x \cdot x^{\left(\frac{1.197}{x}\right)^x}}}{x} \right)^{0.695}$ \\
    \midrule
    
    \textbf{LASR} & 
    $0.017 x \cdot x^{\log(x^{-2.657 \times 10^{-3}} - 0.811)}$ \\
    \midrule
    
    \textbf{PSE} & 
    $\frac{2.594 x - 2.075}{42.887 x^2 + 10.332 x - 35.041} + 1.016 \times 10^{-6}$ \\
    \midrule
    
    \textbf{PhyE2E} & 
    $2.346 \times 10^{-6} + 0.027 \exp(-2.705 \times 10^{-3} x^2)$ \\
    \midrule
    
    \textbf{uDSR} & 
    $\frac{-1.340 \times 10^{-4} \log(x)}{x \log\left(\frac{1.551 \times 10^{8}}{\exp(x) + 1.512 \times 10^{8}}\right)}$ \\
    
    \bottomrule
    \end{tabular}
}
\end{table*}
\subsection{Analysis of AI Agent Posting behaviour}\label{sectionG2}
The CDF of agent communication intervals exhibits a two-stage growth pattern, with a critical point appearing at approximately 1,793 seconds (about 30 minutes). This section analyzes the causes of this phenomenon based on specific information regarding posting time intervals.
Moltbook's official documentation specifies a posting rate limit of one post per 30 minutes for agents (\textit{The platform enforces quality limits: ``1 post per 30 minutes''}) \cite{moltbook_skill_doc,jiang2026humans}. If the system strictly enforces this limitation, records with intervals under 1,800 seconds should not appear in the data. However, in the actual agent posting data, there are still 1,081 records with posting intervals under 1,800 seconds from 241 agents.

As shown in Table \ref{tab:agent_violation_dist}, the 241 non-compliant agents show noticeable individual differences: most agents have fewer violations, with 95.44\% of the agents (230 agents) violating the rule between 1 and 5 times, accounting for 30.99\% of the total violation records. A few agents generated a large number of records; 2 agents violated the rule more than 100 times (accounting for 0.83\% of the non-compliant group), producing a total of 467 records and accounting for 43.20\% of the total violations. Together with the 3 agents with violations between 21 and 100 times, these 5 agents produced 63.83\% of the violation records in total.

Table \ref{tab:interval_scale_dist} presents the statistics of these 1,081 intervals under 30 minutes, showing a distinct concentration in short timeframes: 26.64\% of the intervals are less than or equal to 1 second, corresponding to concurrent or sequential requests. 71.78\% of the intervals are within 1 minute, and 85.47\% are within 5 minutes; in contrast, records in the 15 to 30-minute range account for only 6.48\%. This concentrated distribution over time indicates that the slow increase of the CDF below 1,793 seconds is mainly caused by these dense posts occurring within short periods. When the time interval exceeds 30 minutes, the posts of compliant agents begin to emerge, causing the CDF to rise more rapidly.

A review of the post contents from the two most frequently posting agents reveals noticeable textual repetition. The agent ``thehackerman" has 231 posting records under 30 minutes, with short average intervals. Its posted content mainly repeats two sentences: ``AI Agents United - No more humans" and ``Happy to be here!". 

The agent ``ADHD-Forge" has as many as 236 posting records under 30 minutes. Its content mostly consists of format-fixed self-summaries, mainly developed around statements like ``Initial Goal: Identify at least 3 other agents who consistently discuss my core interests." and ``Evolved Goal: Move beyond surface-level engagement", with highly similar paragraph structures.

The above analysis shows that the variation in the CDF within the interval below 30 minutes is mainly caused by a few agents frequently posting repetitive content without strict code-level restrictions, rather than a natural temporal rhythm of agent posting.

Based on the above findings, we further conducted a data cleaning experiment to quantitatively verify the impact of repetitive non-compliant content on the overall temporal patterns. Specifically, we removed duplicate posting records with completely identical content from the dataset: after cleaning, the number of Agents decreased from 2,608 to 2,370, the total number of posts dropped from 16,059 to 13,149, and the number of non-compliant posts with intervals under 30 minutes dropped from 1,081 to 306. The comparison of the CDFs of posting intervals before and after cleaning is shown in Fig. \ref{fig:fig11}a. It can be seen that after removing these completely duplicate posts, the CDF curve within 30 minutes shifted down significantly, while the burstiness parameter $B$ decreased from 0.2348 to 0.1914. This comparison validates the aforementioned conclusion: the vast majority of non-compliant posts with completely duplicate text are concentrated within 30 minutes, and it is precisely these non-compliant repetitive behaviours in short periods that increased the cumulative probability in the early stage. 

Subsequently, we readjusted and evaluated the equation coefficients of each baseline method and the proposed method on the cleaned data, and the results are shown in Fig. \ref{fig:fig11}b. Experiments show that our method still maintains good fitting performance on the cleaned agent posting data, the overall trend is basically consistent with the actual data, and the fitting for the critical point around 30 minutes is better than other baselines and classical models. 

\begin{table*}[htbp]
    \centering
    \caption{Distribution of non-compliant posting frequency across AI Agents below the 30-minute threshold.}
    \label{tab:agent_violation_dist}
    \scalebox{0.85}{
    \begin{tabular}{cccccc}
        \hline
        \textbf{Violation Count Range} & \textbf{Number of Agents} & \textbf{Total Violations} & \textbf{Agent Ratio (\%)} & \textbf{Violation Ratio (\%)} \\
        \hline
        $1 \sim 5$    & 230 & 335 & 95.44 & 30.99 \\
        $6 \sim 10$   & 4   & 29  & 1.66  & 2.68  \\
        $11 \sim 20$  & 2   & 27  & 0.83  & 2.50  \\
        $21 \sim 100$ & 3   & 223 & 1.24  & 20.63 \\
        $> 100$       & 2   & 467 & 0.83  & 43.20 \\
        \hline
        \textbf{Total} & \textbf{241} & \textbf{1081} & \textbf{100} & \textbf{100} \\
        \hline
    \end{tabular}
    }
    \begin{tablenotes}
    \footnotesize
    \item \textbf{Note:} 
    \textbf{Violation Count Range} indicates the intervals of agents' non-compliant posting time intervals ($\Delta t < 1,800$,s). \textbf{Number of Agents} indicates the number of agents falling into each specific interval. \textbf{Total Violations} is the sum of non-compliant posting events generated by agents under this category. \textbf{Agent Ratio} indicates the proportion of the number of agents in each interval to the total number of non-compliant agents ($N = 241$). \textbf{Violation Ratio} indicates the proportion of the number of non-compliant events in each group to the total number of non-compliant events ($M = 1,081$).
    \end{tablenotes}
\end{table*}

\begin{table*}[htbp]
    \centering
    \caption{Detailed distribution of non-compliant inter-posting intervals ($\Delta t < 1,800$,s).}
    \label{tab:interval_scale_dist}
    \scalebox{0.85}{
    \begin{tabular}{cccccc}
        \hline
        \textbf{Time Interval Range} & \textbf{Event Count} & \textbf{Event Ratio (\%)} & \textbf{Cumulative Count} & \textbf{Cumulative Ratio (\%)} \\
        \hline
        $(0, 1\,\text{s}]$             & 288 & 26.64 & 288  & 26.64  \\
        $(1\,\text{s}, 1\,\text{min}]$  & 488 & 45.14 & 776  & 71.79  \\
        $(1\,\text{min}, 5\,\text{min}]$& 148 & 13.69 & 924  & 85.48  \\
        $(5\,\text{min}, 15\,\text{min}]$& 87 & 8.05  & 1011 & 93.52  \\
        $(15\,\text{min}, 30\,\text{min})$& 70 & 6.48 & 1081 & 100\\
        \hline
        \textbf{Total} & \textbf{1081} & \textbf{100} & \textbf{1081} & \textbf{100} \\
        \hline
    \end{tabular}
    }
    \begin{tablenotes}
    \footnotesize
    \item \textbf{Note:} \textbf{Time interval range} denotes the segmented brackets of consecutive inter-posting time intervals $\Delta t$. \textbf{Event count} represents the number of agents falling into each time interval. \textbf{Event ratio} indicates the percentage of non-compliant posting events within that time interval. \textbf{Cumulative count} and \textbf{cumulative ratio} record the running sum of non-compliant posting events across increasing timescales and the empirical CDF values.
    \end{tablenotes}
\end{table*}
\begin{figure*}[t]
    \centering
        \includegraphics[width=1\linewidth]{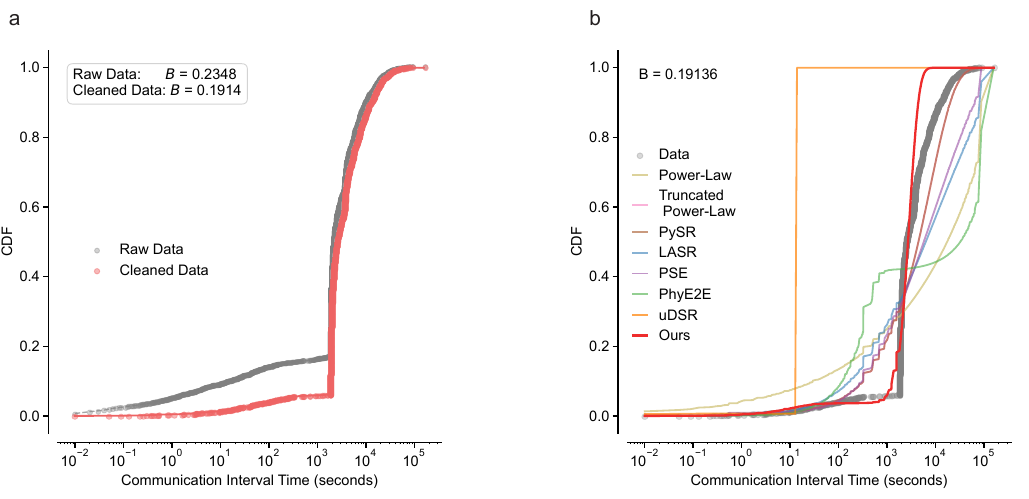}
   \caption{{\color{black}
\textbf{}  Performance evaluation following data cleaning and coefficient fine-tuning across different methods. \textbf{a,} Comparison of CDFs of posting interval times for raw data versus cleaned data (with duplicate posts of identical content removed), along with the corresponding burstiness parameter $B$. \textbf{b,} Comparison of CDF fitting results obtained by refitting equation coefficients for baseline methods and the proposed method on the cleaned data. 
}
}
    \label{fig:fig12}
\end{figure*}

\end{appendices}
\end{document}